\documentclass[authoryear,preprint,12pt,times]{elsarticle}

\usepackage{lineno}
\usepackage{url}
\usepackage{epsfig}
\usepackage{graphicx}
\usepackage{amsmath}
\usepackage{amssymb}
\usepackage{booktabs}
\usepackage{multirow}
\usepackage{subfigure}
\usepackage{enumitem}
\usepackage[margin=2.5cm]{geometry}
\usepackage{float}
\usepackage{arydshln}

\usepackage{algorithm}
\usepackage{algorithmicx}
\usepackage{algpseudocode}
\usepackage{microtype}
\usepackage{placeins} 
\usepackage{tabularx} 
\usepackage{array} 

\begin{document}

\begin{frontmatter}



\title{Direct DTM Estimation from ALS Data: The OpenGF-R Benchmark, Systematic Evaluation, and Limitations}

\author[inst1,inst2]{Nannan Qin}
\ead{nnqin@nuist.edu.cn}
\author[inst3]{Pengjie Tao\corref{cor1}}
\ead{pjtao@whu.edu.cn}
\author[inst4]{Kao Zhang}
\author[inst1,inst2]{Haiyan Guan}
\author[inst5]{Hongxin Yang}
\author[inst6,inst7]{Jonathan Li}

\affiliation[inst1]{organization={School of Remote Sensing and Geomatics Engineering, Nanjing University of Information Science and Technology},
            city={Nanjing},
            postcode={210044}, 
            state={Jiangsu},
            country={China}}  

\affiliation[inst2]{organization={Tiandu-Nuist Deep Space Exploration Laboratory},
            city={Nanjing},
            postcode={210044}, 
            state={Jiangsu},
            country={China}}              

\affiliation[inst3]{organization={School of Remote Sensing and Information Engineering, Wuhan University},
            city={Wuhan},
            postcode={430079}, 
            state={Hubei},
            country={China}}    

\affiliation[inst4]{organization={School of Artificial Intelligence (School of Future Technology),
Nanjing University of Information Science and Technology},
            city={Nanjing},
            postcode={210044}, 
            state={Jiangsu},
            country={China}}

\affiliation[inst5]{organization={School of GeoAI and Hinton STAI Institute, Key Laboratory of Geographic Information Science (Ministry of Education), East China Normal
University},
            city={Shanghai},
            postcode={200241}, 
            country={China}}       

\affiliation[inst6]{organization={Department of Geography and Environmental Management, University of Waterloo},
            city={Waterloo},
            postcode={N2L 3G1}, 
            state={Ontario},
            country={Canada}}   

\affiliation[inst7]{organization={Department of Systems Design Engineering, University of Waterloo},
            city={Waterloo},
            postcode={N2L 3G1}, 
            state={Ontario},
            country={Canada}}             
            
\cortext[cor1]{Corresponding author}

\begin{abstract}
High-accuracy digital terrain models (DTMs) are essential for diverse geoscientific applications. Reliable recovery of bare-earth elevations and terrain morphology from airborne laser scanning (ALS) data remains challenging under heterogeneous terrain and land-cover conditions, particularly where ground returns are sparse or incomplete. Direct DTM estimation from ALS-derived rasters offers an alternative to conventional ground filtering (GF), but its capabilities and limitations remain insufficiently understood. We introduce OpenGF-R, a raster-domain benchmark derived from OpenGF that provides seven-channel ALS representations and spatially aligned reference DTMs while retaining the original data partitions and pixel-wise elevation evaluation protocol. Across the three original OpenGF test scenes, we systematically evaluate six deep learning models to investigate how ALS input representations, network architectures, and learning objectives affect elevation accuracy and terrain geometric fidelity. We further examine cross-model spatial error patterns and compare directly estimated DTMs with those generated by eight representative GF methods using published OpenGF results. Four main findings emerge. First, the benefits of additional ALS attributes depend on network architecture and scene characteristics. Second, improvements in terrain geometric fidelity do not necessarily coincide with improvements in elevation accuracy. Third, different models exhibit similar spatial patterns of reconstruction difficulty. Common high-error regions occupy only 19.0--21.5\% of the evaluated pixels but account for 56.6--97.5\% of the whole-scene sum of squared elevation errors across the evaluated models and scenes. Fourth, direct DTM estimation achieves competitive elevation accuracy relative to GF-based DTM generation, although the relative performance of the two paradigms varies across scenes. These findings provide an empirical basis for understanding how ALS observation conditions and terrain characteristics influence the reliable recovery of bare-earth elevations and terrain morphology.
\end{abstract}


\end{frontmatter}

\section{Introduction}
\label{introduction}

High-accuracy digital terrain models (DTMs) are fundamental
to a wide range of geoscientific applications, including
terrain analysis, hydrological modeling, geomorphological
research, and environmental monitoring
\citep{han2025dem,coppofrias2025hydraulic,chen2026dtm}.
Airborne laser scanning (ALS) provides high-density 3D
point clouds over large areas and can acquire ground
returns beneath vegetation canopies, making it an
important technology for high-accuracy DTM generation.
However, terrain morphology, vegetation cover, and
above-ground structures affect both the availability
of ground observations and the ability to recover
the bare-earth surface. Dense vegetation can result
in sparse and unevenly distributed ground returns,
whereas variations in the spatial extent and geometry
of buildings can complicate the removal of
building-related elevation effects in urban areas.
Natural terrain also exhibits multiscale variations
in elevation, slope, and landform morphology.
Accurately reconstructing bare-earth elevations while
preserving local terrain geometry therefore remains
an important research challenge across diverse terrain
and land-cover conditions.

To generate DTMs from ALS point clouds, conventional approaches have predominantly relied on ground filtering (GF), which identifies ground returns from the original point cloud and subsequently reconstructs a continuous terrain surface from the extracted ground points \citep{sithole2004experimental,han2017review}. Existing GF methods can be broadly categorized into knowledge-driven and data-driven approaches. Knowledge-driven methods identify ground points according to geometric characteristics of terrain surfaces, using techniques such as mathematical morphology and surface fitting. Data-driven methods employ machine learning or deep learning (DL) to learn discriminative representations of ground and non-ground points \citep{qin2023towards}. Despite continued methodological development, accurately separating ground points from non-ground objects remains challenging in complex terrain and densely vegetated environments, particularly in mountainous forests, where sparse ground points can be easily confused with low vegetation \citep{qin2023towards,qin2026sparsegf}.
Furthermore, accurate ground-point classification does not necessarily guarantee accurate DTM reconstruction. Even when ground points are correctly identified, they may be spatially sparse or unevenly distributed, and local gaps in ground observations can introduce additional uncertainty into subsequent terrain-surface interpolation. Consequently, the quality of GF-derived DTMs depends not only on the accuracy of ground-point classification but also on the spatial distribution of the identified ground points and the subsequent terrain-surface interpolation.

In recent years, direct DTM estimation from rasterized ALS data has emerged as an alternative to conventional GF-based approaches. Rather than explicitly separating ground-point classification from subsequent surface interpolation, direct DTM estimation learns an end-to-end mapping from rasterized ALS data to bare-earth elevations. This reformulates terrain reconstruction from a point-cloud classification and interpolation workflow into a raster-domain elevation estimation problem. By learning spatial and contextual relationships among ALS-derived attributes, direct estimation methods can generate continuous DTM products without explicitly extracting ground points. 

Early studies on direct DTM estimation primarily adopted deep regression methods, using digital surface models (DSMs) as inputs and predicting bare-earth elevations through learned mappings between DSMs and DTMs. \citet{luo2017dem} investigated terrain elevation prediction using deep neural networks (DNNs) by decomposing paired DSM and DEM data into one-dimensional terrain profiles and learning their mapping relationships with a stacked autoencoder. \citet{zhang2020dem} further explored spatial feature learning by adopting image super-resolution techniques and convolutional neural networks (CNNs) to learn spatial relationships between DSMs and DTMs. Subsequent studies improved regression-based DTM estimation through architectural development, terrain priors, prediction strategies, and geometric constraints. \citet{amirkolaee2022} proposed a hybrid deep convolutional neural network (HDCNN) combining U-Net and residual networks and introduced terrain-geometric constraints and multiscale DTM fusion. \citet{bittner2023} incorporated an EfficientNet encoder into a U-Net-based architecture to enhance terrain-feature extraction. \citet{naeini2024dtm} exploited relationships among DSMs, DTMs, and normalized DSMs (nDSMs) through an autoencoder architecture with subtraction-based skip connections and indirect elevation regression. More recently, \citet{dong2026dsmdtm} introduced DSM-derived terrain attributes and a cloth simulation filtering prior into a residual U-Net, together with gradient- and slope-consistency constraints based on a weighted Huber loss. 

In parallel with regression-based approaches, generative learning paradigms have also been introduced into direct DTM estimation. Conditional generative adversarial networks (cGANs) combine elevation reconstruction losses with adversarial objectives to learn transformations between input rasters and DTMs. \citet{yashima2022pix2pix} explored Pix2Pix for direct DTM generation from DSMs in coastal areas. In a separate study, \citet{le2022als2dtm} proposed DeepTerRa, a Pix2Pix-based GAN framework that uses multichannel ALS-derived raster attributes, including elevation statistics, point-sampling characteristics, and laser-return information, to investigate their contributions to DTM reconstruction. Their ablation study further showed that adversarial supervision reduced elevation RMSE on the DALES validation set. Subsequently, \citet{oshio2024} investigated Pix2Pix-based DTM generation in densely built-up areas, evaluating its performance under different terrain and building conditions. More recently, \citet{xu2026tgrs} converted ALS point clouds into depth maps and introduced an elevation self-interpolation attention module into a GAN-based framework for DEM generation, with further application to GF. Their experiments also demonstrated improvements in overall classification accuracy in downstream GF. Beyond GAN-based approaches, diffusion models have also been explored for direct terrain reconstruction. GrounDiff, for example, transforms DSMs into DTMs through a diffusion-based generation process \citep{dhaouadi2026groundiff}.

Despite these advances, several important questions
concerning direct DTM estimation remain unresolved. First, the effects of ALS input representations and learning objectives, and their interactions with model architectures, have not been systematically characterized across heterogeneous ALS observation and terrain conditions. In particular, whether adversarial supervision provides additional benefits beyond the generator's reconstruction objective in terms of quantitative elevation accuracy remains insufficiently understood. Second, existing evaluations have focused primarily on elevation accuracy, providing limited insight into terrain geometric fidelity and the spatial distribution of reconstruction errors. Third, although direct DTM estimation has increasingly
been compared with GF methods, systematic evaluations
of their relative performance across diverse terrain
and land-cover conditions remain limited.

To address these gaps, this study examines the
capabilities and limitations of direct DTM estimation
in recovering bare-earth elevations and terrain
morphology from heterogeneous ALS observations.
Specifically, we investigate the following three
interrelated research questions:

\begin{enumerate}

\item \textbf{How do ALS input representations, model architectures, and learning objectives influence the reconstruction quality of direct DTM estimation across different terrain and land-cover conditions?}
Additional ALS attributes may provide observational information that cannot be fully represented by a single DSM, but their contributions may depend on how different architectures exploit the available information and on the terrain and land-cover conditions of the input scenes. Moreover, the effects of different learning objectives, including elevation regression, geometric regularization, and adversarial learning, require systematic examination to understand their respective contributions and limitations.

\item \textbf{How are elevation accuracy and terrain geometric fidelity related, and do different models exhibit common spatial patterns of reconstruction difficulty?}
DTM quality involves both accurate elevation reconstruction and the preservation of local terrain geometry, and these aspects may not necessarily improve together. Previous OpenGF studies have documented substantial variations in GF performance across different scenes and terrain conditions \citep{qin2021,qin2023opengf}. Whether direct DTM estimation models exhibit similar spatial patterns of reconstruction difficulty, and whether common high-error regions account for a disproportionate share of the total squared elevation error, remain open questions.

\item \textbf{How does the relative performance of direct DTM estimation and GF-based DTM generation vary across different terrain and land-cover conditions?}
Although both paradigms aim to recover bare-earth terrain, they rely on fundamentally different reconstruction processes. It remains unclear whether their relative performance is consistent across different terrain scenarios or depends on scene characteristics.

\end{enumerate}

Addressing these questions requires a benchmark that supports systematic evaluation of direct DTM estimation and enables meaningful comparisons with existing GF results. The OpenGF dataset \citep{qin2023opengf} provides a suitable foundation, containing large-scale ALS point clouds from diverse terrain and land-cover scenarios. Importantly, the original OpenGF study reported evaluation results for eight representative GF methods, including both knowledge-driven and data-driven approaches, providing established baselines for cross-paradigm comparison.

Accordingly, this study develops OpenGF-R, a raster-domain benchmark derived from the original OpenGF dataset. OpenGF-R provides seven-channel ALS raster representations and corresponding reference DTMs while preserving one-to-one spatial correspondence with the original samples, retaining the original training, validation, and test partitions, and following the original pixel-wise elevation evaluation protocol. This design ensures spatial and evaluation consistency between the two benchmarks.

Building on OpenGF-R, we further investigates the performance and limitations of direct DTM estimation across the three original OpenGF test scenes, which span diverse terrain and land-cover conditions. Six DL models, comprising five regression
architectures and one conditional generative
model, are evaluated through complementary
experiments, including input-feature ablation,
cross-architecture comparisons under shared
input configurations, and learning-objective
analyses. Beyond conventional elevation-accuracy metrics, terrain-geometry and terrain-structure measures are employed to assess reconstruction quality. Cross-model spatial-error analysis is conducted under a common input configuration to investigate shared reconstruction difficulties and the spatial concentration of elevation errors. Finally, the elevation accuracy of the reconstructed DTMs is compared with previously published GF results to examine differences between the two DTM generation paradigms across test scenes.

The main contributions of this study are summarized as follows:

\begin{enumerate}

\item \textbf{Establishing OpenGF-R as a spatially aligned raster-domain benchmark for direct DTM estimation and cross-paradigm comparison.}
By maintaining spatial correspondence and evaluation consistency with OpenGF, OpenGF-R bridges point-cloud-based GF and raster-domain direct DTM estimation, enabling product-level comparisons over corresponding test regions.

\item \textbf{Characterizing the effects of ALS input representations, model architectures, and learning objectives on DTM reconstruction quality.}
The systematic experiments demonstrate that richer ALS input representations do not necessarily yield higher reconstruction accuracy and that improvements in terrain geometric fidelity do not necessarily translate into improved elevation accuracy.

\item \textbf{Revealing shared spatial reconstruction difficulties and scene-dependent differences between DTM generation paradigms.}
Cross-model analysis identifies areas of consistently high elevation error that occupy only 19.0--21.5\% of evaluated pixels but account for 56.6--97.5\% of the whole-scene sum of squared elevation errors. Product-level comparisons with eight representative GF methods further reveal that the relative performance of direct DTM estimation and GF-based DTM generation varies across test scenes, with neither paradigm consistently outperforming the other.

\end{enumerate}

The remainder of this paper is organized as follows. Section~\ref{opengf-r-benchmark-and-data-preparation} introduces the construction of OpenGF-R, including ALS raster representations, reference DTM construction, data partitioning, and terrain characteristics. Section~\ref{experimental-setup-and-evaluation-protocol} describes the experimental design, model configurations, and evaluation protocols. Section~\ref{systematic-evaluation-and-results} presents the systematic evaluation results, spatial-error analysis, and product-level comparisons with GF-based DTM generation. Section~\ref{discussion} discusses the implications of the experimental findings, the limitations of this study, and directions for future research. Finally, Section~\ref{conclusions} concludes the paper.

\FloatBarrier
\section{OpenGF-R Benchmark Construction}
\label{opengf-r-benchmark-and-data-preparation}

This section describes the construction of OpenGF-R, including ALS raster representation, input attribute definition, reference DTM construction, data partitioning, and terrain characterization. 

\subsection{Benchmark Overview}
\label{design-rationale-and-benchmark-overview}

OpenGF-R is a raster-domain benchmark for direct DTM estimation derived from the original OpenGF dataset \citep{qin2021,qin2023opengf}. It extends the original point-cloud benchmark by converting ALS observations into seven-channel raster representations and providing corresponding reference DTMs, while preserving one-to-one spatial correspondence with the original OpenGF samples.

The original OpenGF dataset contains ALS point clouds from four countries, covering four major terrain types and nine scene categories, with a total area exceeding 47~km$^2$. This diversity provides a basis for evaluating DTM reconstruction methods across different terrain and land-cover conditions. OpenGF also provides clearly defined training, validation, and test partitions, an established pixel-wise DTM elevation evaluation protocol, and published evaluation results for eight representative GF methods.

Building on these characteristics, OpenGF-R retains the geographic locations, spatial extents, and data partitions of the original OpenGF samples. For each sample, spatially aligned ALS input rasters and reference DTMs are provided as paired data. The reference DTM construction procedure, spatial resolution, and elevation evaluation protocol follow the original OpenGF study. This design supports systematic comparisons among direct DTM estimation methods and product-level comparisons with previously published GF results over corresponding test regions.

\subsection{ALS Raster Representation and Input Attributes}
\label{als-raster-representation-and-input-attributes}

To match the spatial resolution of the DTMs generated in the original OpenGF study, the ALS point clouds are converted into multichannel raster data at a spatial resolution of 0.5~m. A straightforward cell-wise rasterization strategy is adopted, in which ALS attributes are directly aggregated within individual raster cells according to their statistical definitions. This simple and transparent procedure provides a consistent and reproducible representation of ALS data.

Seven attributes are extracted for each raster cell to characterize three complementary aspects of ALS observations: (i) elevation statistics, (ii) point-cloud sampling and elevation variability, and (iii) laser-return characteristics. Their definitions and categories are summarized in Table~\ref{tab:als-input-attributes}.

\begin{table}[ht]
\centering
\small
\caption{ALS raster input attributes in OpenGF-R.}
\label{tab:als-input-attributes}
\begin{tabularx}{\linewidth}{
    @{}
    >{\centering\arraybackslash}p{0.16\linewidth}
    >{\raggedright\arraybackslash}X
    >{\centering\arraybackslash}p{0.30\linewidth}
    @{}
}
\toprule
\multicolumn{1}{c}{\textbf{Channel}} &
\multicolumn{1}{c}{\textbf{Definition}} &
\multicolumn{1}{c}{\textbf{Feature category}} \\
\midrule

maxE (DSM) &
Maximum elevation of ALS points within a raster cell &
Elevation statistics \\

minE &
Minimum elevation of ALS points within a raster cell &
Elevation statistics \\

meanE &
Mean elevation of ALS points within a raster cell &
Elevation statistics \\

density &
Number of ALS points within a raster cell (point count) &
Point-cloud sampling \\

stdE &
Standard deviation of elevations within a raster cell &
Elevation variability \\

intensity &
Mean laser-return intensity within a raster cell &
Laser-return characteristics \\

echo &
Maximum number of returns per laser pulse among ALS points within a raster cell &
Laser-return characteristics \\

\bottomrule
\end{tabularx}
\end{table}

The three elevation statistics, maximum elevation (maxE), minimum elevation (minE), and mean elevation (meanE), collectively characterize the vertical distribution of ALS points within each raster cell. In this study, the maxE raster is used as the DSM input. Point count (density) characterizes the local sampling support, whereas elevation standard deviation (stdE) describes the vertical variability of points within each cell. Mean return intensity (intensity) and maximum return count (echo) provide complementary information about laser-return characteristics, which may be associated with differences in surface properties and vegetation structure.

The input channels are restricted to attributes directly aggregated from ALS point clouds. Terrain-derived attributes, such as slope and curvature, are excluded because their computation requires specific operators and neighborhood-scale choices. This design allows the experiments to examine the contributions of basic ALS attributes to direct DTM estimation without introducing additional terrain-derived features. The preprocessing and normalization procedures are described in Section~\ref{implementation-overview}.

\begin{figure}[ht]
    \setlength{\abovecaptionskip}{0.cm}
    \setlength{\belowcaptionskip}{-0.cm}
    \centering
    \includegraphics[width=0.9\linewidth]{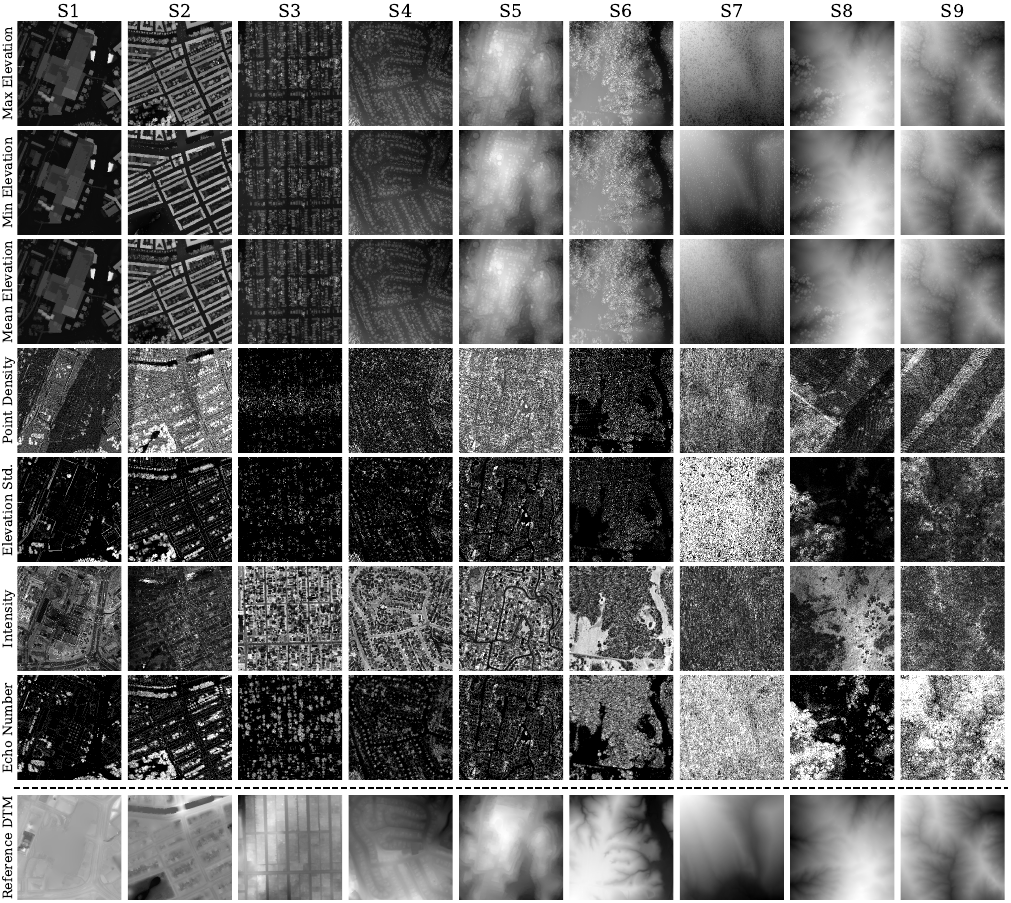}
    \caption{Spatial visualization of the seven ALS input attributes and their corresponding reference DTMs across the nine validation sub-scenes (S1--S9) in OpenGF-R. Each panel is independently contrast-stretched for visualization.}
    \label{fig:als_feature_visualization}
\end{figure}

Figure~\ref{fig:als_feature_visualization} illustrates the seven ALS input attributes and their corresponding reference DTMs across the nine validation sub-scenes (S1--S9).

\subsection{Reference DTM Construction and NoData Filling}
\label{reference-dtm-construction}

For the test samples, we directly use the original gap-filled
OpenGF reference DTMs without additional interpolation or
resampling. For the training and validation samples, we construct
reference DTMs from the ground-classified ALS points following
the OpenGF workflow \citep{qin2021,qin2023opengf}. Specifically,
we use the \texttt{LAS Dataset To Raster} tool in ArcGIS Pro
with the original OpenGF interpolation settings and a grid
spacing of 0.5~m.

We fill NoData cells in all ALS input rasters and in the newly
constructed training and validation reference DTMs using the
\texttt{GDAL Fill NoData} tool in the QGIS Processing Toolbox.
The input rasters and their corresponding reference DTMs share
the same spatial resolution, spatial extent, and grid origin,
ensuring pixel-wise correspondence across all training,
validation, and test samples.

\subsection{Data Partition and Terrain Characteristics of OpenGF-R}
\label{data-partition-and-terrain-characteristics}

OpenGF-R retains the original training, validation, and test
partitions of OpenGF. The validation set consists of nine
sub-scenes (S1--S9) used for model selection. The test set
comprises three independent scenes, denoted as T1, T2, and T3,
which correspond to Test I, Test II (without outliers), and
Test III in the original OpenGF, respectively. All direct DTM
estimation models are trained exclusively on the original
training partition. Visualizations of the three original ALS
test data are provided in \citet{qin2023opengf}.

The three test scenes exhibit complementary characteristics
in terrain morphology, land-cover composition, and ALS
ground-observation conditions:

\begin{itemize}

\item \textbf{T1 (Test I).}
This region contains mountainous terrain, small urban areas, and wasteland, with varying degrees of terrain relief and diverse land-cover types.

\item \textbf{T2 (Test II without outliers).}
This region contains urban buildings at different spatial scales, including buildings whose length and width both exceed 200~m \citep{qin2023opengf}. The substantial variation in building size introduces challenges for removing above-ground structural effects and requires reconstruction models to account for spatial context at multiple scales.

\item \textbf{T3 (Test III).}
This region contains extensive mountainous terrain covered by dense vegetation. It is characterized by substantial terrain relief and relatively sparse and unevenly distributed ground returns, increasing the difficulty of terrain reconstruction in areas with insufficient ground observations.

\end{itemize}

\begin{figure}[ht]
    \setlength{\abovecaptionskip}{0.cm}
    \setlength{\belowcaptionskip}{-0.cm}
    \centering

    \begin{minipage}[t]{0.48\linewidth}
        \centering
        \includegraphics[width=\linewidth]{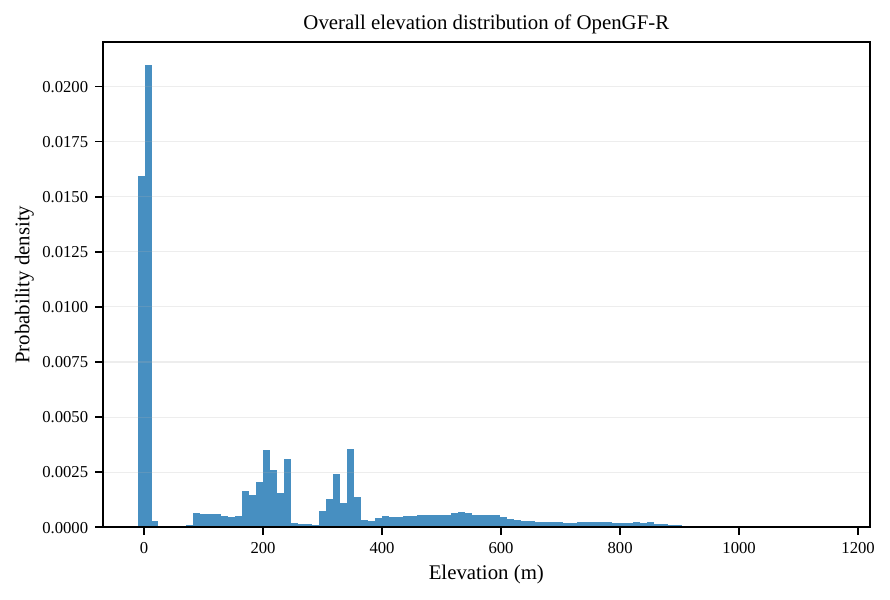}
        \par\smallskip
        \textbf{(a)} Overall elevation distribution
    \end{minipage}
    \hfill
    \begin{minipage}[t]{0.48\linewidth}
        \centering
        \includegraphics[width=\linewidth]{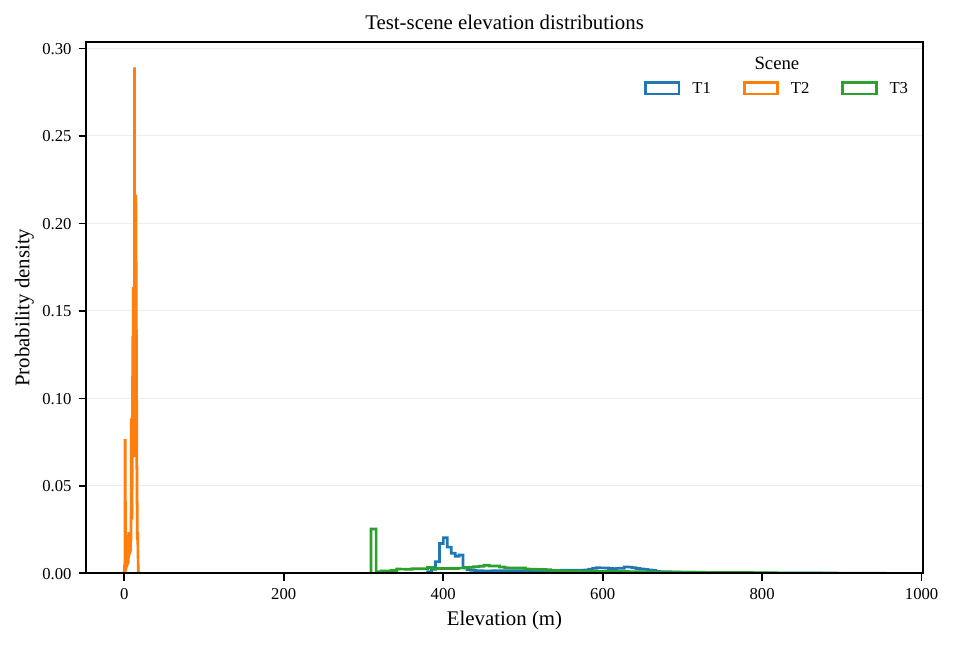}
        \par\smallskip
        \textbf{(b)} Elevation distributions across test scenes
    \end{minipage}

    \vspace{0.5em}

    \begin{minipage}[t]{0.48\linewidth}
        \centering
        \includegraphics[width=\linewidth]{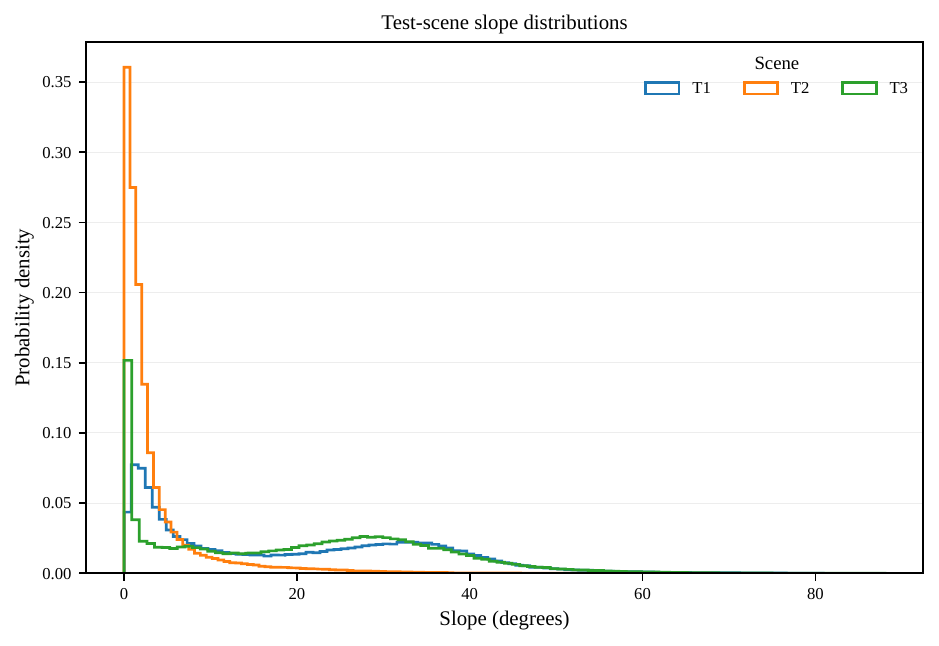}
        \par\smallskip
        \textbf{(c)} Slope distributions across test scenes
    \end{minipage}
    \hfill
    \begin{minipage}[t]{0.48\linewidth}
        \centering
        \includegraphics[width=\linewidth]{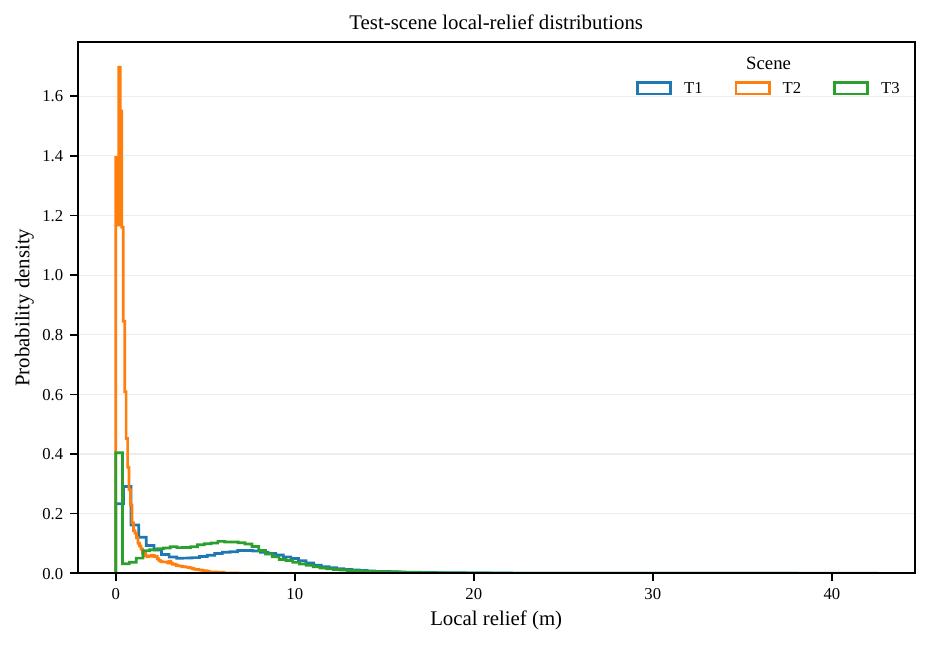}
        \par\smallskip
        \textbf{(d)} Local-relief distributions across test scenes
    \end{minipage}

    \caption{Elevation and terrain characteristics of OpenGF-R. (a) Overall elevation distribution across the dataset. (b)--(d) Elevation, slope, and local-relief distributions of the three test scenes, respectively. Slope is calculated from the reference DTM using finite differences, and local relief is defined as the elevation range within a $21 \times 21$-pixel moving window. Distributions are based on randomly sampled valid pixels, while statistics are computed from all valid pixels.}
    \label{fig:opengfr-terrain-statistics}
\end{figure}

To further characterize the terrain diversity of OpenGF-R, we analyzed the overall elevation distribution of the dataset and compared the elevation, slope, and local-relief distributions of the three test scenes, as shown in Fig.~\ref{fig:opengfr-terrain-statistics}.

The elevation of OpenGF-R ranges from $-10.82$ to $1161.49$~m, with a mean elevation of $253.89$~m across valid pixels, indicating substantial elevation variation across the benchmark (Fig.~\ref{fig:opengfr-terrain-statistics}(a)). The elevation distributions also differ considerably among the three test scenes (Fig.~\ref{fig:opengfr-terrain-statistics}(b)). The mean elevations of T1 and T3 are $498.40$ and $465.58$~m, respectively, both substantially higher than that of T2 ($11.92$~m). T3 has a broader elevation range ($309.35$--$954.62$~m) than T1 ($380.35$--$874.34$~m), whereas T2 has a relatively narrow elevation range of $-0.25$--$18.08$~m.

The slope and local-relief distributions further characterize the differences in terrain morphology among the three test scenes (Fig.~\ref{fig:opengfr-terrain-statistics}(c) and (d)). The mean slopes of T1 and T3 are $19.36^\circ$ and $20.47^\circ$, respectively, compared with $3.75^\circ$ for T2. Similarly, the mean local-relief values of T1 and T3 are $4.86$ and $5.12$~m, respectively, compared with $0.69$~m for T2. These results indicate that T1 and T3 are characterized by steeper terrain and more pronounced local elevation variations, whereas T2 has relatively gentle terrain with limited local relief. However, lower terrain complexity does not necessarily imply lower DTM estimation difficulty, as the main challenge in T2 is associated with the effects of urban buildings at different spatial scales.

Overall, the three test scenes represent distinct combinations of terrain morphology, land-cover composition, and ground-observation conditions, providing complementary scenarios for analyzing the scene-dependent performance and applicability of direct DTM estimation methods.

\FloatBarrier
\section{Experimental Setup and Evaluation Protocol}
\label{experimental-setup-and-evaluation-protocol}

Using OpenGF-R, we investigate the effects of ALS input representations, network architectures, and learning objectives on direct DTM estimation, examine terrain geometric fidelity and spatial reconstruction errors, and compare the resulting DTM products with those generated by GF methods. This section describes the experimental design, evaluation metrics, spatial analysis procedures, and model implementation settings.


\subsection{Experimental Design and Model Configurations}
\label{experimental-design-and-model-configurations}

The experimental design follows the three research questions introduced in Section~\ref{introduction}. We examine how ALS input representations, model architectures, and learning objectives affect elevation accuracy and terrain geometric fidelity. We then assess whether different models encounter reconstruction difficulties in the same locations and compare the resulting DTMs with those obtained by GF across the three test scenes.

\subsubsection{Selection of Baseline Models and Learning Objectives}
\label{selection-of-baseline-models-and-learning-objectives}

Six representative DL models are selected to investigate the effects of network architectures and learning paradigms on direct DTM estimation. U-Net \citep{ronneberger2015unet} and ResUNet, incorporating residual learning \citep{he2016resnet}, are selected as regression baselines because U-Net-based and residual U-shaped architectures have been adopted in previous direct DTM estimation studies \citep{amirkolaee2022,bittner2023,dong2026dsmdtm}. To extend the architectural comparison by drawing on the well-established image-restoration field, NAFNet \citep{chen2022nafnet} is included as a representative convolutional architecture, while Restormer \citep{zamir2022restormer} and Swin-UNet \citep{cao2023swinunet} represent Transformer-based architectures characterized by channel-wise transposed attention and local window-based attention, respectively. Pix2Pix \citep{isola2017pix2pix} is selected as a generative baseline because conditional generative adversarial networks (cGANs) have also been applied to direct DTM estimation \citep{yashima2022pix2pix,le2022als2dtm,oshio2024}. Together, the six models represent two learning paradigms: regression-based elevation estimation and conditional adversarial generation.

Regarding learning objectives, the experiments examine three aspects of DTM reconstruction: elevation fitting, terrain geometric regularization, and adversarial supervision. For regression-based estimation, L1 is adopted as the primary elevation reconstruction objective, while L2 and Charbonnier losses \citep{charbonnier1997} are included as alternative pixel-wise error formulations.

Beyond pixel-wise elevation fitting, gradient and surface-normal constraints are introduced to investigate their effects on local terrain variations and surface orientations, respectively. Their selection is motivated by previous direct DTM estimation studies incorporating terrain-geometric constraints, including surface-normal, gradient, and slope-consistency regularization \citep{amirkolaee2022,dong2026dsmdtm}. In this study, the two constraints are incorporated into the L1 elevation reconstruction objective individually and jointly, forming three geometry-regularized objectives, namely L1+Grad, L1+Normal, and L1+Grad+Normal. 

For conditional adversarial generation, Pix2Pix combines adversarial supervision with an L1 elevation reconstruction objective (GAN+L1). A generator-only control using the same generator architecture and L1 reconstruction weight, but without discriminator training or adversarial supervision, is included to isolate the effect of adversarial learning \citep{isola2017pix2pix,le2022als2dtm}.

Detailed network architectures and mathematical definitions of the learning objectives are provided in \ref{app:network-architectures} and \ref{app:learning-objective-definitions}, respectively.

\subsubsection{Input Feature Configurations and Experimental Comparisons}
\label{input-feature-configurations-and-experimental-comparisons}

To investigate the effects of different ALS input attributes,
six ALS-only input configurations (E1--E6) are constructed
using the seven ALS attributes described in
Section~\ref{als-raster-representation-and-input-attributes}.
Their channel compositions and experimental roles are
summarized in Table~\ref{tab:main-input-configurations}.

\begin{table}[ht]
\centering
\small
\setlength{\tabcolsep}{5pt}
\renewcommand{\arraystretch}{1.2}
\caption{ALS-only input configurations (E1--E6) and
their experimental roles.}
\label{tab:main-input-configurations}
\begin{tabularx}{\linewidth}{@{}
    >{\centering\arraybackslash}m{0.15\linewidth}
    >{\centering\arraybackslash}m{0.38\linewidth}
    >{\centering\arraybackslash}X
@{}}
\toprule
\textbf{Configuration} &
\textbf{Input channels} &
\textbf{Experimental role} \\
\midrule

E1 &
maxE &
Single-channel DSM baseline \\

E2 &
maxE, minE &
Two-elevation-channel baseline \\

E3 &
maxE, minE, meanE &
Additional mean-elevation information \\

E4 &
maxE, minE, density, stdE &
Point density and elevation variability \\

E5 &
maxE, minE, intensity, echo &
Intensity and echo information \\

E6 &
maxE, minE, meanE, density, stdE, intensity, echo &
Complete seven-channel ALS representation \\

\bottomrule
\end{tabularx}
\end{table}

E1, E2, and E6 are used for the primary input-feature
comparisons to examine whether increasingly rich ALS
representations improve DTM reconstruction accuracy across
models and test scenes. E3--E5 introduce different groups
of ALS attributes to E2 to examine the effects of each
feature group on reconstruction accuracy. E7 augments E2
with a reference-derived Oracle Ground Mask to assess the
potential contribution of ground-related information to
DTM reconstruction. The complete channel composition of
configurations E1--E7 is summarized in
Table~\ref{tab:input-channel-configurations}.

E1 uses the minimum value of maxE within each patch as
its elevation normalization reference, whereas E2--E6
use the minimum value of minE. Consequently, E1 and E2
differ in both input-feature composition and elevation
normalization, whereas E2 and E6 share the same normalization
reference, allowing a more direct assessment of the effects
of additional ALS attributes. Detailed preprocessing and
normalization procedures are provided in \ref{a.3.-elevation-normalization-and-preprocessing}.

The experiments on direct DTM estimation comprise
four complementary analyses.
Table~\ref{tab:experiment-matrix-summary}
summarizes the experimental configurations
and corresponding training runs.

\textbf{(1) Input-configuration analysis.}

ResUNet, Restormer, and Pix2Pix are evaluated under E1, E2, and E6 to investigate the effects of progressively incorporating ALS attributes across different learning architectures. Additional feature configurations (E3--E5) are examined using ResUNet and Restormer to investigate the contributions of different ALS attribute groups.

A separate diagnostic configuration (E7), incorporating an Oracle Ground Mask, is evaluated using ResUNet and Restormer to examine the potential contribution of idealized ground-mask information. The Oracle Ground Mask is defined as

\begin{equation}
M_{\mathrm{oracle}}(x,y)
=
\mathbb{I}
\left[
DSM(x,y)-DTM_{\mathrm{ref}}(x,y)
\leq 0.2~\mathrm{m}
\right],
\label{eq:oracle-ground-mask}
\end{equation}

where $\mathbb{I}[\cdot]$ denotes the indicator function, and $DSM$ and $DTM_{\mathrm{ref}}$ represent the maxE raster and reference DTM, respectively. We use a fixed threshold of 0.2~m to obtain a simple ground mask for this diagnostic experiment. The mask is combined with maxE and minE to form E7. Since the mask is constructed using reference DTM information for the training, validation, and test samples, E7 represents an idealized diagnostic condition rather than an operational configuration based exclusively on ALS data. It is therefore excluded from the performance ranking of operational input configurations.

\textbf{(2) Cross-model comparison under matched inputs.}

All six models are evaluated under E2 and E6 to compare
elevation accuracy, local geometric errors, and aggregate terrain
structure under matched input conditions. The five regression models are trained with L1,
enabling comparisons across regression architectures under
a common reconstruction objective. Pix2Pix is trained with
GAN+L1 to extend the comparison to conditional adversarial
generation.

\textbf{(3) Learning-objective analysis.}

ResUNet is used to investigate the effects of different
elevation regression losses and terrain geometric constraints
under E2. The three L1-based geometric regularization
objectives are additionally evaluated under E6 to examine
whether their effects persist with a richer ALS input
representation. These supplementary comparisons use the
same single random seed for all four objectives, including
the L1 baseline (\ref{app:e6-loss-results}).
To isolate the contribution of adversarial supervision,
Pix2Pix trained with GAN+L1 is compared with its
generator-only counterpart trained with L1 alone under
both E2 and E6, using matched random seeds.

\textbf{(4) Cross-model spatial error analysis.}

Spatial reconstruction errors are analyzed across the six
models under E6, the richest ALS input configuration
considered in this study, to examine whether common
high-error regions persist even with a broad range of ALS
attributes. We quantify the contribution of these regions
to the total squared elevation error in each scene and
further assess whether regions identified by five models
also exhibit high errors for the remaining model.
Detailed procedures are provided in
Section~\ref{spatial-error-analysis-protocol}.

\begin{table}[ht]
\centering
\caption{Experimental comparisons and their correspondence
to the research questions (RQs) and results sections.}
\label{tab:rq-design}
\small
\setlength{\tabcolsep}{4pt}
\renewcommand{\arraystretch}{1.12}
\begin{tabularx}{\linewidth}
{@{}l>{\raggedright\arraybackslash}X
>{\raggedright\arraybackslash}Xc@{}}
\toprule
RQ & Experimental comparison & Purpose & Section \\
\midrule

1 & ResUNet, Restormer, and Pix2Pix under E1, E2, and E6 &
Assess how input configurations affect elevation accuracy
across models and test scenes. &
\ref{effectiveness-of-representative-input-feature-configurations} \\

1 & ResUNet and Restormer under E2--E5 &
Assess the effects of different ALS attribute groups
on elevation accuracy. &
\ref{effectiveness-of-representative-input-feature-configurations} \\

1 & ResUNet and Restormer under E2 and E7 &
Examine the potential contribution of reference-derived
ground information to elevation accuracy. &
\ref{diagnostic-analysis-using-an-oracle-ground-mask} \\

1, 2 & Six models under E2 and E6 &
Compare elevation accuracy, terrain geometric fidelity,
and model rankings across input configurations and scenes. &
\ref{performance-comparison-of-different-dtm-estimation-architectures} \\

1, 2 & ResUNet trained with L1, L2, or Charbonnier
loss under E2 &
Assess how elevation regression losses affect elevation
accuracy and terrain structure. &
\ref{elevation-regression-losses-and-terrain-structure-preservation} \\

1, 2 & ResUNet trained with L1 alone or with geometric
constraints under E2, with supplementary comparisons
under E6 &
Determine whether improvements in local geometric
fidelity coincide with improvements in elevation accuracy. &
\ref{geometric-constraints-and-terrain-recovery-quality} \\

1, 2 & Matched Pix2Pix generators with and without
adversarial supervision under E2 and E6 &
Isolate the effect of adversarial supervision on
elevation accuracy and local geometric fidelity. &
\ref{additional-effects-of-adversarial-learning} \\

2 & Six models under E6 &
Identify common high-error regions across models and
quantify their contribution to total squared elevation
error. &
\ref{spatial-error-analysis} \\

3 & Six direct estimation models and eight published
OpenGF ground filtering baselines &
Compare the whole-scene elevation accuracy of DTM
products generated by the two approaches. &
\ref{cross-paradigm-comparison-with-ground-filtering-based-dtm-generation} \\

\bottomrule
\end{tabularx}
\end{table}

\subsubsection{Cross-paradigm Comparison with GF Methods}
\label{cross-paradigm-comparison-design}

Beyond comparisons among direct DTM estimation models, we compare the resulting DTM products with published GF results. This comparison uses six direct DTM estimation models and eight representative GF methods.

For direct DTM estimation, the six models under E2 and E6 are evaluated using three random seeds. The five regression models use the L1 objective, whereas Pix2Pix uses GAN+L1.

The eight GF methods comprise four rule-based approaches (PTD, PMF, MCC, and CSF) and four DL-based approaches (PointNet++, KPConv, RandLA-Net, and SCF-Net). Their evaluation results are taken directly from the published OpenGF study \citep{qin2023opengf}, without retraining or rerunning the original algorithms. We compare scene-level RMSE over the full extent of each test area using the same reference DTMs and pixel-wise evaluation protocol for both approaches.

Table~\ref{tab:rq-design} summarizes how each comparison addresses the research questions and identifies the corresponding results in Section~\ref{systematic-evaluation-and-results}.

\FloatBarrier


\subsection{Evaluation Metrics and Analysis Protocol}
\label{evaluation-metrics-and-analysis-protocol}

DTM reconstruction quality is evaluated from three complementary perspectives, including elevation accuracy, terrain geometric and structural fidelity, and the spatial distribution of reconstruction errors. Unless otherwise specified, scene-level metrics from multi-seed experiments are reported as mean $\pm$ sample standard deviation, whereas single-seed results are reported individually. The mathematical definitions and calculation procedures of the evaluation metrics are provided in \ref{app:evaluation-metrics}.

\subsubsection{Elevation Accuracy}
\label{elevation-accuracy-evaluation}

Elevation accuracy is evaluated primarily using
root mean square error (RMSE), supplemented by
mean absolute error (MAE) and the 95th percentile
of absolute elevation errors (P95).

Following the pixel-wise elevation evaluation
protocol of the original OpenGF study
\citep{qin2023opengf}, predicted and reference
DTMs are compared at corresponding pixel locations.
Since all input and reference rasters contain
valid values throughout their spatial extents
after preprocessing
(Section~\ref{reference-dtm-construction}),
no NoData mask is applied. RMSE and MAE are
calculated over all pixels within each test scene,
whereas P95 is estimated using deterministic
random subsampling, as described in
\ref{c.1.-elevation-accuracy}.

A supplementary consistency check verifies that
the pixel-count-weighted RMSE pooled from
non-overlapping tiles agrees with the directly
calculated whole-scene RMSE. Further details are
provided in \ref{app:metric-aggregation}.

\subsubsection{Terrain Geometric and Structural Fidelity}
\label{terrain-geometry-and-structure-evaluation}

Terrain geometric fidelity is evaluated using
slope RMSE and normal angular error. Slope RMSE
quantifies differences in local slope angles
between predicted and reference DTMs, whereas
normal angular error measures the angular
differences between their corresponding surface
normals. Both metrics account for the physical
spatial resolution of OpenGF-R (0.5~m), whereas
the geometric regularizers used during training
are defined in raster-pixel space.

In addition to these local geometric metrics,
three terrain-structure statistics are employed
to characterize aggregate terrain properties,
including the terrain ruggedness index ratio
(TRI ratio), the 95th-percentile gradient ratio
(Gradient P95 ratio), and the high-frequency
radial spectral-power ratio (HF radial
spectral-power ratio).

These statistics characterize terrain roughness,
upper-tail gradient magnitudes, and high-frequency
spectral power, respectively. Values close to
1.0 indicate agreement between the predicted
and reference DTMs in the corresponding aggregate
terrain statistics.

\subsubsection{Spatial Error and Cross-model Difficulty Analysis}
\label{spatial-error-analysis-protocol}

To characterize the spatial distribution of reconstruction errors and identify regions where different models consistently exhibit relatively high errors, the three test scenes are divided into non-overlapping $512\times512$-pixel tiles. Partial tiles at scene boundaries are retained, resulting in 179 tiles in total, including 110 for T1, 20 for T2, and 49 for T3.

Spatial error analysis is conducted using the six models under the unified E6 input configuration. The five regression models are trained using L1, whereas Pix2Pix uses GAN+L1. Using a common input configuration holds the input-feature composition constant while retaining the designated learning objective of each model.

For each model, tile-level RMSE is summarized by the median
across the three random seeds. Within each test scene, tiles
are ranked in ascending order of their median RMSE. The
percentile rank of each tile is calculated as $100r/N$,
where $r$ denotes its rank starting from 1 and $N$ is the
total number of tiles in the scene. Tiles with percentile
ranks at or above 80\% (P80) are classified as relatively
high-error tiles for the corresponding model.

Based on the number of models identifying each
tile as high-error, tiles are classified into
four categories: tiles not identified as high-error
by any model, model-specific high-error tiles
(one or two models), intermediate-consensus tiles
(three models), and candidate common high-error
tiles (at least four models). The latter criterion
is denoted as P80-K4.

To account for the stability of high-error region
identification across random seeds, the final
seed-stabilized baseline set
$\mathcal{D}_{\mathrm{base},s}$ is determined by combining the median-based identification with seed-level consistency. For test scene $s$, the final set is defined as

\begin{equation}
\mathcal{D}_{\mathrm{base},s}
=
\mathcal{D}^{\mathrm{median}}_{P80-K4,s}
\cap
\left\{
t:
\sum_{r=1}^{3}
\mathbb{I}
\left[
t\in\mathcal{D}^{(r)}_{P80-K4,s}
\right]
\geq 2
\right\},
\label{eq:baseline-common-difficult-set}
\end{equation}

where $\mathcal{D}^{\mathrm{median}}_{P80-K4,s}$
denotes the candidate common high-error tiles
identified using the median RMSE across three
seeds, and $\mathcal{D}^{(r)}_{P80-K4,s}$ denotes
the corresponding set identified independently
using seed $r$. The final set therefore contains
tiles classified as common high-error tiles in
the median-based analysis and in at least two
of the three individual seed evaluations.

To quantify the concentration of elevation errors
within the common high-error regions, the Error
Concentration Factor (ECF) is defined as

\begin{equation}
\mathrm{ECF}
=
\frac{
S_{\mathrm{difficult}}/S_{\mathrm{total}}
}{
N_{\mathrm{difficult}}/N_{\mathrm{total}}
},
\label{eq:error-concentration-factor}
\end{equation}

where $S_{\mathrm{difficult}}$ and $S_{\mathrm{total}}$
denote the sum of squared elevation errors (SSE)
within the common high-error regions and the
entire test scene, respectively.
$N_{\mathrm{difficult}}$ and $N_{\mathrm{total}}$
represent the corresponding numbers of evaluated
pixels. An ECF greater than one indicates that
the common high-error regions contribute a larger
proportion of the total SSE than their proportion
of evaluated pixels. For each model, ECF is
calculated separately for each random seed using
the final seed-stabilized baseline set
$\mathcal{D}_{\mathrm{base},s}$ and summarized
by the median across the three seeds.

Additional analyses are conducted to examine the sensitivity and cross-model consistency of the identified regions. Threshold sensitivity analysis compares the final seed-stabilized P80-K4 baseline with eight alternative combinations of three percentile thresholds (P75, P80, and P85) and three consensus requirements (at least three, four, or five models). The alternative candidate sets are derived from median RMSE across three random seeds before seed-level recurrence filtering. Seed-level recurrence analysis separately examines the consistency of candidate-region identification across individual seeds. Inter-model rank correlation analysis uses Spearman's rank correlation coefficient to assess the similarity of tile-level error rankings across different models.

Finally, a leave-one-model-out (LOMO) analysis is
conducted to assess whether common high-error
regions identified by other models also exhibit
high reconstruction errors for a held-out model.
Each of the six models is excluded in turn, and
tiles ranked at or above P80 by at least four of
the remaining five models form the LOMO consensus
set. For each held-out model, we examine the
within-scene RMSE percentile ranks of the selected
tiles and quantify their contribution to its
whole-scene SSE. The SSE contribution is calculated
separately for each random seed and summarized
by the median across the three seeds.

All spatial analyses are conducted separately for the three test scenes. Additional robustness results are provided in \ref{app:spatial-robustness}.


\subsection{Implementation Overview}
\label{implementation-overview}

All models are trained using $256\times256$-pixel patches, corresponding to a spatial extent of $128\times128$~m at the 0.5-m raster resolution. Training is conducted for 4,000 epochs with a nominal effective batch size of 16. Model selection is based on the mean RMSE of fixed
validation patches from the nine validation sub-scenes.

The regression models use the AdamW optimizer, whereas Pix2Pix and its generator-only counterpart use the Adam optimizer. Cosine annealing learning-rate scheduling, automatic mixed precision, and gradient clipping are employed to facilitate stable and efficient training. Detailed optimizer parameters, learning rates, and other training settings are provided in \ref{a.1.-model-training-settings}.

Elevation-valued input attributes are normalized independently for each patch. As described in Section~\ref{input-feature-configurations-and-experimental-comparisons}, E1 uses the minimum value of maxE within each patch as its vertical reference, whereas configurations containing minE use the minimum value of minE. A common scaling factor is derived from the distribution of patch-level elevation standard deviations of the training-set DSM and kept fixed across all architectures, input configurations, and data partitions.

For the five regression models, network predictions
are restored to physical elevation units before the
reconstruction loss is calculated against the
reference DTM in metres. For Pix2Pix and its generator-only control, the
target DTM is normalized using the corresponding
input patch's reference and scaling factor. The
generator content loss is calculated in this
normalized elevation space, which is also used
for the conditional discriminator inputs during
adversarial training. Predictions are restored
to metres during validation and testing.

Non-elevation attributes are preprocessed according to their respective statistical characteristics. Detailed normalization and preprocessing procedures are provided in \ref{a.3.-elevation-normalization-and-preprocessing}.

During inference, each test scene is processed using $256\times256$-pixel sliding windows with a 128-pixel overlap between adjacent windows. Center-weighted fusion is applied to combine overlapping predictions and generate a continuous DTM covering the complete spatial extent of each test scene. Detailed inference settings are provided in \ref{a.4.-inference-and-spatial-evaluation-settings}.

\FloatBarrier


\section{Systematic Evaluation and Results}
\label{systematic-evaluation-and-results}

Following the experimental design outlined in
Section~\ref{experimental-design-and-model-configurations},
we first examine the effects of ALS input representations,
model architectures, and learning objectives on DTM
reconstruction quality. We then investigate the spatial
consistency of reconstruction errors across models and
compare direct DTM estimation with GF-based methods
across the three test scenes.

\subsection{Effects of ALS Input Feature Configurations}
\label{effects-of-als-input-feature-configurations}

We first examine whether incorporating additional ALS
attributes improves elevation accuracy across different
models and test scenes, and then investigate whether
reference-derived ground information provides further
benefits through the Oracle Ground Mask experiment.

\begin{table}[H]
\centering
\small
\setlength{\tabcolsep}{4pt}
\renewcommand{\arraystretch}{1.08}
\caption{Whole-scene elevation accuracy under the main ALS input configurations.}
\label{tab:section4_table_5}
\begin{tabular}{llcccc}
\toprule
Model & Input & Scene & RMSE (m) & MAE (m) & P95 (m) \\
\midrule
ResUNet & E1 & T1 & $0.462\pm0.096$ & $0.207\pm0.028$ & $0.734\pm0.084$ \\
 &  & T2 & $0.747\pm0.080$ & $0.212\pm0.020$ & $0.746\pm0.058$ \\
 &  & T3 & $1.569\pm0.162$ & $0.770\pm0.072$ & $2.957\pm0.346$ \\
\addlinespace[2pt]
ResUNet & E2 & T1 & $0.262\pm0.005$ & $0.134\pm0.003$ & $0.454\pm0.008$ \\
 &  & T2 & $0.872\pm0.159$ & $0.217\pm0.035$ & $0.651\pm0.126$ \\
 &  & T3 & $1.306\pm0.134$ & $0.641\pm0.035$ & $2.621\pm0.244$ \\
\addlinespace[2pt]
ResUNet & E6 & T1 & $0.427\pm0.036$ & $0.236\pm0.016$ & $0.870\pm0.089$ \\
 &  & T2 & $1.209\pm0.165$ & $0.326\pm0.064$ & $1.066\pm0.312$ \\
 &  & T3 & $1.474\pm0.629$ & $0.761\pm0.253$ & $3.063\pm1.535$ \\
\addlinespace[2pt]
Restormer & E1 & T1 & $0.350\pm0.031$ & $0.155\pm0.015$ & $0.595\pm0.078$ \\
 &  & T2 & $0.826\pm0.151$ & $0.173\pm0.028$ & $0.452\pm0.071$ \\
 &  & T3 & $1.144\pm0.142$ & $0.577\pm0.059$ & $2.328\pm0.318$ \\
\addlinespace[2pt]
Restormer & E2 & T1 & $0.191\pm0.012$ & $0.090\pm0.010$ & $0.301\pm0.022$ \\
 &  & T2 & $0.650\pm0.015$ & $0.147\pm0.009$ & $0.443\pm0.053$ \\
 &  & T3 & $1.133\pm0.185$ & $0.535\pm0.048$ & $2.537\pm0.577$ \\
\addlinespace[2pt]
Restormer & E6 & T1 & $0.203\pm0.006$ & $0.095\pm0.003$ & $0.320\pm0.020$ \\
 &  & T2 & $1.121\pm0.173$ & $0.229\pm0.042$ & $0.560\pm0.129$ \\
 &  & T3 & $0.800\pm0.089$ & $0.418\pm0.041$ & $1.705\pm0.195$ \\
\addlinespace[2pt]
Pix2Pix & E1 & T1 & $1.536\pm0.162$ & $0.814\pm0.078$ & $3.303\pm0.356$ \\
 &  & T2 & $2.886\pm0.406$ & $1.411\pm0.192$ & $6.884\pm1.373$ \\
 &  & T3 & $6.227\pm0.401$ & $3.552\pm0.273$ & $15.975\pm1.274$ \\
\addlinespace[2pt]
Pix2Pix & E2 & T1 & $0.868\pm0.049$ & $0.444\pm0.033$ & $1.763\pm0.103$ \\
 &  & T2 & $2.687\pm0.092$ & $1.300\pm0.020$ & $6.389\pm0.234$ \\
 &  & T3 & $6.606\pm0.299$ & $3.696\pm0.168$ & $16.727\pm0.878$ \\
\addlinespace[2pt]
Pix2Pix & E6 & T1 & $0.546\pm0.021$ & $0.293\pm0.010$ & $1.099\pm0.032$ \\
 &  & T2 & $1.430\pm0.196$ & $0.463\pm0.056$ & $1.782\pm0.259$ \\
 &  & T3 & $2.881\pm0.339$ & $1.442\pm0.145$ & $7.163\pm1.018$ \\
\bottomrule
\end{tabular}
\par\smallskip
\begin{minipage}{0.98\linewidth}
\footnotesize\emph{Note:} Values are reported as mean $\pm$ sample standard deviation across three seeds. Pix2Pix uses GAN+L1.
\end{minipage}
\end{table}

\subsubsection{Elevation Accuracy across ALS Input Configurations}
\label{effectiveness-of-representative-input-feature-configurations}

Table~\ref{tab:section4_table_5} compares the whole-scene
elevation accuracy of ResUNet, Restormer, and Pix2Pix
under E1, E2, and E6. Across the evaluated scenes and input configurations,
Restormer achieves lower mean RMSE than ResUNet in every
scene except T2 under E1. Pix2Pix has higher mean RMSE
than both regression models in every scene--configuration
combination. The best-performing input configuration among
E1, E2, and E6 varies across models and scenes. For ResUNet,
E2 performs best in T1 and T3, whereas E1 performs best in
T2. For Restormer, E2 performs best in T1 and T2, whereas
E6 performs best in T3. Pix2Pix achieves its lowest mean
RMSE under E6 in all three scenes.

Table~\ref{tab:section4_table_7} summarizes the paired
differences in whole-scene RMSE between E1 and E2 and
between E2 and E6 using matched random seeds. From E1 to E2, all three models achieve lower mean RMSE
in T1. In T2, RMSE decreases for Restormer and Pix2Pix
but increases for ResUNet. In T3, ResUNet achieves lower
RMSE, Pix2Pix exhibits higher RMSE, and Restormer shows
only a marginal change. The transition from E2 to E6 reveals contrasting responses
across models. Pix2Pix achieves relative reductions in mean RMSE
of 37.14\%, 46.78\%, and 56.39\% in T1, T2, and T3,
respectively.
Conversely, ResUNet exhibits higher mean RMSE in all three
scenes. Restormer shows a slight increase in T1, a larger
increase in T2, and a decrease in T3. Changes in MAE and
P95 follow the same directional patterns as RMSE across
all three models and test scenes in the E2--E6 comparison. Additional comparisons examine the effects of different ALS
attribute groups added to E2 (E3--E5), as reported in
Table~\ref{tab:section4_table_6}
(\ref{effects-of-additional-als-feature-groups}).

In the matched single-seed comparison, adding mean elevation
(E3) reduces RMSE relative to E2 in all three scenes for
Restormer but only in T3 for ResUNet. Adding point density
and elevation variability (E4) increases RMSE for both models
in all three scenes. Adding intensity and echo information
(E5) also increases RMSE in all cases except for Restormer
in T3. The three-seed mean RMSE values for ResUNet exhibit
the same trends as the single-seed results for the E2--E3
comparison across all three scenes.
 
\begin{table}[ht]
\centering
\small
\setlength{\tabcolsep}{4pt}
\renewcommand{\arraystretch}{1.08}
\caption{Paired changes in whole-scene RMSE between main input configurations.}
\label{tab:section4_table_7}
\begin{tabular}{lccc}
\toprule
Model & Scene & E1$\rightarrow$E2 (m) & E2$\rightarrow$E6 (m) \\
\midrule
ResUNet & T1 & $-0.201\pm0.092$ & $0.166\pm0.036$ \\
 & T2 & $0.124\pm0.127$ & $0.337\pm0.322$ \\
 & T3 & $-0.263\pm0.247$ & $0.168\pm0.757$ \\
\addlinespace[2pt]
Restormer & T1 & $-0.159\pm0.040$ & $0.012\pm0.016$ \\
 & T2 & $-0.176\pm0.145$ & $0.471\pm0.158$ \\
 & T3 & $-0.011\pm0.207$ & $-0.333\pm0.182$ \\
\addlinespace[2pt]
Pix2Pix & T1 & $-0.668\pm0.117$ & $-0.322\pm0.037$ \\
 & T2 & $-0.198\pm0.379$ & $-1.257\pm0.260$ \\
 & T3 & $0.379\pm0.482$ & $-3.725\pm0.417$ \\
\addlinespace[2pt]
\bottomrule
\end{tabular}
\par\smallskip
\begin{minipage}{0.98\linewidth}
\footnotesize\emph{Note:} Differences are calculated as the later configuration minus the earlier configuration for corresponding seeds and reported as mean $\pm$ sample standard deviation. Negative values indicate lower RMSE. 
\end{minipage}
\end{table}

\subsubsection{Diagnostic Analysis Using an Oracle Ground Mask}
\label{diagnostic-analysis-using-an-oracle-ground-mask}

Given the varying benefits of additional ALS attributes,
we further examine the potential contribution of
reference-derived ground information to DTM reconstruction.
Table~\ref{tab:section4_table_9} compares the elevation
accuracy of ResUNet and Restormer under E2 and E7.

\begin{table}[ht]
\centering
\small
\setlength{\tabcolsep}{4pt}
\renewcommand{\arraystretch}{1.08}
\caption{Effects of the Oracle Ground Mask on the elevation
accuracy of ResUNet and Restormer across the three test scenes.}
\label{tab:section4_table_9}
\begin{tabular}{llcccc}
\toprule
Model & Input & Scene & RMSE (m) & MAE (m) & P95 (m) \\
\midrule
ResUNet & E2 & T1 & $0.262\pm0.005$ & $0.134\pm0.003$ & $0.454\pm0.008$ \\
 &  & T2 & $0.872\pm0.159$ & $0.217\pm0.035$ & $0.651\pm0.126$ \\
 &  & T3 & $1.306\pm0.134$ & $0.641\pm0.035$ & $2.621\pm0.244$ \\
\addlinespace[2pt]
ResUNet & E7 & T1 & $0.213\pm0.006$ & $0.119\pm0.004$ & $0.405\pm0.012$ \\
 &  & T2 & $0.202\pm0.048$ & $0.093\pm0.010$ & $0.378\pm0.023$ \\
 &  & T3 & $1.293\pm0.032$ & $0.570\pm0.032$ & $2.526\pm0.262$ \\
\addlinespace[2pt]
Restormer & E2 & T1 & $0.191\pm0.012$ & $0.090\pm0.010$ & $0.301\pm0.022$ \\
 &  & T2 & $0.650\pm0.015$ & $0.147\pm0.009$ & $0.443\pm0.053$ \\
 &  & T3 & $1.133\pm0.185$ & $0.535\pm0.048$ & $2.537\pm0.577$ \\
\addlinespace[2pt]
Restormer & E7 & T1 & $0.135\pm0.001$ & $0.065\pm0.001$ & $0.225\pm0.005$ \\
 &  & T2 & $0.141\pm0.008$ & $0.059\pm0.001$ & $0.228\pm0.007$ \\
 &  & T3 & $0.496\pm0.081$ & $0.250\pm0.030$ & $1.026\pm0.206$ \\
\bottomrule
\end{tabular}
\par\smallskip
\begin{minipage}{0.98\linewidth}
\footnotesize\emph{Note:} Values are reported as mean $\pm$
sample standard deviation across three random seeds.
The Oracle Ground Mask in E7 is derived from the reference DTM
and the maximum elevation raster.
\end{minipage}
\end{table}

Both models achieve lower mean RMSE, MAE, and P95 under
E7 than under E2 across all three test scenes. The largest
relative reductions in mean RMSE occur in T2, where RMSE
decreases from 0.872 to 0.202~m for ResUNet and from
0.650 to 0.141~m for Restormer, corresponding to reductions
of 76.78\% and 78.38\%, respectively.

In T1, both models exhibit consistent RMSE reductions
across all three random seeds. In T3, Restormer achieves
a reduction of 56.19\%, from 1.133 to 0.496~m, whereas
ResUNet exhibits only a marginal reduction in mean RMSE,
with mixed changes across individual seeds.

Overall, additional ALS attributes yield mixed effects on
elevation accuracy, whereas reference-derived ground
information reduces mean RMSE across both models and all
three test scenes, with varying degrees of improvement.

\subsection{Comparative Performance of DTM Estimation Models}
\label{performance-comparison-of-different-dtm-estimation-architectures}

We compare all six models under E2 and E6 to examine how their
relative elevation accuracy varies across input configurations and
test scenes. Under both configurations, we also assess whether models with lower
elevation errors reproduce local terrain geometry and overall
terrain structure more accurately.

\subsubsection{Model Performance under E2}
\label{architecture-comparison-under-the-e2-input-configuration}

Table~\ref{tab:section4_table_10} summarizes the whole-scene
elevation accuracy of the six models under E2. Restormer
achieves the lowest mean RMSE in T1 and T2 (0.191 and
0.650~m, respectively), whereas NAFNet achieves the lowest
mean RMSE in T3 (1.015~m). ResUNet consistently achieves
lower mean RMSE than U-Net across all three scenes.
Swin-UNet exhibits higher mean RMSE than the other four
regression models, while Pix2Pix yields the highest mean
RMSE in all three scenes.

\begin{table}[ht]
\centering
\small
\setlength{\tabcolsep}{4pt}
\renewcommand{\arraystretch}{1.08}
\caption{Whole-scene elevation accuracy of the six models under E2.}
\label{tab:section4_table_10}
\begin{tabular}{lcccc}
\toprule
Model & Scene & RMSE (m) & MAE (m) & P95 (m) \\
\midrule
U-Net & T1 & $0.369\pm0.017$ & $0.184\pm0.009$ & $0.664\pm0.020$ \\
 & T2 & $0.997\pm0.083$ & $0.269\pm0.025$ & $0.871\pm0.109$ \\
 & T3 & $1.639\pm0.219$ & $0.833\pm0.079$ & $3.427\pm0.373$ \\
\addlinespace[2pt]
ResUNet & T1 & $0.262\pm0.005$ & $0.134\pm0.003$ & $0.454\pm0.008$ \\
 & T2 & $0.872\pm0.159$ & $0.217\pm0.035$ & $0.651\pm0.126$ \\
 & T3 & $1.306\pm0.134$ & $0.641\pm0.035$ & $2.621\pm0.244$ \\
\addlinespace[2pt]
NAFNet & T1 & $0.262\pm0.017$ & $0.121\pm0.009$ & $0.427\pm0.039$ \\
 & T2 & $1.046\pm0.049$ & $0.212\pm0.007$ & $0.478\pm0.035$ \\
 & T3 & $1.015\pm0.135$ & $0.519\pm0.070$ & $2.194\pm0.476$ \\
\addlinespace[2pt]
Restormer & T1 & $0.191\pm0.012$ & $0.090\pm0.010$ & $0.301\pm0.022$ \\
 & T2 & $0.650\pm0.015$ & $0.147\pm0.009$ & $0.443\pm0.053$ \\
 & T3 & $1.133\pm0.185$ & $0.535\pm0.048$ & $2.537\pm0.577$ \\
\addlinespace[2pt]
Swin-UNet & T1 & $0.833\pm0.012$ & $0.498\pm0.014$ & $1.739\pm0.034$ \\
 & T2 & $1.215\pm0.140$ & $0.431\pm0.054$ & $1.532\pm0.249$ \\
 & T3 & $3.173\pm0.179$ & $1.707\pm0.064$ & $7.424\pm0.656$ \\
\addlinespace[2pt]
Pix2Pix & T1 & $0.868\pm0.049$ & $0.444\pm0.033$ & $1.763\pm0.103$ \\
 & T2 & $2.687\pm0.092$ & $1.300\pm0.020$ & $6.389\pm0.234$ \\
 & T3 & $6.606\pm0.299$ & $3.696\pm0.168$ & $16.727\pm0.878$ \\
\bottomrule
\end{tabular}
\par\smallskip
\begin{minipage}{0.98\linewidth}
\footnotesize\emph{Note:} Values are reported as mean $\pm$ sample standard deviation across three seeds. Pix2Pix uses GAN+L1.
\end{minipage}
\end{table}

The relative performance of the models also varies across
evaluation metrics. In T2, NAFNet achieves lower mean MAE
and P95 than both ResUNet and U-Net despite its higher
mean RMSE.

\subsubsection{Model Performance under E6}
\label{architecture-comparison-under-the-e6-input-configuration}

Table~\ref{tab:e6_architecture_comparison} summarizes the
whole-scene elevation accuracy of the six models under E6.
Restormer achieves the lowest mean RMSE, MAE, and P95 in
all three scenes. ResUNet consistently achieves lower mean
RMSE than U-Net across the three scenes, while NAFNet
achieves the second-lowest mean RMSE in T1 but ranks fifth
in T2. Pix2Pix achieves lower mean RMSE than Swin-UNet in
all three scenes and lower mean RMSE than U-Net in T1 and
NAFNet in T2. Swin-UNet exhibits the highest mean RMSE in
all three scenes.

\begin{table}[ht]
\centering
\small
\setlength{\tabcolsep}{4pt}
\renewcommand{\arraystretch}{1.08}
\caption{Whole-scene elevation accuracy of the six models under E6.}
\label{tab:e6_architecture_comparison}
\begin{tabular}{lcccc}
\toprule
Model & Scene & RMSE (m) & MAE (m) & P95 (m) \\
\midrule
U-Net & T1 & $0.648\pm0.059$ & $0.365\pm0.027$ & $1.446\pm0.177$ \\
 & T2 & $1.350\pm0.237$ & $0.362\pm0.066$ & $1.029\pm0.200$ \\
 & T3 & $1.887\pm0.403$ & $1.002\pm0.189$ & $4.077\pm1.129$ \\
\addlinespace[2pt]
ResUNet & T1 & $0.427\pm0.036$ & $0.236\pm0.016$ & $0.870\pm0.089$ \\
 & T2 & $1.209\pm0.165$ & $0.326\pm0.064$ & $1.066\pm0.312$ \\
 & T3 & $1.474\pm0.629$ & $0.761\pm0.253$ & $3.063\pm1.535$ \\
\addlinespace[2pt]
NAFNet & T1 & $0.297\pm0.006$ & $0.143\pm0.004$ & $0.526\pm0.020$ \\
 & T2 & $1.438\pm0.122$ & $0.329\pm0.033$ & $0.881\pm0.225$ \\
 & T3 & $1.625\pm0.199$ & $0.725\pm0.046$ & $3.087\pm0.353$ \\
\addlinespace[2pt]
Restormer & T1 & $0.203\pm0.006$ & $0.095\pm0.003$ & $0.320\pm0.020$ \\
 & T2 & $1.121\pm0.173$ & $0.229\pm0.042$ & $0.560\pm0.129$ \\
 & T3 & $0.800\pm0.089$ & $0.418\pm0.041$ & $1.705\pm0.195$ \\
\addlinespace[2pt]
Swin-UNet & T1 & $0.794\pm0.035$ & $0.473\pm0.023$ & $1.699\pm0.074$ \\
 & T2 & $1.474\pm0.326$ & $0.484\pm0.091$ & $1.749\pm0.327$ \\
 & T3 & $3.673\pm0.065$ & $1.953\pm0.030$ & $9.324\pm0.126$ \\
\addlinespace[2pt]
Pix2Pix & T1 & $0.546\pm0.021$ & $0.293\pm0.010$ & $1.099\pm0.032$ \\
 & T2 & $1.430\pm0.196$ & $0.463\pm0.056$ & $1.782\pm0.259$ \\
 & T3 & $2.881\pm0.339$ & $1.442\pm0.145$ & $7.163\pm1.018$ \\
\bottomrule
\end{tabular}
\par\smallskip
\begin{minipage}{0.98\linewidth}
\footnotesize\emph{Note:} Values are reported as mean $\pm$ sample standard deviation across three seeds. Pix2Pix uses GAN+L1.
\end{minipage}
\end{table}

The relative performance of the models also varies across
elevation error metrics. In T2, NAFNet ranks fifth in terms
of mean RMSE (1.438~m) but second in terms of mean P95
(0.881~m). Similarly, in T3, ResUNet achieves lower mean
RMSE than NAFNet (1.474 versus 1.625~m) but higher mean
MAE (0.761 versus 0.725~m).

\subsubsection{Cross-Configuration and Cross-Scene Performance Consistency}
\label{cross-configuration-comparison-of-relative-architectural-performance}

To examine the consistency of relative model performance
across input configurations and test scenes,
Table~\ref{tab:model_rankings_e2_e6} summarizes the RMSE
rankings of the six models under E2 and E6.

\begin{table}[H]
\centering
\caption{RMSE rankings of the six models under the E2 and E6
input configurations across the three test scenes.}
\label{tab:model_rankings_e2_e6}
\small
\begin{tabular}{ccccccc}
\toprule
Model & E2-T1 & E2-T2 & E2-T3 & E6-T1 & E6-T2 & E6-T3 \\
\midrule
Restormer  & 1 & 1 & 2 & 1 & 1 & 1 \\
ResUNet    & 2 & 2 & 3 & 3 & 2 & 2 \\
NAFNet     & 3 & 4 & 1 & 2 & 5 & 3 \\
U-Net      & 4 & 3 & 4 & 5 & 3 & 4 \\
Swin-UNet  & 5 & 5 & 5 & 6 & 6 & 6 \\
Pix2Pix    & 6 & 6 & 6 & 4 & 4 & 5 \\
\bottomrule
\end{tabular}

\vspace{2mm}
\begin{minipage}{0.95\linewidth}
\footnotesize
\emph{Note:} Rankings are based on unrounded mean RMSE
values across three random seeds, with rank 1 indicating
the lowest RMSE.
\end{minipage}
\end{table}

Restormer and ResUNet exhibit relatively stable rankings
across input configurations and test scenes. Restormer
achieves rank 1 in five of the six scene--configuration
comparisons and rank 2 in the remaining one, while ResUNet
consistently occupies ranks 2--3. U-Net occupies ranks 3--5.
NAFNet exhibits the largest variation in relative performance,
ranging from rank 1 under E2 in T3 to rank 5 under E6 in T2.

The transition from E2 to E6 leads to contrasting ranking
changes for Swin-UNet and Pix2Pix. Swin-UNet drops from
rank 5 to rank 6 in all three scenes, whereas Pix2Pix
improves from rank 6 to rank 4 in T1 and T2 and to
rank 5 in T3.

Changes in relative rankings do not always coincide with
changes in absolute elevation accuracy. For example,
ResUNet improves from rank 3 to rank 2 in T3 despite
an increase in mean RMSE from 1.306 to 1.474~m. Similarly,
Restormer retains rank 1 in T1 and T2 despite increases
in mean RMSE in both scenes.

Overall, the stability of model rankings varies across
models, and improvements in relative ranking do not
necessarily indicate improvements in elevation accuracy.

\subsubsection{Terrain Geometric and Structural Fidelity}
\label{terrain-structure-statistics-under-representative-input-configurations}

To examine whether elevation-accuracy rankings are reflected
in terrain geometric and structural fidelity, we compare
local geometric errors and aggregate terrain statistics
across the six models under E2 and E6.
Tables~\ref{tab:geometry-e2-all} and~\ref{tab:section4_table_8}
summarize the corresponding results, respectively.

\begin{table}[ht]
\centering
\small
\setlength{\tabcolsep}{3pt}
\renewcommand{\arraystretch}{1.08}
\caption{Terrain geometric metrics and structure ratios of the six models under E2.}
\label{tab:geometry-e2-all}
\resizebox{\linewidth}{!}{%
\begin{tabular}{lcccccc}
\toprule
Model & Scene & \shortstack{Slope RMSE\\($^\circ$)} & \shortstack{Normal angular\\error ($^\circ$)} & TRI ratio & \shortstack{Gradient P95\\ratio} & \shortstack{HF radial\\spectral-power ratio} \\
\midrule
U-Net & T1 & $4.91\pm0.20$ & $5.19\pm0.21$ & $1.0345\pm0.0135$ & $1.0141\pm0.0114$ & $0.9991\pm0.0004$ \\
 & T2 & $4.55\pm0.24$ & $3.29\pm0.17$ & $1.3570\pm0.1169$ & $1.0014\pm0.0370$ & $1.0509\pm0.0329$ \\
 & T3 & $10.68\pm0.69$ & $12.65\pm0.87$ & $1.3558\pm0.0776$ & $1.3866\pm0.0941$ & $1.0104\pm0.0122$ \\
\addlinespace[2pt]
ResUNet & T1 & $4.46\pm0.07$ & $4.76\pm0.07$ & $1.1148\pm0.0055$ & $1.0051\pm0.0032$ & $0.9990\pm0.0003$ \\
 & T2 & $4.02\pm0.12$ & $3.10\pm0.08$ & $1.7887\pm0.0140$ & $1.0034\pm0.0058$ & $1.0886\pm0.0083$ \\
 & T3 & $8.78\pm0.62$ & $10.35\pm0.79$ & $1.4199\pm0.0790$ & $1.1616\pm0.0545$ & $0.9983\pm0.0024$ \\
\addlinespace[2pt]
NAFNet & T1 & $4.11\pm0.14$ & $4.38\pm0.16$ & $0.9960\pm0.0019$ & $0.9805\pm0.0011$ & $0.9984\pm0.0002$ \\
 & T2 & $3.66\pm0.08$ & $2.82\pm0.07$ & $1.2614\pm0.0208$ & $0.9713\pm0.0069$ & $1.0060\pm0.0026$ \\
 & T3 & $6.95\pm0.16$ & $7.79\pm0.23$ & $1.0714\pm0.0137$ & $1.0235\pm0.0167$ & $1.0089\pm0.0024$ \\
\addlinespace[2pt]
Restormer & T1 & $3.22\pm0.10$ & $3.39\pm0.12$ & $0.9820\pm0.0024$ & $0.9847\pm0.0015$ & $0.9982\pm0.0009$ \\
 & T2 & $2.81\pm0.13$ & $2.09\pm0.13$ & $1.0621\pm0.0470$ & $0.9750\pm0.0044$ & $0.9960\pm0.0046$ \\
 & T3 & $6.23\pm0.35$ & $6.65\pm0.47$ & $1.0199\pm0.0175$ & $0.9930\pm0.0184$ & $0.9944\pm0.0017$ \\
\addlinespace[2pt]
Swin-UNet & T1 & $10.41\pm0.61$ & $11.62\pm0.72$ & $1.2401\pm0.0369$ & $1.1746\pm0.0672$ & $1.0029\pm0.0014$ \\
 & T2 & $8.55\pm0.59$ & $6.28\pm0.58$ & $2.0849\pm0.2959$ & $1.1775\pm0.0548$ & $1.4209\pm0.1367$ \\
 & T3 & $15.43\pm0.28$ & $17.66\pm0.36$ & $1.7765\pm0.0395$ & $1.8172\pm0.0699$ & $1.0364\pm0.0009$ \\
\addlinespace[2pt]
Pix2Pix & T1 & $11.08\pm1.76$ & $11.26\pm1.96$ & $1.6237\pm0.3286$ & $1.2406\pm0.1279$ & $1.0031\pm0.0093$ \\
 & T2 & $14.69\pm1.65$ & $10.65\pm1.43$ & $5.1250\pm1.3899$ & $2.8785\pm0.4004$ & $2.9554\pm1.3849$ \\
 & T3 & $19.80\pm1.58$ & $23.40\pm2.09$ & $2.6093\pm0.5682$ & $2.5518\pm0.2440$ & $1.0568\pm0.0108$ \\
\bottomrule
\end{tabular}%
}
\par\smallskip
\begin{minipage}{0.98\linewidth}
\footnotesize\emph{Note:} All results are whole-scene mean $\pm$ sample standard deviation across three seeds. A ratio of one indicates agreement in the corresponding aggregate statistic. HF denotes high-frequency.
\end{minipage}
\end{table}

\begin{table}[ht]
\centering
\small
\setlength{\tabcolsep}{3pt}
\renewcommand{\arraystretch}{1.08}
\caption{Terrain geometric metrics and structure ratios of the six models under E6.}
\label{tab:section4_table_8}
\resizebox{\linewidth}{!}{%
\begin{tabular}{lcccccc}
\toprule
Model & Scene & \shortstack{Slope RMSE\\($^\circ$)} & \shortstack{Normal angular\\error ($^\circ$)} & TRI ratio & \shortstack{Gradient P95\\ratio} & \shortstack{HF radial\\spectral-power ratio} \\
\midrule
U-Net & T1 & $5.74\pm0.09$ & $6.42\pm0.11$ & $1.0638\pm0.0034$ & $1.0402\pm0.0015$ & $0.9987\pm0.0010$ \\
 & T2 & $4.89\pm0.26$ & $3.75\pm0.09$ & $1.4085\pm0.0103$ & $1.0148\pm0.0235$ & $1.0398\pm0.0115$ \\
 & T3 & $10.62\pm0.47$ & $13.05\pm0.63$ & $1.3179\pm0.0417$ & $1.3348\pm0.0725$ & $1.0141\pm0.0058$ \\
\addlinespace[2pt]
ResUNet & T1 & $5.55\pm0.14$ & $6.31\pm0.15$ & $1.1780\pm0.0064$ & $1.0326\pm0.0051$ & $0.9989\pm0.0009$ \\
 & T2 & $5.00\pm0.48$ & $3.91\pm0.22$ & $2.0828\pm0.0788$ & $1.0736\pm0.0552$ & $1.1469\pm0.0160$ \\
 & T3 & $9.65\pm0.68$ & $11.99\pm0.97$ & $1.4606\pm0.0435$ & $1.2125\pm0.0663$ & $1.0015\pm0.0069$ \\
\addlinespace[2pt]
NAFNet & T1 & $4.46\pm0.11$ & $4.83\pm0.14$ & $1.0111\pm0.0042$ & $0.9822\pm0.0017$ & $0.9984\pm0.0005$ \\
 & T2 & $4.08\pm0.03$ & $3.20\pm0.07$ & $1.4012\pm0.0364$ & $0.9940\pm0.0127$ & $1.0327\pm0.0133$ \\
 & T3 & $7.40\pm0.14$ & $8.38\pm0.25$ & $1.0721\pm0.0169$ & $1.0063\pm0.0214$ & $0.9901\pm0.0067$ \\
\addlinespace[2pt]
Restormer & T1 & $3.30\pm0.06$ & $3.48\pm0.09$ & $0.9810\pm0.0021$ & $0.9836\pm0.0005$ & $0.9993\pm0.0006$ \\
 & T2 & $3.27\pm0.17$ & $2.25\pm0.12$ & $1.0706\pm0.0423$ & $0.9936\pm0.0086$ & $1.0034\pm0.0093$ \\
 & T3 & $5.97\pm0.38$ & $6.44\pm0.43$ & $1.0065\pm0.0111$ & $0.9861\pm0.0127$ & $0.9991\pm0.0025$ \\
\addlinespace[2pt]
Swin-UNet & T1 & $10.33\pm0.22$ & $11.54\pm0.23$ & $1.2412\pm0.0168$ & $1.2078\pm0.0391$ & $1.0016\pm0.0013$ \\
 & T2 & $8.10\pm0.23$ & $6.24\pm0.12$ & $2.1464\pm0.1063$ & $1.1810\pm0.0306$ & $1.3687\pm0.0561$ \\
 & T3 & $15.56\pm0.31$ & $18.16\pm0.43$ & $1.7491\pm0.0199$ & $1.8310\pm0.0581$ & $1.0347\pm0.0029$ \\
\addlinespace[2pt]
Pix2Pix & T1 & $7.70\pm0.31$ & $8.36\pm0.26$ & $1.3489\pm0.0350$ & $1.0739\pm0.0057$ & $1.0011\pm0.0006$ \\
 & T2 & $7.34\pm0.71$ & $6.06\pm0.54$ & $3.0361\pm0.3461$ & $1.3340\pm0.0959$ & $1.5967\pm0.1870$ \\
 & T3 & $11.44\pm0.36$ & $14.39\pm0.49$ & $1.7074\pm0.0573$ & $1.3523\pm0.0489$ & $1.0248\pm0.0071$ \\
\addlinespace[2pt]
\bottomrule
\end{tabular}%
}
\par\smallskip
\begin{minipage}{0.98\linewidth}
\footnotesize\emph{Note:} All results are whole-scene mean $\pm$ sample standard deviation across three seeds. A ratio of one indicates agreement in the corresponding aggregate statistic. HF denotes high-frequency.
\end{minipage}
\end{table}

Restormer consistently achieves the lowest mean slope RMSE
and normal angular error across all three test scenes under
both E2 and E6, followed by NAFNet. Both models maintain
ranks 1 and 2, respectively, for both geometric metrics
across all six scene--configuration comparisons. U-Net and
ResUNet generally exhibit intermediate geometric errors,
whereas Swin-UNet and Pix2Pix consistently exhibit larger
errors than the other four models.

The relative performance of the models differs between
elevation accuracy and local geometric fidelity. Although
NAFNet occupies ranks 1--5 in terms of mean elevation RMSE,
it consistently maintains rank 2 for both geometric metrics.
In T3 under E2, NAFNet achieves the lowest mean elevation
RMSE (1.015~m), followed by Restormer (1.133~m). However,
Restormer achieves lower mean slope RMSE ($6.23^\circ$
versus $6.95^\circ$) and normal angular error ($6.65^\circ$
versus $7.79^\circ$) than NAFNet. Both geometric errors
are lower for Restormer in each of the three matched runs.
Similarly, in T2 under E6, ResUNet achieves lower mean
elevation RMSE than NAFNet (1.209 versus 1.438~m) but
exhibits larger slope and normal angular errors.

The effects of additional ALS attributes on terrain
geometric fidelity also vary across models. From E2 to E6,
Pix2Pix achieves lower mean slope RMSE and normal angular
error in all three scenes, whereas ResUNet and NAFNet
exhibit increases in both metrics across all three scenes.
Restormer exhibits lower geometric errors in T3 but slightly
higher errors in T1 and T2.

The terrain-structure statistics reveal further differences
among models. Restormer and NAFNet generally maintain
TRI, Gradient P95, and HF radial spectral-power ratios
close to one in T1 and T3. Several models exhibit pronounced
deviations in terrain roughness and high-frequency spectral
power in T2, despite its relatively gentle reference terrain.
For Pix2Pix, all three structure ratios move closer to one
under E6 than under E2 across the three scenes. In T2,
its mean TRI ratio decreases from 5.1250 to 3.0361, the
Gradient P95 ratio decreases from 2.8785 to 1.3340, and
the HF radial spectral-power ratio decreases from 2.9554
to 1.5967. Nevertheless, substantial deviations from the
reference terrain remain.

\begin{figure}[ht]
    \setlength{\abovecaptionskip}{0.cm}
    \setlength{\belowcaptionskip}{-0.cm}
    \centering
    \includegraphics[width=0.98\linewidth]{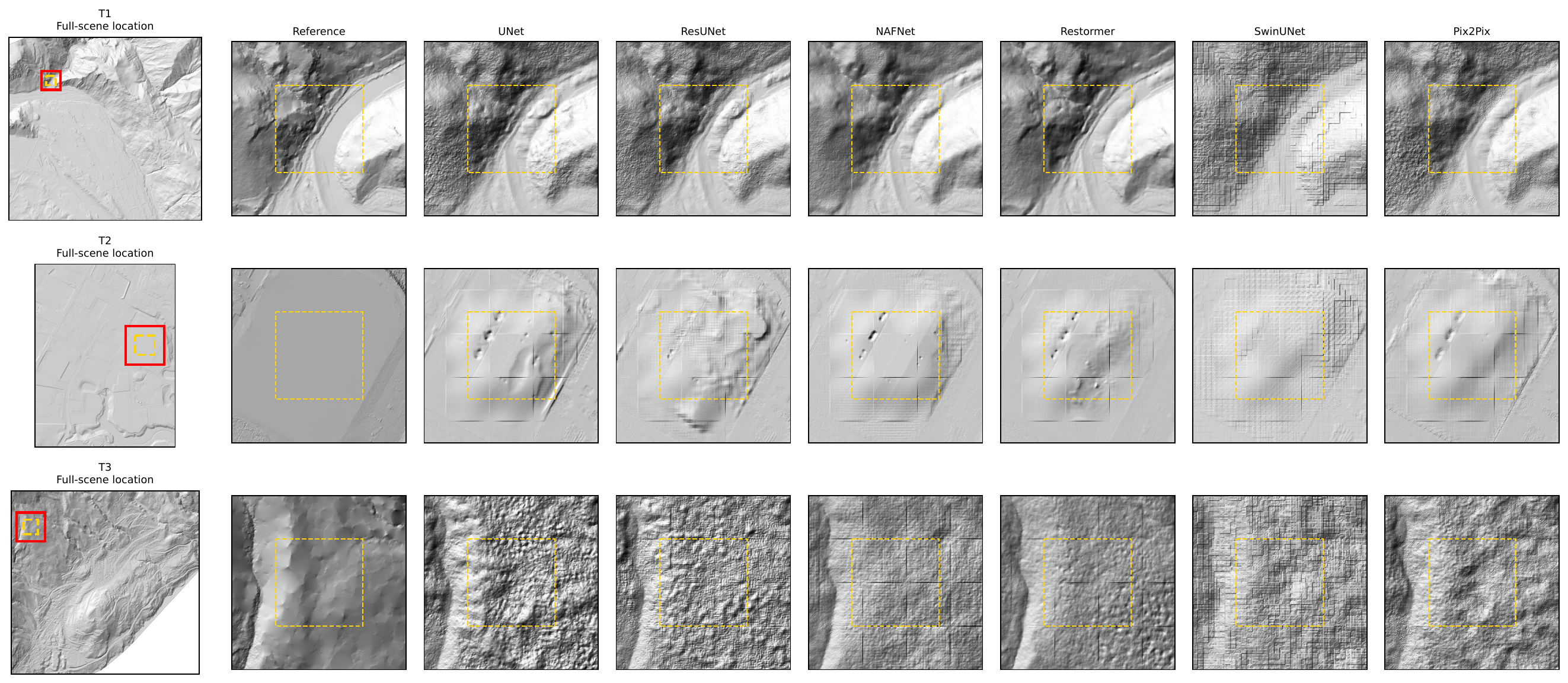}
    \caption{Local terrain reconstruction in high-error regions
identified using Restormer-E6 across T1--T3. The first column
shows the $512\times512$-pixel context regions (red outlines)
and $256\times256$-pixel high-error cores (yellow dashed
outlines). The remaining columns show hillshades of the
reference DTMs and predictions from the six models under E6.}
    \label{fig:local_high_error_context}
\end{figure}

Figure~\ref{fig:local_high_error_context} compares
hillshade representations of the reference DTMs
and the six model predictions under E6 in high-error
regions selected using Restormer-E6
(\ref{a.4.-inference-and-spatial-evaluation-settings}). In T1, the major terrain features
are generally recognizable across the six predictions,
although differences in terrain boundaries and local
surface morphology are apparent. Swin-UNet exhibits
particularly noticeable grid-like artifacts. In T2, the reference terrain within the highlighted region
is relatively flat and continuous, whereas several models
produce localized surface irregularities and distinct
elevated structures that are absent from the reference DTM.
In T3, the reference terrain exhibits a relatively smooth
mountain slope, while all six models introduce varying
degrees of irregular surface fluctuations. These deviations
are particularly pronounced in the U-Net and ResUNet
predictions. Grid-like artifacts are also visible in the
Swin-UNet prediction. Despite differences in the magnitude and spatial patterns
of reconstruction errors, the six models exhibit common
difficulties in recovering the local terrain morphology
in these selected regions.

Overall, Restormer achieves the lowest mean elevation RMSE
in five of the six scene--configuration comparisons and
the lowest mean slope RMSE and normal angular error in
all six. The relative rankings of other models vary across
input configurations, scenes, and evaluation metrics.
Although elevation accuracy generally agrees with local
geometric fidelity among the top-performing models,
differences in terrain-structure statistics and local
surface morphology indicate that elevation accuracy alone
does not fully characterize terrain reconstruction quality.

\subsection{Effects of Learning Objectives on Elevation Accuracy and Terrain Geometric Fidelity}
\label{learning-objectives-and-terrain-recovery-quality}

We examine how different learning objectives affect
elevation accuracy and terrain geometric fidelity.
Using ResUNet, we compare pixel-wise elevation regression
losses and investigate the effects of gradient and
surface-normal constraints, primarily under E2.
We further assess the contribution of adversarial
supervision by comparing Pix2Pix with its generator-only
counterpart under E2 and E6.

\subsubsection{Elevation Regression Losses}
\label{elevation-regression-losses-and-terrain-structure-preservation}

Tables~\ref{tab:section4_table_13} and
\ref{tab:section4_table_14} compare the whole-scene
elevation accuracy and terrain-structure statistics,
respectively, of ResUNet under E2 using L1, L2,
and Charbonnier losses.

\begin{table}[ht]
\centering
\small
\setlength{\tabcolsep}{4pt}
\renewcommand{\arraystretch}{1.08}
\caption{Whole-scene elevation accuracy of ResUNet-E2 under different regression losses.}
\label{tab:section4_table_13}
\begin{tabular}{lcccc}
\toprule
Objective & Scene & RMSE (m) & MAE (m) & P95 (m) \\
\midrule
L1 & T1 & $0.262\pm0.005$ & $0.134\pm0.003$ & $0.454\pm0.008$ \\
 & T2 & $0.872\pm0.159$ & $0.217\pm0.035$ & $0.651\pm0.126$ \\
 & T3 & $1.306\pm0.134$ & $0.641\pm0.035$ & $2.621\pm0.244$ \\
\addlinespace[2pt]
L2 & T1 & $0.378\pm0.022$ & $0.193\pm0.006$ & $0.638\pm0.013$ \\
 & T2 & $0.973\pm0.151$ & $0.332\pm0.052$ & $1.127\pm0.282$ \\
 & T3 & $1.977\pm0.404$ & $0.964\pm0.169$ & $4.363\pm1.278$ \\
\addlinespace[2pt]
Charbonnier & T1 & $0.268\pm0.008$ & $0.139\pm0.003$ & $0.461\pm0.017$ \\
 & T2 & $0.825\pm0.156$ & $0.215\pm0.035$ & $0.669\pm0.127$ \\
 & T3 & $1.332\pm0.471$ & $0.655\pm0.157$ & $2.743\pm1.092$ \\
\bottomrule
\end{tabular}
\par\smallskip
\begin{minipage}{0.98\linewidth}
\footnotesize\emph{Note:} Whole-scene results, reported as mean $\pm$ sample standard deviation across three random seeds.
\end{minipage}
\end{table}

L1 yields the lowest mean RMSE, MAE, and P95 in T1 and T3.
In T2, Charbonnier yields a lower mean RMSE than L1 (0.825 versus
0.872~m) but a higher mean P95 (0.669 versus 0.651~m). The RMSE
reduction occurs in two of the three matched runs. L2 yields the
highest mean RMSE, MAE, and P95 in all three scenes, with the
largest absolute increase in RMSE relative to L1 in T3.

L1 and Charbonnier produce similar aggregate terrain statistics
(Table~\ref{tab:section4_table_14}). L2 yields the highest mean TRI
ratio in every scene. The largest departure from the reference
roughness occurs in T2, where the mean TRI ratio reaches 2.9083
and the mean HF radial spectral-power ratio reaches 1.2796.

\begin{table}[!htbp]
\centering
\small
\setlength{\tabcolsep}{4pt}
\renewcommand{\arraystretch}{1.08}
\caption{Terrain-structure statistics of ResUNet-E2 under different regression losses.}
\label{tab:section4_table_14}
\begin{tabular}{lcccc}
\toprule
Objective & Scene & TRI ratio & \shortstack{Gradient P95\\ratio} & \shortstack{HF radial\\spectral-power ratio} \\
\midrule
L1 & T1 & $1.1148\pm0.0055$ & $1.0051\pm0.0032$ & $0.9990\pm0.0003$ \\
 & T2 & $1.7887\pm0.0140$ & $1.0034\pm0.0058$ & $1.0886\pm0.0083$ \\
 & T3 & $1.4199\pm0.0790$ & $1.1616\pm0.0545$ & $0.9983\pm0.0024$ \\
\addlinespace[2pt]
L2 & T1 & $1.2090\pm0.0027$ & $1.0224\pm0.0052$ & $1.0009\pm0.0015$ \\
 & T2 & $2.9083\pm0.1360$ & $1.1058\pm0.0179$ & $1.2796\pm0.0226$ \\
 & T3 & $1.6444\pm0.0767$ & $1.3474\pm0.0385$ & $1.0031\pm0.0101$ \\
\addlinespace[2pt]
Charbonnier & T1 & $1.1236\pm0.0078$ & $1.0018\pm0.0015$ & $0.9980\pm0.0004$ \\
 & T2 & $1.8224\pm0.0505$ & $0.9979\pm0.0128$ & $1.0916\pm0.0132$ \\
 & T3 & $1.4310\pm0.0537$ & $1.1565\pm0.0364$ & $1.0023\pm0.0025$ \\
\bottomrule
\end{tabular}
\par\smallskip
\begin{minipage}{0.98\linewidth}
\footnotesize\emph{Note:} Whole-scene results, reported as mean $\pm$ sample standard deviation across three random seeds. A ratio of 1 indicates agreement in the corresponding aggregate terrain statistic.
\end{minipage}
\end{table}

\subsubsection{Geometric Regularization and Terrain-Recovery Quality}
\label{geometric-constraints-and-terrain-recovery-quality}

We assess the effects of gradient and surface-normal constraints
by adding them separately and jointly to the L1 objective for
ResUNet under E2. Tables~\ref{tab:section4_table_15},
\ref{tab:section4_table_16}, and
\ref{tab:resunet_e2_geometry_structure} report elevation accuracy,
local geometric errors, and terrain-structure statistics, respectively.

The effects on elevation accuracy vary across scenes (Table~\ref{tab:section4_table_15}). In T1,
L1+Grad and L1+Grad+Normal both reduce mean elevation RMSE
from 0.262 to approximately 0.230~m. In T2, L1+Normal yields
the lowest mean RMSE and MAE, while L1+Grad+Normal yields
the lowest mean P95. In T3, all three regularized objectives
increase elevation RMSE relative to L1 in every matched run.

\begin{table}[ht]
\centering
\small
\setlength{\tabcolsep}{4pt}
\renewcommand{\arraystretch}{1.08}
\caption{Whole-scene elevation accuracy of ResUNet-E2 under geometric regularization.}
\label{tab:section4_table_15}
\begin{tabular}{lcccc}
\toprule
Objective & Scene & RMSE (m) & MAE (m) & P95 (m) \\
\midrule
L1 & T1 & $0.262\pm0.005$ & $0.134\pm0.003$ & $0.454\pm0.008$ \\
 & T2 & $0.872\pm0.159$ & $0.217\pm0.035$ & $0.651\pm0.126$ \\
 & T3 & $1.306\pm0.134$ & $0.641\pm0.035$ & $2.621\pm0.244$ \\
\addlinespace[2pt]
L1+Grad & T1 & $0.230\pm0.013$ & $0.117\pm0.008$ & $0.394\pm0.040$ \\
 & T2 & $0.975\pm0.106$ & $0.223\pm0.009$ & $0.633\pm0.026$ \\
 & T3 & $2.083\pm0.201$ & $0.864\pm0.099$ & $4.387\pm0.679$ \\
\addlinespace[2pt]
L1+Normal & T1 & $0.279\pm0.042$ & $0.147\pm0.031$ & $0.499\pm0.102$ \\
 & T2 & $0.818\pm0.217$ & $0.208\pm0.044$ & $0.631\pm0.108$ \\
 & T3 & $1.702\pm0.084$ & $0.783\pm0.021$ & $3.510\pm0.143$ \\
\addlinespace[2pt]
L1+Grad+Normal & T1 & $0.230\pm0.016$ & $0.118\pm0.012$ & $0.386\pm0.039$ \\
 & T2 & $0.918\pm0.096$ & $0.212\pm0.007$ & $0.620\pm0.060$ \\
 & T3 & $2.098\pm0.629$ & $0.863\pm0.188$ & $4.462\pm1.517$ \\
\bottomrule
\end{tabular}
\par\smallskip
\begin{minipage}{0.98\linewidth}
\footnotesize\emph{Note:} Whole-scene results, reported as mean $\pm$ sample standard deviation across three random seeds.
\end{minipage}
\end{table}

\begin{table}[H]
\centering
\small
\setlength{\tabcolsep}{4pt}
\renewcommand{\arraystretch}{1.08}
\caption{Local geometric errors of ResUNet-E2 under geometric regularization.}
\label{tab:section4_table_16}
\begin{tabular}{lccc}
\toprule
Objective & Scene & Slope RMSE ($^\circ$) & \shortstack{Normal angular\\error ($^\circ$)} \\
\midrule
L1 & T1 & $4.46\pm0.07$ & $4.76\pm0.07$ \\
 & T2 & $4.02\pm0.12$ & $3.10\pm0.08$ \\
 & T3 & $8.78\pm0.62$ & $10.35\pm0.79$ \\
\addlinespace[2pt]
L1+Grad & T1 & $3.43\pm0.07$ & $3.56\pm0.05$ \\
 & T2 & $3.36\pm0.15$ & $2.23\pm0.01$ \\
 & T3 & $6.39\pm0.13$ & $6.70\pm0.23$ \\
\addlinespace[2pt]
L1+Normal & T1 & $3.93\pm0.14$ & $4.16\pm0.18$ \\
 & T2 & $3.59\pm0.31$ & $2.60\pm0.15$ \\
 & T3 & $7.59\pm0.32$ & $8.64\pm0.43$ \\
\addlinespace[2pt]
L1+Grad+Normal & T1 & $3.41\pm0.07$ & $3.53\pm0.05$ \\
 & T2 & $3.29\pm0.04$ & $2.20\pm0.04$ \\
 & T3 & $6.46\pm0.09$ & $6.70\pm0.05$ \\
\bottomrule
\end{tabular}
\par\smallskip
\begin{minipage}{0.98\linewidth}
\footnotesize\emph{Note:} Whole-scene results, reported as mean $\pm$ sample standard deviation across three random seeds.
\end{minipage}
\end{table}

In contrast, all three regularized objectives reduce both slope
RMSE and normal angular error relative to L1 in every scene
and for each matched seed (Table~\ref{tab:section4_table_16}). L1+Grad+Normal yields the lowest
mean errors for both geometric metrics in T1 and T2. In T3,
L1+Grad reduces mean slope RMSE from $8.78^\circ$ to
$6.39^\circ$ and mean normal angular error from
$10.35^\circ$ to $6.70^\circ$, while mean elevation
RMSE increases from 1.306 to 2.083~m.

\begin{figure}[H]
    \setlength{\abovecaptionskip}{0.cm}
    \setlength{\belowcaptionskip}{-0.cm}
    \centering
    \includegraphics[width=0.9\linewidth]{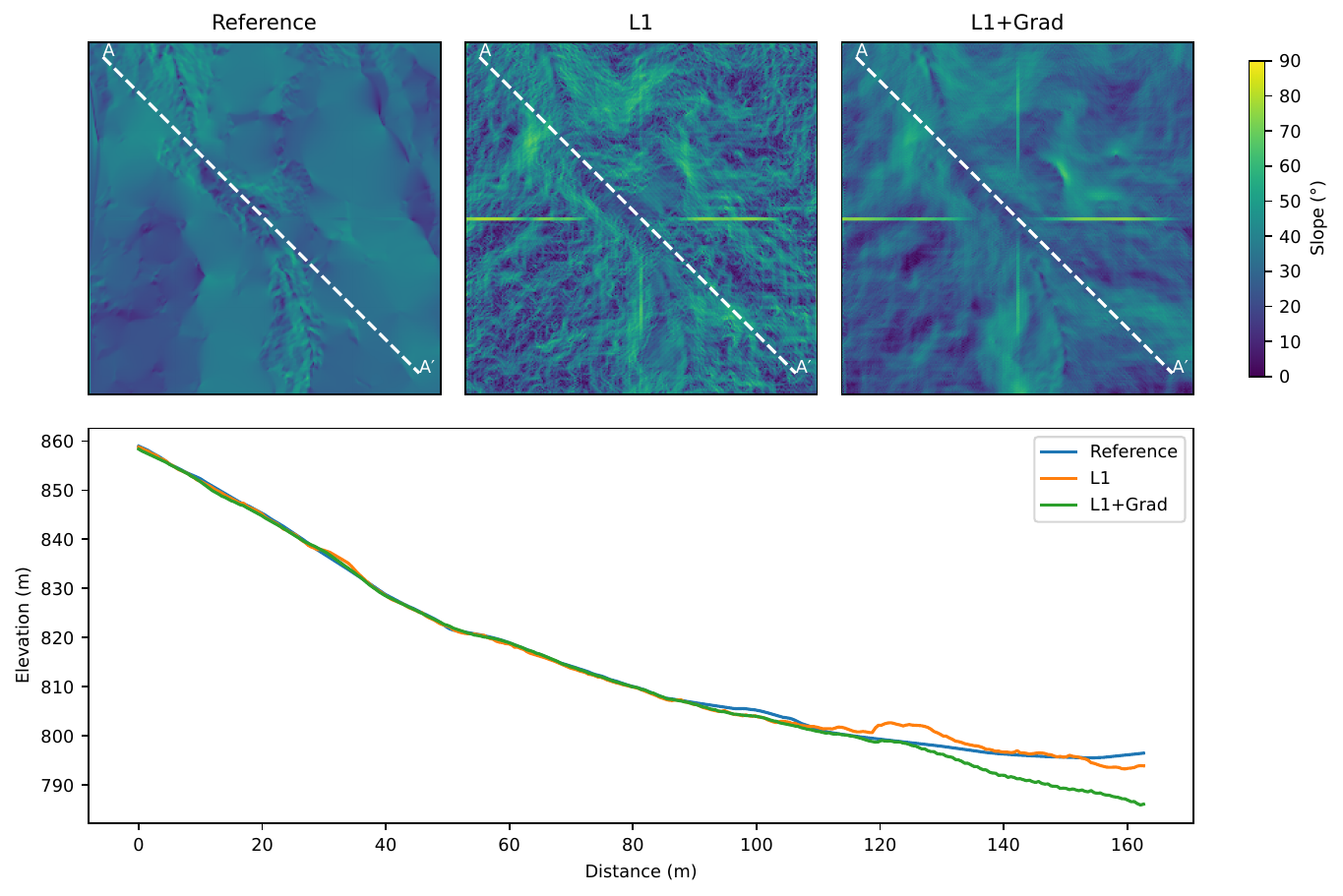}
    \caption{Reference and predicted slopes (top) and elevation
    profiles along A--A$'$ (bottom) in a high-error region of T3.
    Predictions are from ResUNet-E2 trained with L1 or L1+Grad.}
    \label{fig:loss_geometry_profile_t3}
\end{figure}

Figure~\ref{fig:loss_geometry_profile_t3} illustrates these
contrasting changes in T3. The L1+Grad slope map exhibits
less fine-scale variation and more closely resembles the
reference slope map than the L1 prediction, although a
narrow horizontal band appears in both predictions.
Along the A--A$'$ profile on the hillslope, both predictions
closely follow the reference in the upper part of the slope.
As the reference terrain gradually flattens, the L1+Grad
profile continues to descend, increasingly underestimating
the terrain elevation. The L1 profile exhibits local
fluctuations but remains closer to the reference near
the end of the profile.

Table~\ref{tab:resunet_e2_geometry_structure} shows that
all three regularized objectives bring the mean TRI ratio
closer to 1 in every scene. Among the four objectives,
L1+Grad+Normal yields the closest agreement with the
reference in T1 and T2, whereas L1+Grad does so in T3. For the Gradient P95 ratio, all three regularized objectives
improve agreement with the reference in T3 but reduce
agreement in T1 and T2. The HF radial spectral-power ratio
also exhibits scene-dependent responses, with all three
regularized objectives improving agreement in T2 but
showing mixed effects in T1 and T3.

\begin{table}[ht]
\centering
\small
\setlength{\tabcolsep}{4pt}
\renewcommand{\arraystretch}{1.08}
\caption{Terrain-structure statistics of ResUNet-E2 under geometric regularization.}
\label{tab:resunet_e2_geometry_structure}

\begin{tabular}{lcccc}
\toprule
Objective & Scene & TRI ratio & \shortstack{Gradient P95\\ratio} & \shortstack{HF radial\\spectral-power ratio} \\
\midrule
L1 & T1 & $1.1148\pm0.0055$ & $1.0051\pm0.0032$ & $0.9990\pm0.0003$ \\
 & T2 & $1.7887\pm0.0140$ & $1.0034\pm0.0058$ & $1.0886\pm0.0083$ \\
 & T3 & $1.4199\pm0.0790$ & $1.1616\pm0.0545$ & $0.9983\pm0.0024$ \\
\addlinespace[2pt]
L1+Grad & T1 & $1.0293\pm0.0070$ & $0.9780\pm0.0039$ & $0.9987\pm0.0005$ \\
 & T2 & $1.3816\pm0.0526$ & $0.9608\pm0.0235$ & $1.0144\pm0.0049$ \\
 & T3 & $1.1423\pm0.0425$ & $0.9825\pm0.0029$ & $0.9931\pm0.0021$ \\
\addlinespace[2pt]
L1+Normal & T1 & $1.0587\pm0.0144$ & $0.9888\pm0.0050$ & $0.9991\pm0.0005$ \\
 & T2 & $1.4987\pm0.0205$ & $0.9457\pm0.0172$ & $1.0376\pm0.0074$ \\
 & T3 & $1.2735\pm0.0573$ & $1.0624\pm0.0136$ & $0.9998\pm0.0065$ \\
\addlinespace[2pt]
L1+Grad+Normal & T1 & $1.0231\pm0.0094$ & $0.9794\pm0.0016$ & $0.9992\pm0.0001$ \\
 & T2 & $1.2561\pm0.0485$ & $0.9513\pm0.0124$ & $1.0053\pm0.0077$ \\
 & T3 & $1.1614\pm0.0581$ & $0.9815\pm0.0006$ & $0.9900\pm0.0033$ \\
\bottomrule
\end{tabular}%

\par\smallskip
\begin{minipage}{0.98\linewidth}
\footnotesize\emph{Note:} Whole-scene results, reported as mean $\pm$ sample standard deviation across three random seeds. A ratio of 1 indicates agreement in the corresponding aggregate terrain statistic.
\end{minipage}
\end{table}

The supplementary E6 experiments
(Table~\ref{tab:resunet-e6-exploratory-losses}) show
similar trends. In the matched single-seed comparison,
all three regularized objectives reduce both slope RMSE
and normal angular error in every scene. Elevation RMSE
increases for all three objectives in T3 but varies in
direction in T1 and T2.

\subsubsection{Contribution of Adversarial Supervision}
\label{additional-effects-of-adversarial-learning}

To examine whether adversarial supervision improves elevation
accuracy and local geometric fidelity, we compare Pix2Pix
trained with GAN+L1 against the same generator trained with
L1 alone under E2 and E6, using matched random seeds.

Table~\ref{tab:section4_table_17} summarizes the whole-scene
elevation accuracy of the generator trained with L1 alone.
Similar to Pix2Pix trained with GAN+L1, the generator-only
model achieves lower mean RMSE, MAE, and P95 under E6 than
under E2 in all three scenes. The largest absolute reduction
in mean RMSE occurs in T3, from 5.068 to 2.820~m.

\begin{table}[ht]
\centering
\small
\setlength{\tabcolsep}{4pt}
\renewcommand{\arraystretch}{1.08}
\caption{Whole-scene elevation accuracy of the Pix2Pix
generator trained with L1 alone.}
\label{tab:section4_table_17}
\begin{tabular}{lcccc}
\toprule
Input & Scene & RMSE (m) & MAE (m) & P95 (m) \\
\midrule
E2 & T1 & $0.652\pm0.010$ & $0.328\pm0.007$ & $1.275\pm0.032$ \\
   & T2 & $2.347\pm0.089$ & $1.082\pm0.032$ & $5.557\pm0.206$ \\
   & T3 & $5.068\pm0.856$ & $2.733\pm0.474$ & $12.849\pm2.519$ \\
\addlinespace[2pt]
E6 & T1 & $0.475\pm0.009$ & $0.250\pm0.004$ & $0.945\pm0.013$ \\
   & T2 & $1.324\pm0.094$ & $0.397\pm0.030$ & $1.407\pm0.109$ \\
   & T3 & $2.820\pm0.176$ & $1.381\pm0.076$ & $6.925\pm0.550$ \\
\bottomrule
\end{tabular}
\par\smallskip
\begin{minipage}{0.98\linewidth}
\footnotesize\emph{Note:} Whole-scene results, reported as
mean $\pm$ sample standard deviation across three random seeds.
\end{minipage}
\end{table}

Table~\ref{tab:section4_table_18} reports the paired changes
in elevation accuracy following the introduction of
adversarial supervision. Mean RMSE, MAE, and P95 increase
in all six input--scene combinations. The relative increases
in mean RMSE range from 14.48\% to 33.11\% under E2 and
from 2.15\% to 14.80\% under E6, with smaller increases
under E6 in every scene. The largest absolute increase
occurs in T3 under E2 (1.538~m).

\begin{table}[ht]
\centering
\small
\setlength{\tabcolsep}{4pt}
\renewcommand{\arraystretch}{1.08}
\caption{Paired changes in elevation accuracy following
the introduction of adversarial supervision.}
\label{tab:section4_table_18}
\begin{tabular}{lccccc}
\toprule
Input & Scene & $\Delta$RMSE (m) &
\shortstack{RMSE change\\(\%)} &
$\Delta$MAE (m) & $\Delta$P95 (m) \\
\midrule
E2 & T1 & $0.216\pm0.042$ & 33.11 & $0.116\pm0.027$ & $0.488\pm0.073$ \\
   & T2 & $0.340\pm0.173$ & 14.48 & $0.218\pm0.049$ & $0.832\pm0.439$ \\
   & T3 & $1.538\pm0.810$ & 30.34 & $0.963\pm0.416$ & $3.878\pm2.495$ \\
\addlinespace[2pt]
E6 & T1 & $0.070\pm0.024$ & 14.80 & $0.043\pm0.008$ & $0.154\pm0.038$ \\
   & T2 & $0.106\pm0.121$ & 7.99 & $0.067\pm0.029$ & $0.375\pm0.154$ \\
   & T3 & $0.061\pm0.221$ & 2.15 & $0.061\pm0.098$ & $0.238\pm0.671$ \\
\bottomrule
\end{tabular}
\par\smallskip
\begin{minipage}{0.98\linewidth}
\footnotesize\emph{Note:} Paired differences
(GAN+L1 minus generator-only L1) are reported as mean
$\pm$ sample standard deviation across corresponding seeds.
\end{minipage}
\end{table}

\begin{table}[H]
\centering
\small
\setlength{\tabcolsep}{4pt}
\renewcommand{\arraystretch}{1.08}
\caption{Paired changes in local geometric errors following
the introduction of adversarial supervision.}
\label{tab:pix2pix_paired_geometry}
\begin{tabular}{lccc}
\toprule
Input & Scene & $\Delta$Slope RMSE ($^\circ$) &
\shortstack{$\Delta$Normal angular\\error ($^\circ$)} \\
\midrule
E2 & T1 & $2.15\pm1.73$ & $2.42\pm1.97$ \\
   & T2 & $0.77\pm1.53$ & $1.11\pm1.11$ \\
   & T3 & $1.12\pm0.64$ & $2.51\pm0.77$ \\
\addlinespace[2pt]
E6 & T1 & $1.31\pm0.34$ & $1.44\pm0.35$ \\
   & T2 & $0.92\pm0.65$ & $0.79\pm0.61$ \\
   & T3 & $1.09\pm0.09$ & $1.70\pm0.19$ \\
\bottomrule
\end{tabular}
\par\smallskip
\begin{minipage}{0.98\linewidth}
\footnotesize\emph{Note:} Paired differences
(GAN+L1 minus generator-only L1) are reported as mean
$\pm$ sample standard deviation across corresponding seeds.
\end{minipage}
\end{table}

Table~\ref{tab:pix2pix_paired_geometry} shows that
adversarial supervision also increases mean slope RMSE
and mean normal angular error in all six comparisons.
The increases range from $0.77^\circ$ to $2.15^\circ$
for slope RMSE and from $0.79^\circ$ to $2.51^\circ$
for normal angular error.

Overall, the effects of learning objectives differ between
elevation accuracy and terrain geometric fidelity.
For ResUNet, L1 and Charbonnier yield similar elevation
accuracy, while L2 generally produces larger errors.
Geometric regularization consistently improves local
geometric fidelity, but its effects on elevation accuracy
vary across scenes. For Pix2Pix, adversarial supervision
increases both mean elevation and local geometric errors
under both input configurations.

\subsection{Cross-Model Spatial Error Analysis}
\label{spatial-error-analysis}

We examine whether the six models under E6 exhibit high
reconstruction errors in the same spatial regions and
quantify the contribution of these regions to the total
squared elevation error of each model.

\subsubsection{Spatial Error Patterns of the Best-Performing Model under E6}
\label{spatial-error-distributions-across-test-scenes}

We first examine Restormer, which achieves the lowest
mean RMSE among the six models under E6 in all three
test scenes.

\begin{figure}[ht]
    \setlength{\abovecaptionskip}{0.cm}
    \setlength{\belowcaptionskip}{-0.cm}
    \centering
    \includegraphics[width=0.9\linewidth]{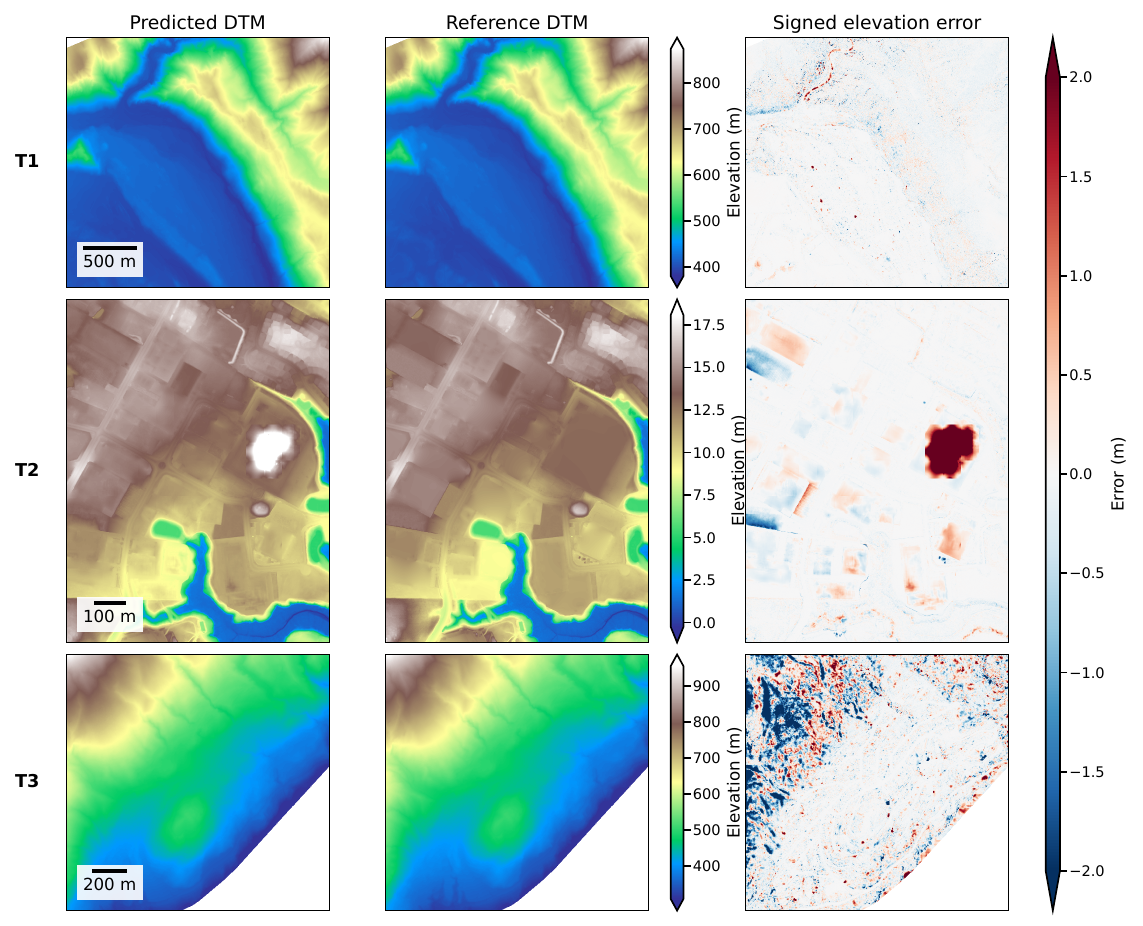}
    \caption{Predicted DTMs, reference DTMs, and signed
    elevation errors (predicted minus reference elevation)
    for Restormer-E6 across T1--T3. All error maps share
    a common color scale from $-2$ to $+2$~m, with values
    beyond this range represented by the corresponding
    endpoint colors.}
    \label{fig:restormer_e6_scene_maps}
\end{figure}

Figure~\ref{fig:restormer_e6_scene_maps} shows the spatial
distribution of signed elevation errors for Restormer-E6.
In T1, elevation errors are generally small, with larger
positive and negative errors concentrated along the
mountain valley in the upper-left part of the scene.
In T2, large errors are primarily associated with large
buildings. The most pronounced overestimation occurs over
an exceptionally large building in the east-central part
of the scene. In T3, elevation errors are more widely
distributed but are particularly concentrated in the
densely forested mountainous terrain in the upper-left
part of the scene, where substantial underestimation is
interspersed with localized overestimation.

Table~\ref{tab:section4_table_19} further quantifies
the distribution of tile-level RMSE for Restormer-E6
across the three test scenes.
T1 has the lowest median (0.137~m) and 90th percentile
(0.273~m). In T2, the median is only 0.159~m, yet the
90th percentile (1.638~m) and maximum (3.501~m) are the
highest among the three scenes. By comparison, T3 has the
highest median (0.483~m) but a lower 90th percentile
(1.202~m) than T2, consistent with the more widespread
errors shown in Figure~\ref{fig:restormer_e6_scene_maps}.

\begin{table}[ht]
\centering
\caption{Spatial tile-level RMSE statistics for
Restormer-E6 across the three test scenes.}
\label{tab:section4_table_19}
\small
\setlength{\tabcolsep}{4pt}
\renewcommand{\arraystretch}{1.12}

\begin{tabular}{ccccc}
\toprule
Scene &
Number of tiles &
Median RMSE (m) &
P90 RMSE (m) &
Maximum RMSE (m) \\
\midrule

T1 & 110 & 0.137 & 0.273 & 0.811 \\
T2 & 20  & 0.159 & 1.638 & 3.501 \\
T3 & 49  & 0.483 & 1.202 & 2.165 \\

\bottomrule
\end{tabular}%

\vspace{1.5mm}
\begin{minipage}{\textwidth}
\footnotesize
\emph{Note:} For each spatial tile, RMSE is calculated
separately for three random seeds and summarized using
the median. 
\end{minipage}
\end{table}

Despite its consistently high overall accuracy under E6,
Restormer exhibits substantial local reconstruction
errors in specific terrain and land-cover conditions.
We next examine whether these high-error regions are
shared across models.

\subsubsection{Cross-Model Agreement and Identification of Common High-Error Regions}
\label{identification-of-cross-architecture-common-difficult-regions}

The six models show strong agreement in their
within-scene rankings of tile-level RMSE under E6.
The median pairwise Spearman correlations are
0.893, 0.905, and 0.898 in T1, T2, and T3,
respectively (Table~\ref{tab:app-rank-correlation}).

\begin{figure}[ht]
    \setlength{\abovecaptionskip}{0.cm}
    \setlength{\belowcaptionskip}{-0.cm}
    \centering
    \includegraphics[width=0.9\linewidth]{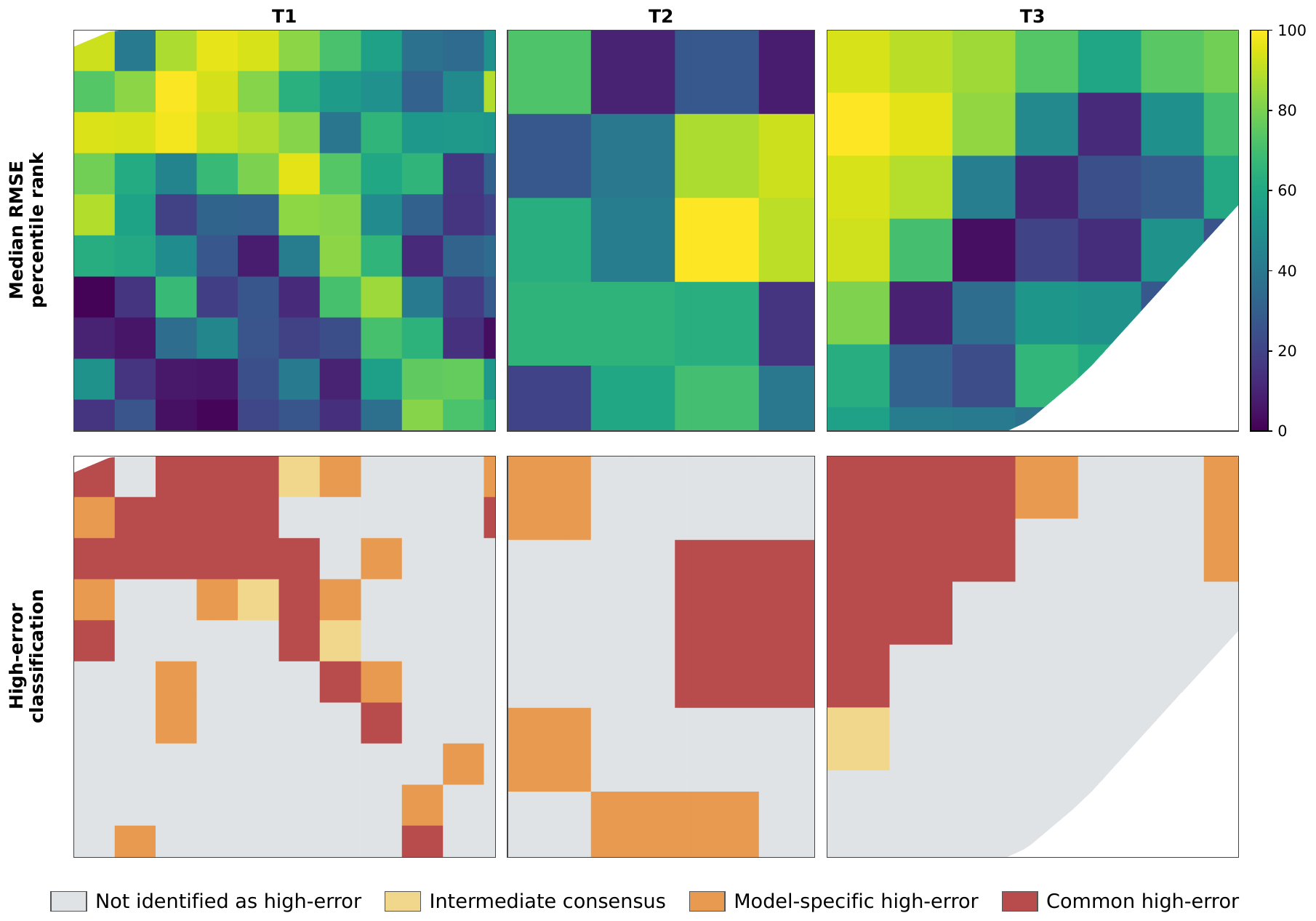}
\caption{Cross-model spatial error patterns under
E6 across T1--T3. The upper row shows median
tile-level RMSE percentile ranks across the six
models, and the lower row shows the corresponding
high-error classification. The white areas in
T1 and T3 are masked for display only.}
    \label{fig:cross_model_difficulty}
\end{figure}

Figure~\ref{fig:cross_model_difficulty} shows the spatial
distribution of cross-model median RMSE percentile ranks
and the corresponding tile classifications. In T1, the largest cluster of common high-error tiles
occurs around the mountain valley in the upper-left
part of the scene, with a narrower band extending
diagonally along a mountain ridge toward the lower right. In T2, four adjacent common high-error tiles
form a compact $2\times2$ block around the exceptionally
large building in the east-central part of the scene.
In T3, common high-error tiles are concentrated in the
densely forested mountainous terrain in the upper-left
part of the scene. These regions broadly coincide with
the areas of large elevation errors observed for
Restormer-E6 in Figure~\ref{fig:restormer_e6_scene_maps}.

Table~\ref{tab:section4_table_20} shows that 34 of the
179 tiles are classified as common high-error tiles.
Among these, 23 (67.65\%) are identified as high-error
by all six models. This proportion reaches 100.00\%
in T2 and 88.89\% in T3, compared with 52.38\% in T1.

\begin{table}[H]
\centering
\caption{Cross-model classification of spatial
reconstruction difficulty under E6.}
\label{tab:section4_table_20}
\small
\setlength{\tabcolsep}{4pt}
\renewcommand{\arraystretch}{1.12}

\begin{tabular}{ccccccc}
\toprule

Scene &
\shortstack{Total\\tiles} &
\shortstack{Common\\high-error tiles} &
\shortstack{Intermediate-\\consensus tiles} &
\shortstack{Model-specific\\high-error tiles} &
\shortstack{Not identified\\as high-error} &
\shortstack{High-error for\\all six models} \\

\midrule

T1    & 110 & 21 & 3 & 13 & 73  & 11 \\
T2    & 20  & 4  & 0 & 4  & 12  & 4  \\
T3    & 49  & 9  & 1 & 3  & 36  & 8  \\
Total & 179 & 34 & 4 & 20 & 121 & 23 \\

\bottomrule
\end{tabular}%

\par\smallskip
\begin{minipage}{0.98\linewidth}
\footnotesize
\emph{Note:} The last column reports the subset of
common high-error tiles identified as high-error
by all six models.
\end{minipage}
\end{table}

\subsubsection{Error Concentration and Robustness of Common High-Error Regions}
\label{contribution-of-common-difficult-regions-to-overall-prediction-error}

Common high-error regions occupy only 19.94\%, 19.00\%,
and 21.47\% of the evaluated pixels in T1, T2, and T3,
respectively. As shown in Table~\ref{tab:section4_table_21},
these regions account for 56.61--65.34\%, 82.26--97.46\%,
and 69.21--87.46\% of the whole-scene SSE across the six
models in the respective scenes.

T2 exhibits the highest ECFs
for all six models. The four common high-error tiles
surrounding the exceptionally large building account for
97.46\% and 97.36\% of the whole-scene SSE for NAFNet
and Restormer, respectively. The ECFs range from 4.329
to 5.129 in T2, compared with 2.839--3.277 in T1 and
3.223--4.073 in T3. Additional results are provided in \ref{app:error-concentration}.

\begin{table}[ht]
\centering
\caption{Contributions of common high-error regions to
whole-scene SSE and corresponding error concentration
factors under E6.}
\label{tab:section4_table_21}
\small
\setlength{\tabcolsep}{5pt}
\renewcommand{\arraystretch}{1.08}
\begin{tabular}{lrrrrrr}
\toprule
 & \multicolumn{2}{c}{T1}
 & \multicolumn{2}{c}{T2}
 & \multicolumn{2}{c}{T3} \\
\cmidrule(lr){2-3}
\cmidrule(lr){4-5}
\cmidrule(lr){6-7}
Model & SSE (\%) & ECF & SSE (\%) & ECF & SSE (\%) & ECF \\
\midrule
U-Net     & 63.84 & 3.202 & 92.37 & 4.861 & 79.54 & 3.704 \\
ResUNet   & 56.61 & 2.839 & 83.66 & 4.403 & 70.54 & 3.285 \\
NAFNet    & 65.34 & 3.277 & 97.46 & 5.129 & 85.98 & 4.004 \\
Restormer & 63.28 & 3.174 & 97.36 & 5.123 & 69.21 & 3.223 \\
Swin-UNet & 57.47 & 2.882 & 82.26 & 4.329 & 83.27 & 3.878 \\
Pix2Pix   & 60.71 & 3.045 & 84.65 & 4.454 & 87.46 & 4.073 \\
\bottomrule
\end{tabular}

\par\smallskip
\begin{minipage}{0.98\linewidth}
\footnotesize
\emph{Note:} SSE contributions and ECFs are reported
as medians across three random seeds.
\end{minipage}
\end{table}

The identification of common high-error regions is
consistent across random seeds. All 34 tiles identified
by the median-based P80-K4 rule satisfy the recurrence
criterion, with 32 identified across all three seeds
and the remaining two across two seeds. Additional
results on threshold sensitivity and cross-seed
consistency are provided in \ref{app:spatial-robustness}.

Table~\ref{tab:app-lomo} in \ref{app:spatial-robustness} summarizes the
LOMO results for the six models
under E6. Among the tiles identified as high-error by
at least four of the other five models, 78.95--94.74\%
in T1, 100.00\% in T2, and 88.89--100.00\% in T3 are
also identified as high-error by the held-out model.
For each held-out model in every scene, the median
share of whole-scene SSE accounted for by these
regions exceeds 50\% across the three random seeds.

Overall, despite substantial differences in whole-scene
elevation accuracy, the six models exhibit strong spatial
agreement in reconstruction difficulty. Under E6, common
high-error regions occupy approximately 20\% of the
evaluated pixels in each scene but account for more than
half of the total squared elevation error for every
model. This spatial concentration persists even when
individual models are excluded from region selection.

\subsection{Cross-Paradigm Comparison of Direct DTM Estimation and GF-Based DTM Generation}
\label{cross-paradigm-comparison-with-ground-filtering-based-dtm-generation}

Table~\ref{tab:cross-paradigm-rmse} compares the
whole-scene RMSE of DTMs produced by the six direct
estimation models under E2 and E6 with published
OpenGF results for four rule-based and four DL-based
GF methods.

\begin{table}[ht]
\centering
\small
\setlength{\tabcolsep}{4pt}
\renewcommand{\arraystretch}{1.10}
\caption{Whole-scene RMSE (m) of DTMs generated by direct
estimation and ground filtering methods.}
\label{tab:cross-paradigm-rmse}

\begin{tabular}{@{}llcccc@{}}
\toprule
Method & Method category & Input / Source & T1 & T2 & T3 \\
\midrule

PTD & Rule-based GF & Published & 0.37 & 0.12 & 3.24 \\
PMF & Rule-based GF & Published & 0.51 & 1.11 & 0.99 \\
MCC & Rule-based GF & Published & 0.42 & 1.63 & 1.29 \\
CSF & Rule-based GF & Published & 0.95 & 1.89 & 1.77 \\

\midrule

PointNet++ & DL-based GF & Published & 0.25 & 4.89 & 3.64 \\
KPConv & DL-based GF & Published & 0.20 & 3.87 & 0.79 \\
RandLA-Net & DL-based GF & Published & 0.29 & 1.20 & 1.72 \\
SCF-Net & DL-based GF & Published & 0.28 & 2.88 & 2.94 \\

\midrule

U-Net & Direct estimation & E2 & $0.369\pm0.017$ & $0.997\pm0.083$ & $1.639\pm0.219$ \\
ResUNet & Direct estimation & E2 & $0.262\pm0.005$ & $0.872\pm0.159$ & $1.306\pm0.134$ \\
NAFNet & Direct estimation & E2 & $0.262\pm0.017$ & $1.046\pm0.049$ & $1.015\pm0.135$ \\
Restormer & Direct estimation & E2 & $0.191\pm0.012$ & $0.650\pm0.015$ & $1.133\pm0.185$ \\
Swin-UNet & Direct estimation & E2 & $0.833\pm0.012$ & $1.215\pm0.140$ & $3.173\pm0.179$ \\
Pix2Pix & Direct estimation & E2 & $0.868\pm0.049$ & $2.687\pm0.092$ & $6.606\pm0.299$ \\

\midrule

U-Net & Direct estimation & E6 & $0.648\pm0.059$ & $1.350\pm0.237$ & $1.887\pm0.403$ \\
ResUNet & Direct estimation & E6 & $0.427\pm0.036$ & $1.209\pm0.165$ & $1.474\pm0.629$ \\
NAFNet & Direct estimation & E6 & $0.297\pm0.006$ & $1.438\pm0.122$ & $1.625\pm0.199$ \\
Restormer & Direct estimation & E6 & $0.203\pm0.006$ & $1.121\pm0.173$ & $0.800\pm0.089$ \\
Swin-UNet & Direct estimation & E6 & $0.794\pm0.035$ & $1.474\pm0.326$ & $3.673\pm0.065$ \\
Pix2Pix & Direct estimation & E6 & $0.546\pm0.021$ & $1.430\pm0.196$ & $2.881\pm0.339$ \\

\bottomrule
\end{tabular}

\par\smallskip
\begin{minipage}{0.98\linewidth}
\footnotesize
\emph{Note:} Direct estimation results are reported as
mean $\pm$ sample standard deviation across three random
seeds. GF results are taken from the original OpenGF
benchmark \citep{qin2023opengf}.
\end{minipage}
\end{table}

In T1, Restormer achieves mean RMSEs of 0.191 and
0.203~m under E2 and E6, respectively. Both values
are lower than those of DTMs generated using the
four rule-based GF methods and close to the lowest
RMSE among GF-derived DTMs (KPConv, 0.20~m).

In T2, Restormer yields the lowest mean RMSE among
the direct estimation models under both E2 (0.650~m)
and E6 (1.121~m). Under E2, its mean RMSE is lower
than those of seven of the eight GF-derived DTMs,
including all four generated using DL-based methods.
However, the PTD-derived DTM has an RMSE of 0.12~m,
substantially lower than that of any directly
estimated DTM evaluated in this study.

In T3, NAFNet achieves the lowest mean RMSE among
the direct estimation models under E2 (1.015~m),
slightly higher than that of the PMF-derived DTM
(0.99~m) and higher than that of the KPConv-derived
DTM (0.79~m). Under E6, Restormer achieves a mean
RMSE of 0.800~m, lower than those of DTMs generated
using all four rule-based GF methods and close to
that of the KPConv-derived DTM.

Overall, the relative performance of the two DTM
generation paradigms varies across scenes. The best
directly estimated DTMs achieve elevation accuracy
comparable to that of the most accurate GF-derived
DTMs in T1 and T3, whereas the PTD-derived DTM
achieves substantially higher elevation accuracy
than all directly estimated DTMs in T2.

\FloatBarrier


\section{Discussion}
\label{discussion}

Building on the results presented in Section~4,
this section discusses the factors influencing direct
DTM estimation, examines the relationship between
elevation accuracy, terrain geometric fidelity, and
spatial reconstruction difficulty, and compares the
applicability of the two DTM generation paradigms
across different terrain and land-cover conditions.


\subsection{Effects of ALS Input Features and Network Architectures on Direct DTM Estimation}
\label{effects-of-als-input-features-and-network-architectures}

Reconstruction performance under a given input
configuration and the ability to benefit from
additional ALS attributes are two distinct aspects
of direct DTM estimation. Restormer achieved the
highest elevation accuracy under E6, although it
benefited from the additional attributes relative
to E2 only in T3. The improvements observed for
Pix2Pix across all three scenes are consistent
with previous findings on the benefits of
incorporating additional ALS attributes into
Pix2Pix-based DTM estimation \citep{le2022als2dtm}.
The contrasting responses of ResUNet and Restormer
further indicate that the benefits of richer ALS
representations depend on both network architecture
and scene characteristics.

The performance differences between Restormer and
Swin-UNet illustrate the importance of architectural
design within the Transformer family. Despite using
the same input configurations and L1 reconstruction
objective, the two architectures exhibited substantial
differences in both elevation accuracy and terrain
geometric fidelity. Restormer combines transposed
attention across feature channels with depth-wise
convolutions for local spatial information extraction
\citep{zamir2022restormer}, whereas Swin-UNet employs
hierarchical feature representations with window-based
and shifted-window self-attention
\citep{cao2023swinunet}.

These architectural differences may be particularly
relevant in densely forested mountainous terrain
such as T3. Changes in minimum elevation between
neighboring cells may arise from either genuine
terrain variations or differences in the penetration
of laser pulses through the vegetation canopy.
Point density, elevation variability, and echo
information may help distinguish these situations
when interpreted jointly with local elevation
patterns. The combination of local spatial processing
and cross-channel attention in Restormer may
facilitate the integration of such complementary
information, potentially contributing to its
improved reconstruction accuracy under E6.

The information content of the ALS attributes
themselves also influences reconstruction performance.
A high point density can reflect dense sampling of
a building roof, and a small elevation standard
deviation can characterize either a roof or flat
bare ground. Even the minimum elevation within a
raster cell may remain substantially above the
terrain when all returns originate from the roof.
Additional attributes derived from these returns
may help identify the observed surface but provide
limited direct information about the terrain
beneath the building. Ground elevations must then
be inferred from the surrounding terrain and
learned spatial relationships.

The Oracle Ground Mask experiment further illustrates
the distinction between the richness of ALS attributes
and the availability of reliable ground-related
information. In T2, both ResUNet and Restormer
benefited substantially from the reference-derived
ground mask, despite the deterioration in elevation
accuracy observed when additional ALS attributes
were introduced. This contrast suggests that
identifying observations that reliably represent
the ground surface can be particularly valuable
in areas dominated by large above-ground objects.
The mask may help models distinguish elevated
structures from exposed ground and use elevations
from mask-positive cells to constrain terrain
reconstruction in adjacent areas.

The benefits of the Oracle Ground Mask were less
consistent across architectures in T3. One possible
explanation concerns the relationship between the
mask definition and the distribution of ground
returns. In built-up areas, the elevation difference
between building roofs and the underlying terrain
often provides a clear distinction between elevated
structures and exposed ground. Under a forest canopy,
however, ground and vegetation returns may coexist
within the same raster cell. The minimum elevation
may represent a valid ground observation even when
the maximum elevation lies well above the terrain.
Consequently, a mask derived from the elevation
difference between the DSM and reference DTM may
provide incomplete information about the availability
of ground returns in densely vegetated areas. The
contrasting responses of ResUNet and Restormer
also suggest that the ability to exploit spatially
discontinuous ground information varies across
network architectures.

Taken together, the feature ablation and Oracle
Ground Mask experiments highlight an important
distinction between identifying above-ground objects
and recovering the terrain beneath them. Richer ALS
attributes can improve the interpretation of observed
surfaces, but even accurate identification of
above-ground objects leaves the underlying terrain
to be inferred where ground observations are absent.
The effectiveness of direct DTM estimation therefore
depends jointly on the terrain information available
from ALS observations and the ability of network
architectures to exploit that information.


\subsection{Effects of Learning Objectives on Quantitative Terrain Reconstruction}
\label{effects-of-learning-objectives-on-quantitative-terrain-reconstruction}

While input representations and network architectures
influence how ALS observations are interpreted,
learning objectives determine which discrepancies
between predicted and reference terrain surfaces
are penalized during training. Their effects therefore
depend on the characteristics of reconstruction
errors and the aspects of terrain quality emphasized
during optimization.

Among the pixel-wise elevation losses evaluated with
ResUNet under E2, L1 and Charbonnier generally yielded
similar reconstruction accuracy, whereas L2 produced
larger elevation errors across all three test scenes.
L2 penalizes elevation residuals quadratically,
assigning greater relative weight to large discrepancies,
whereas L1 increases linearly with the absolute
residual and Charbonnier exhibits approximately linear
growth for large residuals. Although minimizing
mean squared error is directly related to minimizing
RMSE, the greater sensitivity of L2 to large training
residuals did not translate into improved elevation
accuracy on the test scenes. The similar performance
of L1 and Charbonnier may partly reflect their
comparable treatment of large elevation residuals.

Despite their different sensitivities to elevation
residuals, these pixel-wise losses share a common
limitation. They penalize elevation discrepancies
at individual raster cells without explicitly
constraining the spatial relationships between
neighboring elevations. Consequently, surfaces with
similar elevation errors may exhibit substantially
different local slopes and surface orientations.
Combining pixel-wise elevation losses with gradient
and surface-normal constraints has therefore been
explored in direct DTM estimation to account for
both elevation accuracy and local terrain geometry
\citep{amirkolaee2022}.

In the present study, geometric regularization
produced more consistent improvements in local
terrain geometry than in elevation accuracy. The
divergence between these two aspects of reconstruction
quality persisted in the supplementary single-seed
comparison under E6 in T3, suggesting that additional
ALS attributes alone may be insufficient to resolve
the competing demands of elevation fitting and
geometric reconstruction.

The scene-dependent effects of geometric regularization
on elevation accuracy contrast with the improvements
previously reported after incorporating gradient and
slope-consistency constraints into DTM estimation
\citep{dong2026dsmdtm}. This difference may partly
reflect the spatial scale and formulation of the
geometric constraints. At a grid resolution of
0.5~m, elevation differences between adjacent cells
can reflect fine-scale terrain variations and
residual above-ground features, whereas the 30~m
grid used in the previous study represents terrain
variations over a much larger physical distance.
The effectiveness of geometric regularization may
therefore depend on the physical scale of terrain
variations represented by neighboring raster cells,
as well as on the reconstruction strategy and the
relative weighting of individual loss terms.

The cGAN experiments further illustrate how the
choice of learning objective affects quantitative
terrain reconstruction. For the Pix2Pix configuration
evaluated in this study, introducing adversarial
supervision increased mean elevation and local
geometric errors under both E2 and E6. The relative
increase in elevation RMSE was consistently smaller
under E6, suggesting that the effect of adversarial
supervision may also depend on the information
provided by the input representation.

These findings contrast with previous results on
the DALES validation set, where removing the
adversarial term increased elevation RMSE
\citep{le2022als2dtm}. The discrepancy may reflect
differences in ALS input representations, terrain
and land-cover characteristics, and the relative
weighting of adversarial and reconstruction losses.
The PatchGAN discriminator employed in Pix2Pix
evaluates local input--output pairs
\citep{isola2017pix2pix}. Such supervision can
encourage the generation of locally plausible
terrain patterns without necessarily improving
the accuracy of their elevations, spatial locations,
or surface orientations.

This distinction is particularly relevant in areas
with incomplete ground observations, where multiple
terrain surfaces may be consistent with the available
ALS data. Geometric constraints encourage agreement
with the reference terrain in local slopes and
surface orientations, whereas adversarial supervision
favors surface patterns resembling those observed
in the training data. Neither objective alone can
uniquely determine the underlying terrain where
observational constraints are insufficient. Their
effectiveness for quantitative DTM reconstruction
therefore depends on how closely the geometric
and statistical properties they promote correspond
to the actual terrain at individual locations.


\subsection{Relationship Between Elevation Accuracy and Terrain Geometric Fidelity}
\label{relationship-between-elevation-accuracy-and-terrain-geometric-fidelity}

Elevation accuracy and terrain geometric fidelity
are closely related but characterize different
aspects of DTM reconstruction quality. Although
the model with the lowest elevation RMSE also
achieved the lowest slope RMSE and normal angular
error in most scene--configuration comparisons,
model selection can depend on the intended use
of the reconstructed terrain. In T3 under E2,
for example, NAFNet achieved higher elevation
accuracy than Restormer, whereas Restormer more
accurately reproduced local slopes and surface
orientations.

These differences can be understood from the
spatial characteristics of elevation errors.
Elevation RMSE measures the magnitude of elevation
discrepancies, whereas slope and surface normals
depend on elevation differences between neighboring
locations. A spatially smooth elevation bias can
therefore have a limited effect on local terrain
geometry, while relatively small elevation errors
that vary abruptly between adjacent cells can
substantially distort local slopes and surface
orientations.

The spatial accumulation of local gradient errors
provides another explanation for the divergence
between elevation accuracy and terrain geometric
fidelity. In T3, incorporating a gradient constraint
into the L1 objective for ResUNet-E2 reduced
whole-scene slope RMSE and normal angular error
by 27.16\% and 35.27\%, respectively, while
increasing elevation RMSE by 59.53\%. The hillslope
profile in Fig.~\ref{fig:loss_geometry_profile_t3}
illustrates how small but systematic differences
in elevation gradients can accumulate into
substantial elevation discrepancies along a terrain
surface. Consequently, improvements in scene-wide
geometric accuracy may coexist with substantial
deviations in individual terrain profiles.

The sensitivity of terrain derivatives to local
elevation discrepancies also has implications for
patch-based DTM reconstruction. Small elevation
mismatches between adjacent prediction patches
may persist after weighted averaging in overlapping
regions and become more apparent when local slopes
are calculated. Such residual discontinuities may
partly explain the narrow horizontal band visible
in both predicted slope maps in
Fig.~\ref{fig:loss_geometry_profile_t3}.

The interpretation of aggregate terrain-structure
statistics also depends on the characteristics of
the reference terrain. In T2, the relatively smooth
reference surface makes roughness ratios particularly
sensitive to small artificial elevation fluctuations,
which may partly explain the pronounced overestimation
of terrain roughness by several models. In densely
forested mountainous terrain, genuine terrain
variations and residual vegetation effects may
occur at similar spatial scales. The local undulations
observed over comparatively smooth reference slopes
in T3 (Fig.~\ref{fig:local_high_error_context}) may
therefore increase the TRI and HF radial
spectral-power ratios without improving the
reconstruction of fine-scale terrain features.

Conversely, agreement in aggregate terrain statistics
does not guarantee accurate reconstruction of
individual terrain features. A TRI ratio close to
1 indicates that the predicted and reference
DTMs have similar overall terrain roughness but
provides limited information about the spatial
location and shape of ridges, valleys, and
depressions. Similar limitations apply to the
Gradient P95 and HF radial spectral-power ratios.

These findings indicate that elevation accuracy, local geometric fidelity, and aggregate terrain statistics capture complementary aspects of DTM reconstruction quality. Their combined assessment provides a more comprehensive basis for characterizing the strengths and limitations of different DTM generation approaches than elevation accuracy alone.


\subsection{Spatial Distribution of Common High-Error Regions and Factors Affecting Terrain Reconstruction}
\label{spatial-distribution-of-common-difficult-regions}

Despite substantial differences in overall
reconstruction accuracy, the six models frequently
exhibited large elevation errors in the same spatial
regions under E6. Previous research on GF has shown
that the influence of point misclassification on
DTM accuracy depends on the spatial location of
the misclassified points \citep{qin2023opengf}.
The present results extend this spatial perspective
to direct DTM estimation. The persistence of shared
reconstruction difficulties in the LOMO analysis
suggests that certain terrain and land-cover
conditions pose challenges across different network
architectures.

The spatial concentration of elevation errors also
affects the interpretation of whole-scene
reconstruction accuracy. For Restormer-E6, common
high-error regions covering 19.00\% of the evaluated
area in T2 accounted for a median of 97.36\% of
its whole-scene SSE across the three random seeds.
This concentration helps explain why Restormer-E6
exhibited a lower median tile-level RMSE in T2
than in T3 but a higher mean whole-scene RMSE.
A small number of localized reconstruction failures
can therefore dominate whole-scene RMSE even when
most of the terrain is reconstructed with relatively
high accuracy.

The pronounced error concentration in T2 is
particularly informative given its relatively
gentle terrain relief. Several models retained
pronounced elevation variations around an
exceptionally large building that are absent
from the relatively flat reference terrain
(Fig.~\ref{fig:local_high_error_context}).
Where the surrounding terrain varies gradually,
reconstructing the ground surface beneath a
building may require relatively few reliable
ground observations. The principal difficulty
may instead lie in recognizing the full spatial
extent of the building and removing its elevation
effects from the reconstructed DTM.

In T1, the concentration of high-error regions
along a mountain valley and a ridge
(Fig.~\ref{fig:cross_model_difficulty}) highlights
the challenge of preserving local terrain morphology
in areas with pronounced relief. The positive and
negative elevation errors observed along the valley
in the Restormer-E6 reconstruction
(Fig.~\ref{fig:restormer_e6_scene_maps}) may reflect
different sources of reconstruction error. Incomplete
removal of above-ground features can lead to local
overestimation, whereas excessive smoothing of
genuine terrain variations can result in local
underestimation.

In T3, dense forest cover and substantial terrain
relief jointly complicate the interpretation of
ALS elevation variations. Limited canopy penetration
can result in sparse and unevenly distributed
ground returns, and even the minimum elevation
within a raster cell may correspond to vegetation.
Under these conditions, the recovery of local
terrain morphology depends on how effectively
models relate discontinuous ground observations
to the surrounding terrain. Where these observations
fail to capture changes in local slope, smoothing
across convex slopes or narrow ridges may contribute
to the pronounced underestimation observed in
parts of T3 (Fig.~\ref{fig:restormer_e6_scene_maps}).

The contrasting spatial error patterns across
the three scenes suggest that terrain relief
alone is insufficient to characterize reconstruction
difficulty. Direct DTM estimation requires effective
removal of above-ground elevation effects while
preserving genuine terrain variations and recovering
terrain elevations where ground observations are
incomplete. The relative importance of these
challenges may vary with land-cover characteristics,
terrain morphology, and the spatial distribution
of ground observations. Their recurrence across
different network architectures suggests that
improvements in model design alone may be
insufficient to overcome these difficulties.
However, the shared rasterized ALS inputs, spatial
extent of input patches, and reference surfaces
may also contribute to the observed cross-model
consistency.


\subsection{Scene-Dependent Performance of Direct DTM Estimation and GF-Based DTM Generation}
\label{comparison-of-scene-applicability}

Previous studies have demonstrated the potential
of direct DTM estimation through comparisons with
pixel-wise classification approaches
\citep{amirkolaee2022} and rule-based GF methods
\citep{le2022als2dtm} on their respective datasets.
The present study extends these comparisons to
representative rule-based and DL-based GF methods
across contrasting terrain and land-cover conditions.
Although the best directly estimated DTMs achieved
elevation accuracy comparable to that of the
KPConv-derived DTMs in T1 and T3, the substantial
advantage of PTD in T2 illustrates how the relative
performance of the two DTM generation paradigms
can depend on the dominant reconstruction
challenges in each scene.

The T2 comparison highlights the importance of
the spatial scale at which above-ground structures
are identified. Difficulties in identifying large
buildings using patch-based DL filtering have also
been reported on OpenGF, particularly for a
building exceeding 200~m in both length and width
in T2 \citep{qin2023opengf}. The direct estimation
models evaluated here operate on fixed-size input
patches covering $128\times128$~m. A patch located
within such a large building may contain extensive
roof surfaces without sufficient spatial context
to distinguish them from exposed ground. Despite
their different prediction targets, patch-based
GF and direct DTM estimation may therefore encounter
similar difficulties in identifying large
above-ground structures.

The advantage of PTD in T2 may be related to
its ground seed selection strategy and progressive
TIN densification. In the original OpenGF experiments,
the maximum building size parameter was set to
210~m in T2 \citep{qin2023opengf}, allowing large
buildings to be considered during initial ground
seed selection. On relatively flat terrain, reliable
ground points surrounding a building can provide
sufficient information to approximate the underlying
terrain through TIN interpolation. Effective
exclusion of building points may therefore be
particularly important under these conditions.

In T3, however, the relatively large elevation
errors of the PTD-derived DTM may be associated
with the erroneous removal of critical ground
points along ridges \citep{qin2023opengf}. In
mountainous terrain, ground points near ridge
crests and abrupt slope transitions can provide
important constraints on local terrain morphology.
Their removal may substantially affect the
interpolated terrain surface even when the overall
ground-point classification accuracy is high.

These comparisons suggest that the relative
advantages of the two DTM generation paradigms
depend on how effectively individual methods
identify and preserve terrain information under
different observation conditions. Direct estimation
can exploit learned spatial relationships and
heterogeneous ALS attributes to infer terrain
elevations, while explicit ground-point identification
and geometric terrain modeling remain effective
under certain scene conditions. For both paradigms,
the spatial distribution and morphological significance
of reliable ground observations are important for
accurate terrain reconstruction.


\subsection{Research Limitations and Future Directions}
\label{research-limitations-and-future-directions}

\subsubsection{Limitations of the Present Study}
\label{limitations-of-the-present-study}

Despite the systematic evaluation across multiple
models, random seeds, and test scenes, several
limitations of this study should be acknowledged.
Although the three test scenes represent distinct
terrain and land-cover conditions, further evaluation
across different geographic regions and ALS acquisition
conditions would help establish the generalizability
of the findings. The fixed validation patches provided
a consistent basis for model selection but may not
fully capture the spatial variability within each
validation scene. In the Oracle Ground Mask experiment,
zero padding during rotational augmentation may
introduce incorrect ground-mask assignments near
patch boundaries during training. Interpolation of
reference DTMs in areas with sparse ground returns
may also introduce local elevation uncertainties.

The cross-model spatial error analysis was conducted
under a common input configuration and at a fixed
tile size. The stability of the identified common
high-error regions across different input
representations and spatial scales remains to be
investigated. Furthermore, the comparison with
published OpenGF results was limited to whole-scene
elevation RMSE. Similar elevation accuracy across
the two DTM generation paradigms may still be
associated with differences in local terrain
geometric fidelity and spatial error distributions.

\subsubsection{Remaining Challenges and Future Directions
for Direct DTM Estimation}
\label{remaining-challenges-and-future-directions}

The findings of this study highlight several
interrelated challenges in direct DTM estimation.
A fundamental question is how ALS observation
conditions and terrain characteristics jointly
determine the recoverability of the underlying
terrain. The recurrence of high-error regions
across different network architectures suggests
that reconstruction difficulties may partly arise
from limitations in the available ground observations.
Future research should quantify how ground-return
density, the spatial distribution and extent of
observation gaps, and terrain complexity jointly
influence reconstruction accuracy and geometric
fidelity. Such investigations could help distinguish
limitations associated with model representation
from those arising from insufficient ground
observations and establish the conditions under
which reliable terrain reconstruction is achievable.

A further challenge lies in effectively removing
the elevation effects of above-ground objects while
preserving genuine terrain variations across
different spatial scales. Reliable identification
of large buildings may require extensive spatial
context, whereas the recovery of ridges, valleys,
and other local terrain features requires sensitivity
to fine-scale elevation variations. Future research
could explore the integration of multiscale spatial
context, estimates of ground-observation reliability,
and terrain structural priors into direct DTM
estimation. Learning objectives that account for
the physical scales of terrain variations may also
help improve both elevation accuracy and terrain
geometric fidelity.

The reliability of reconstructed terrain features
also warrants further investigation, particularly
where incomplete ground observations allow multiple
terrain surfaces to be consistent with the available
ALS data. Generative modeling offers a potential
means of exploring alternative terrain realizations
and quantifying uncertainty in inferred elevations
and terrain morphology. Beyond conventional elevation
and geometric metrics, future evaluations should
examine the spatial position, shape, and continuity
of individual terrain features and their influence
on derived geoscientific variables. Such evaluations
could help determine whether reconstructed DTMs
reliably preserve the terrain information required
for geomorphological analysis, hydrological modeling,
and other geoscientific applications.

\section{Conclusions}
\label{conclusions}

This study established OpenGF-R to enable systematic
evaluation of direct DTM estimation across diverse
terrain and land-cover conditions. Using this benchmark,
we assessed how ALS input representations, network
architectures, and learning objectives influence
the recovery of bare-earth elevations and terrain
morphology. We further examined the spatial distribution
of reconstruction errors across models and compared
the elevation accuracy of directly estimated DTMs
with that of GF-derived DTMs.

The results reveal four main findings. First,
the benefits of additional ALS attributes depend on
model architecture and scene characteristics. The
substantial improvements obtained with reference-derived
ground information in some scenes highlight the
importance of identifying observations that effectively
constrain the underlying terrain. Second, geometric
regularization consistently reduced slope and
surface-normal errors but did not necessarily improve
elevation accuracy, indicating that elevation accuracy
alone is insufficient to characterize terrain
reconstruction quality. Third, despite substantial differences in overall
accuracy, the six models exhibited similar spatial
patterns of reconstruction difficulty. Common
high-error regions occupied only 19.0--21.5\% of
the evaluated area but accounted for 56.6--97.5\%
of the whole-scene SSE across models and test scenes. Fourth,
direct DTM estimation achieved competitive elevation
accuracy relative to representative GF-based
approaches, although the relative advantages of
the two paradigms varied with terrain and land-cover
conditions.

Given the observed variability across scenes, further
evaluation in diverse geographic regions and under
different ALS acquisition conditions is needed to
establish the generalizability of these findings.
The recurrence of reconstruction difficulties across
models highlights the need to investigate how
ground-return density, observation gaps, and terrain
complexity jointly influence terrain recoverability.
Future research should also address the removal of
above-ground elevation effects while preserving
genuine terrain variations across multiple spatial
scales. Quantifying reconstruction uncertainty and
assessing the reliability of individual terrain
features will be particularly important where
ground observations are incomplete. Overall,
this study provides an empirical foundation for
understanding the conditions under which terrain
elevations and morphology can be reliably recovered
from ALS observations.

\section*{Acknowledgments}

This work was supported in part by the National Natural Science Foundation of China (Grant No. 42471477). The authors acknowledge the use of AI-assisted language tools (DeepSeek and ChatGPT) for grammatical refinement and improvement of academic expression. The authors have reviewed and revised all AI-assisted content and take full responsibility for the content of this manuscript.

\clearpage
\appendix


\section{Input, Inference, and Learning-Objective Implementation}
\label{app:training-input-inference}

This appendix documents the architectures, training settings,
learning objectives, input configurations, preprocessing,
inference, and experiment matrix used in
Section~\ref{experimental-setup-and-evaluation-protocol}.


\subsection{Network Architecture Descriptions}
\label{app:network-architectures}

Six network architectures are considered in this study.
Five are regression-based networks that directly predict
DTM elevations from ALS-derived raster features, while
Pix2Pix adopts a conditional adversarial-learning framework.

\paragraph{U-Net}
U-Net \citep{ronneberger2015unet} is the conventional
convolutional baseline, consisting of a convolutional
encoder--decoder with skip connections that transfer
spatial features from encoder stages to corresponding
decoder stages. The encoder extracts hierarchical features
at progressively reduced spatial resolutions, and the
decoder reconstructs the output elevation map.

\paragraph{ResUNet}
ResUNet incorporates residual connections
\citep{he2016resnet} into a U-shaped encoder--decoder.
The residual pathways facilitate feature propagation,
while the encoder--decoder structure retains
multi-scale spatial information.

\paragraph{NAFNet}
NAFNet is a restoration-oriented convolutional architecture
built on Nonlinear Activation Free (NAF) Blocks
\citep{chen2022nafnet}.

\paragraph{Restormer}
Restormer is a multi-scale encoder--decoder for image
restoration \citep{zamir2022restormer}. Multi-Dconv Head
Transposed Attention (MDTA) handles feature interaction,
while depth-wise convolutions incorporate local spatial
information.

\paragraph{Swin-UNet}
Swin-UNet combines a U-shaped encoder--decoder with
Shifted Window Transformer blocks \citep{cao2023swinunet}.
Window-based and shifted-window self-attention support
hierarchical feature extraction and information exchange
between local windows.

\paragraph{Pix2Pix}
In this study, Pix2Pix \citep{isola2017pix2pix}
is implemented as a cGAN with a U-Net generator
(\texttt{unet\_256}) and a three-layer basic PatchGAN
discriminator. Both use 64 base feature channels.
Layer normalization is used, and dropout is disabled.
The discriminator evaluates local conditional patches
formed by concatenating the ALS input with either the
reference or generated DTM. Only the trained generator
is used at inference.

\paragraph{Generator-only control}
The generator-only configuration keeps the Pix2Pix generator
architecture but disables discriminator training and
adversarial supervision. It is a generator-based regression
control, not an additional architecture; comparison with
Pix2Pix isolates the effect of adversarial learning.

\paragraph{Network implementations}
Each architecture is adapted to accept the ALS raster channels
specified by the corresponding input configuration and to
produce a single-channel DTM.


\subsection{Model Training Settings}
\label{a.1.-model-training-settings}

The training settings for the regression models,
Pix2Pix, and its generator-only control are summarized
in Table~\ref{tab:training-settings}.
Three-seed experiments use training seeds 42, 123, and 3407. All single-seed experiments and the predictions shown in Figs.~\ref{fig:local_high_error_context}--\ref{fig:restormer_e6_scene_maps} use seed 3407. Figure~\ref{fig:cross_model_difficulty} uses results from all three seeds.

\begin{table}[!htbp]
\centering
\small
\caption{Training settings for regression and adversarial models.}
\label{tab:training-settings}
\begin{tabular}{@{}
>{\centering\arraybackslash}p{0.30\textwidth}
>{\centering\arraybackslash}p{0.30\textwidth}
>{\centering\arraybackslash}p{0.30\textwidth}@{}}
\toprule
\textbf{Setting} &
\textbf{Regression models} &
\textbf{Pix2Pix / generator-only} \\
\midrule

Training epochs & 4,000 & 4,000 \\

Training patch &
$256\times256$ pixels &
$256\times256$ pixels \\

Batch size & 4 (2 for Restormer) & 4 \\

Gradient accumulation steps &
4 (8 for Restormer) & 4 \\

Nominal effective batch size & 16 & 16 \\

Optimizer & AdamW & Adam \\

Initial learning rate &
$1\times10^{-4}$ &
$2\times10^{-4}$ \\

Betas & $(0.9,0.999)$ & $(0.5,0.999)$ \\

Weight decay & 0.01 & 0 \\

Learning-rate schedule &
Cosine annealing & Cosine annealing \\

Minimum learning rate &
$1\times10^{-6}$ &
$1\times10^{-6}$ \\

Automatic mixed precision & Enabled & Enabled \\

Gradient clipping & 1.0 & 1.0 \\

\bottomrule
\end{tabular}
\end{table}

Restormer uses batch size 2 and 8 gradient accumulation
steps because of its higher GPU memory requirement; all
other models use batch size 4 and 4 accumulation steps,
keeping the nominal effective batch size at 16.

The Pix2Pix generator and discriminator are updated
separately during adversarial training.
The generator-only control retains the Pix2Pix generator
and its optimizer settings but does not train the
discriminator.

Training samples are augmented by a random rotation
with an integer angle drawn from $[-5^\circ,5^\circ]$,
horizontal flipping, random cropping to
$256\times256$ pixels, and vertical flipping,
in that order.
The same geometric transformation is applied to
the ALS input channels and the target DTM.
The rotation uses nearest-neighbour interpolation
and zero fill, following the default torchvision
settings.

For E7, the Oracle Ground Mask is computed during training
from the maximum elevation raster and the reference DTM
after applying the same geometric transformations to both.

For checkpoint selection, a common row and column
offset of $(200,200)$ was randomly selected once
and kept fixed across all nine validation scenes
and training runs. A $256\times256$-pixel crop is
extracted from each validation scene using this
offset. RMSE is calculated separately for each
crop, and the arithmetic mean across the nine
crops is used for checkpoint selection.
Validation is performed every 100 epochs.
The complete test scenes are evaluated using
sliding-window inference.


\subsection{Learning-Objective Definitions}
\label{app:learning-objective-definitions}

The training objectives include elevation losses, geometric
regularization terms, and an adversarial objective. The geometric
regularizers used during training are defined in raster-pixel
space, whereas the terrain-gradient metrics used for evaluation
account for the physical spatial resolution.

\subsubsection{Elevation-Regression Losses}

The elevation-regression objectives include L1,
L2, and Charbonnier losses:

\[
\mathcal{L}_{L1}
=
\frac{1}{N}
\sum_{i=1}^{N}
|\hat z_i-z_i|,
\qquad
\mathcal{L}_{L2}
=
\frac{1}{N}
\sum_{i=1}^{N}
(\hat z_i-z_i)^2,
\]

\[
\mathcal{L}_{Char}
=
\frac{1}{N}
\sum_{i=1}^{N}
\sqrt{(\hat z_i-z_i)^2+\epsilon^2},
\]

where $\hat z_i$ and $z_i$ are the predicted and
reference elevations, respectively, and $N$ is
the number of raster locations.
For the Charbonnier loss \citep{charbonnier1997},
$\epsilon=10^{-3}$.

\subsubsection{Geometric Regularization}

The Gradient and Normal losses follow the Sobel gradient and
surface orientation formulation used in monocular depth
estimation \citep{Hu2019RevisitingSI}. Previous DSM-to-DTM
studies also motivate their use in terrain reconstruction
\citep{amirkolaee2022}.

The implementation retains the original,
unscaled Sobel kernels:

\[
K_x=
\begin{bmatrix}
1&0&-1\\
2&0&-2\\
1&0&-1
\end{bmatrix},
\qquad
K_y=
\begin{bmatrix}
1&2&1\\
0&0&0\\
-1&-2&-1
\end{bmatrix}.
\]

The kernels are applied using a $3\times3$
convolution with a stride of one and one-pixel
zero padding.
They are not divided by 8 or scaled by the
ground pixel spacing.
Let $S_x(z)$ and $S_y(z)$ denote the resulting
horizontal and vertical Sobel responses.

The Gradient Loss is defined as the sum of the
mean absolute differences between the corresponding
Sobel responses:

\[
\mathcal{L}_{Grad}
=
\frac{1}{N}
\sum_{i=1}^{N}
|S_x(\hat z)_i-S_x(z)_i|
+
\frac{1}{N}
\sum_{i=1}^{N}
|S_y(\hat z)_i-S_y(z)_i|.
\]

The Normal Loss constructs a three-component
vector from the two Sobel responses and a unit
vertical component:

\[
\mathbf{q}(z)
=
(-S_x(z),-S_y(z),1).
\]

Cosine similarity normalizes these vectors
internally, and the loss is defined as

\[
\mathcal{L}_{Normal}
=
\frac{1}{N}
\sum_{i=1}^{N}
\left[
1-\operatorname{cos}
\bigl(
\mathbf{q}(\hat z)_i,
\mathbf{q}(z)_i
\bigr)
\right].
\]

The Sobel responses are evaluated over the full
patch, including the outermost one-pixel border
affected by zero padding.
These training terms are defined in raster-pixel
space and are distinct from the physical
terrain-gradient metrics described in
\ref{app:evaluation-metrics}.

For the regression experiments, the selected
loss components are combined with unit weights:

\[
\mathcal{L}_{Reg}
=
\mathcal{L}_{depth}
+
w_g\mathcal{L}_{Grad}
+
w_n\mathcal{L}_{Normal},
\qquad
w_g,w_n\in\{0,1\},
\]

where $\mathcal{L}_{depth}$ denotes the L1, L2,
or Charbonnier loss. Geometric regularization is
applied only to the L1 objective, with gradient
and surface-normal constraints incorporated
individually or jointly.

\subsubsection{Adversarial Learning Objective}

For Pix2Pix, the generator objective is

\[
\mathcal{L}_{G}
=
\mathcal{L}_{adv}
+
100\mathcal{L}_{L1},
\]

where $\mathcal{L}_{adv}$ is the adversarial loss
associated with the conditional discriminator,
and $\mathcal{L}_{L1}$ is the pixel-wise
elevation reconstruction loss.

The generator-only control uses

\[
\mathcal{L}_{G,\mathrm{only}}
=
100\mathcal{L}_{L1},
\]

without discriminator training or an adversarial term.

The adversarial term uses the vanilla GAN-loss
formulation. The conditional discriminator receives
the channel-wise concatenation of the ALS input and
the real or generated DTM. Its loss is the average
of the real-sample and generated-sample terms:

\[
\mathcal{L}_{D}
=
\frac{1}{2}\left[
\mathcal{L}_{GAN}(D(x,\hat z),0)
+
\mathcal{L}_{GAN}(D(x,z),1)
\right],
\]

where $x$ denotes the ALS input, $z$ the reference DTM,
and $\hat z$ the generated DTM. The generator is
trained to make the discriminator classify generated
pairs as real. This follows the conditional Pix2Pix
framework \citep{isola2017pix2pix}.

\subsubsection{Experiment-Specific Objective Usage}

For the ResUNet loss-function experiments,
E2 is the primary input configuration.
The six objectives (L1, L2, Charbonnier,
L1+Grad, L1+Normal, and L1+Grad+Normal)
are evaluated using three random seeds.

Under E6, the L1 baseline and the three geometrically
regularized objectives are compared using the same random
seed (3407).

The matched Pix2Pix comparisons under E2 and E6
use three random seeds and are evaluated on T1--T3.
The generator architecture and training settings
are held constant, with discriminator training and
adversarial supervision as the principal differences.


\subsection{Input-Channel Configurations}
\label{a.2.-input-channel-configurations}

Table~\ref{tab:input-channel-configurations} lists the
input-channel definitions for configurations E1--E7.

\begin{table}[!htbp]
\centering
\small
\caption{Input-channel definitions for configurations E1--E7.}
\label{tab:input-channel-configurations}
\begin{tabular}{@{}cc@{}}
\toprule
\textbf{Configuration} &
\textbf{Input channels} \\
\midrule

E1 & maxE \\
E2 & maxE, minE \\
E3 & maxE, minE, meanE \\
E4 & maxE, minE, density, stdE \\
E5 & maxE, minE, intensity, echo \\
E6 & maxE, minE, meanE, density, stdE, intensity, echo \\
E7 & maxE, minE, reference-derived oracle mask \\

\bottomrule
\end{tabular}
\end{table}

E7 combines \texttt{maxE}, \texttt{minE}, and
the Oracle Ground Mask defined in
Eq.~\ref{eq:oracle-ground-mask}.


\subsection{Elevation Normalization and Preprocessing}
\label{a.3.-elevation-normalization-and-preprocessing}

Following elevation normalization strategies used
in DSM reconstruction and direct DTM estimation
\citep{stucker2022resdepth,bittner2023},
the elevation-related input channels
(\texttt{maxE}, \texttt{minE}, and \texttt{meanE})
are normalized using a patch-specific vertical
reference and a common scaling factor.

For each patch, the reference $z_{\mathrm{ref}}$
is the minimum value of \texttt{minE} when
that channel is available.
For E1, which contains only \texttt{maxE},
it is the minimum value of \texttt{maxE}.
All elevation channels within a patch share
the same reference and scaling factor:

\[
z_{\mathrm{norm}}
=
\frac{z-z_{\mathrm{ref}}}
{s_{\mathrm{robust}}},
\qquad
s_{\mathrm{robust}}=7.65~\mathrm{m}.
\]

The scaling factor $s_{\mathrm{robust}}$ is estimated
from the training-set ALS DSM (Band~1, \texttt{maxE})
by randomly sampling up to 5,000 $256\times256$-pixel
patches. Sampled patches do not overlap within each
source raster and contain at least 30\% valid elevation
pixels. No explicit random seed was set during patch
sampling. The population standard deviation of valid DSM elevations is calculated for each patch.
Patch-level standard deviations below the 5th percentile
or above the 95th percentile are excluded, and the
remaining values are averaged. The resulting scaling
factor of 7.65~m is fixed across all network architectures,
input configurations, and data partitions.

The target DTM is handled differently
by the two model paradigms.
For the five regression architectures
(U-Net, ResUNet, NAFNet, Restormer,
and Swin-UNet), the target DTM remains
in metres.
The network predicts normalized elevations,
which are restored using the same
patch-specific $z_{\mathrm{ref}}$ and
$s_{\mathrm{robust}}$ before calculating
the reconstruction loss against the
reference DTM in metres. For Pix2Pix, the target DTM is normalized
using the corresponding input patch's
reference and scaling factor.
The generator content loss and conditional
discriminator inputs are constructed
in this normalized elevation space.
Pix2Pix predictions are restored to metres
during validation and testing. The generator-only control uses the same target
normalization and inverse transformation as Pix2Pix.

The non-elevation channels use separate
preprocessing procedures.
Density is divided by the 95th-percentile
point count estimated from valid training
pixels and clipped to $[0,1]$. The \texttt{stdE} channel is clipped to
its training-set 1st and 99th percentiles
and standardized using the mean and
standard deviation of the clipped
training values. Intensity is normalized separately
for each input raster.
Valid values are clipped to the
0.5th--99.5th percentile interval,
centred by the file-specific median,
and divided by the interquartile range. The \texttt{echo} channel is retained
in its original numeric form and
represents the maximum number of
returns among ALS points within
each raster cell. Density and \texttt{stdE} statistics come from
the training set; intensity statistics are
file-specific and do not use target DTM values.


\subsection{Inference and Spatial Evaluation Settings}
\label{a.4.-inference-and-spatial-evaluation-settings}

Table~\ref{tab:inference-settings} summarizes the
inference and evaluation settings. For overlapping
prediction windows, $d$ denotes the Euclidean distance
in pixels from each pixel to the patch centre.
Additional boundary windows are introduced to cover
any remaining rows or columns. Reflection padding is
applied only when a scene dimension is smaller than
the inference patch. Raster dimensions are verified
before pixel-wise evaluation, and no reprojection or
resampling is performed. Physical terrain gradients
are calculated using a pixel spacing of 0.5~m in
both horizontal directions.

For the local terrain comparisons in
Fig.~\ref{fig:local_high_error_context}, a
$256\times256$-pixel sliding window with a stride
of 32 pixels is applied to the Restormer-E6
elevation error map of each test scene. Among
windows containing at least 99.5\% valid pixels,
the window with the highest RMSE is selected
as the high-error core and expanded to a
$512\times512$-pixel region to provide surrounding
terrain context. The same region is used for
all six models to facilitate direct visual
comparison.

\begin{table}[!htbp]
\centering
\small
\caption{Inference and spatial evaluation settings.}
\label{tab:inference-settings}
\renewcommand{\arraystretch}{0.98}
\begin{tabular}{@{}l>{\raggedright\arraybackslash}p{0.60\linewidth}@{}}
\toprule
\textbf{Parameter} &
\textbf{Setting} \\
\midrule

Sliding-window inference patch
& $256\times256$ pixels \\

Window overlap
& 128 pixels \\

Inference batch size
& 16 \\

Overlap fusion
& $w(d)=1/(1+d^2)$, normalized to a maximum of 1 \\

Edge handling
& Boundary windows or reflection padding \\

Spatial diagnostic tile
& $512\times512$ pixels;
partial edge tiles retained \\

Evaluation modes
& Whole-scene and tile-level \\

NoData handling
& Full test extent (no NoData pixels) \\

Pix2Pix inference
& Generator only \\

\bottomrule
\end{tabular}
\end{table}


\subsection{Summary of the Experimental Configurations}
\label{app:experiment-matrix-summary}

Table~\ref{tab:experiment-matrix-summary} covers the main and
supplementary experiments, including the generator-only control
and the E7 diagnostic.

\begin{table}[H]
\centering
\small
\caption{Summary of experimental configurations
and training runs.}
\label{tab:experiment-matrix-summary}
\begin{tabular}{@{}ccc@{}}
\toprule
\textbf{Experiment group} &
\textbf{Configurations} &
\textbf{Training runs} \\
\midrule

ResUNet E1--E7, L1 & 7 & 17 \\

Restormer E1--E7, L1 & 7 & 15 \\

Pix2Pix E1/E2/E6, GAN+L1 & 3 & 9 \\

Pix2Pix E2/E6, generator-only & 2 & 6 \\

NAFNet, Swin-UNet, U-Net E2/E6, L1 & 6 & 18 \\

ResUNet E2, additional objectives & 5 & 15 \\

ResUNet E6, additional objectives & 3 & 3 \\

\midrule
Total & 33 & 83 \\
\bottomrule
\end{tabular}
\end{table}

\clearpage

\subsection{Supplementary Input Feature Comparisons}
\label{effects-of-additional-als-feature-groups}

Table~\ref{tab:section4_table_6} compares E2--E5 for ResUNet
and Restormer using the same random seed (3407). The lower
panel summarizes the three-seed results for configurations
with multiple runs.

\begin{table}[H]
\centering
\small
\setlength{\tabcolsep}{4pt}
\renewcommand{\arraystretch}{1.00}
\caption{Whole-scene elevation accuracy under additional ALS feature-group configurations.}
\label{tab:section4_table_6}
\begin{tabular}{llccccc}
\toprule
Model & Input & Seeds & Scene & RMSE (m) & MAE (m) & P95 (m) \\
\midrule
\multicolumn{7}{l}{\emph{Matched single-seed results}} \\
ResUNet & E2 & 1 & T1 & 0.257 & 0.132 & 0.449 \\
 &  &  & T2 & 0.720 & 0.182 & 0.533 \\
 &  &  & T3 & 1.302 & 0.648 & 2.729 \\
\addlinespace[2pt]
ResUNet & E3 & 1 & T1 & 0.307 & 0.147 & 0.497 \\
 &  &  & T2 & 1.022 & 0.240 & 0.628 \\
 &  &  & T3 & 0.984 & 0.568 & 2.083 \\
\addlinespace[2pt]
ResUNet & E4 & 1 & T1 & 0.277 & 0.148 & 0.483 \\
 &  &  & T2 & 1.002 & 0.239 & 0.642 \\
 &  &  & T3 & 2.103 & 0.942 & 4.603 \\
\addlinespace[2pt]
ResUNet & E5 & 1 & T1 & 0.375 & 0.214 & 0.735 \\
 &  &  & T2 & 1.118 & 0.296 & 0.878 \\
 &  &  & T3 & 1.505 & 0.778 & 3.140 \\
\addlinespace[2pt]
Restormer & E2 & 1 & T1 & 0.180 & 0.083 & 0.280 \\
 &  &  & T2 & 0.641 & 0.137 & 0.401 \\
 &  &  & T3 & 1.339 & 0.584 & 3.150 \\
\addlinespace[2pt]
Restormer & E3 & 1 & T1 & 0.178 & 0.082 & 0.277 \\
 &  &  & T2 & 0.493 & 0.125 & 0.429 \\
 &  &  & T3 & 1.231 & 0.562 & 2.814 \\
\addlinespace[2pt]
Restormer & E4 & 1 & T1 & 0.185 & 0.083 & 0.283 \\
 &  &  & T2 & 0.752 & 0.159 & 0.445 \\
 &  &  & T3 & 1.448 & 0.603 & 3.301 \\
\addlinespace[2pt]
Restormer & E5 & 1 & T1 & 0.194 & 0.085 & 0.294 \\
 &  &  & T2 & 0.749 & 0.164 & 0.465 \\
 &  &  & T3 & 0.822 & 0.396 & 1.608 \\
\midrule
\multicolumn{7}{l}{\emph{Three-seed summaries}} \\
ResUNet & E2 & 3 & T1 & $0.262\pm0.005$ & $0.134\pm0.003$ & $0.454\pm0.008$ \\
 &  &  & T2 & $0.872\pm0.159$ & $0.217\pm0.035$ & $0.651\pm0.126$ \\
 &  &  & T3 & $1.306\pm0.134$ & $0.641\pm0.035$ & $2.621\pm0.244$ \\
\addlinespace[2pt]
ResUNet & E3 & 3 & T1 & $0.289\pm0.017$ & $0.143\pm0.004$ & $0.486\pm0.009$ \\
 &  &  & T2 & $0.985\pm0.103$ & $0.240\pm0.013$ & $0.694\pm0.059$ \\
 &  &  & T3 & $0.985\pm0.014$ & $0.556\pm0.012$ & $2.059\pm0.048$ \\
\addlinespace[2pt]
Restormer & E2 & 3 & T1 & $0.191\pm0.012$ & $0.090\pm0.010$ & $0.301\pm0.022$ \\
 &  &  & T2 & $0.650\pm0.015$ & $0.147\pm0.009$ & $0.443\pm0.053$ \\
 &  &  & T3 & $1.133\pm0.185$ & $0.535\pm0.048$ & $2.537\pm0.577$ \\
\bottomrule
\end{tabular}
\par\smallskip
\begin{minipage}{0.98\linewidth}
\footnotesize\emph{Note:} Single-seed results are reported individually.
Three-seed results are reported as mean $\pm$ sample standard deviation.
\end{minipage}
\end{table}
\FloatBarrier


\section{Additional E6 Loss-Function Results}
\label{app:e6-loss-results}

\subsection{ResUNet-E6 Exploratory Loss Variants}
\label{app:e6-loss-exploratory}

Table~\ref{tab:resunet-e6-exploratory-losses} reports
supplementary results for ResUNet under E6 to examine
whether the effects of geometric regularization observed
under E2 persist with a richer ALS input representation.

\begin{table}[!htbp]
\centering
\small
\setlength{\tabcolsep}{4pt}
\renewcommand{\arraystretch}{1.08}
\caption{Whole-scene elevation accuracy and local geometric
errors of ResUNet-E6 under geometric regularization.}
\label{tab:resunet-e6-exploratory-losses}

\begin{tabular}{lcccccc}
\toprule
Objective & Scene & RMSE (m) & MAE (m) & P95 (m) &
\shortstack{Slope RMSE\\($^\circ$)} &
\shortstack{Normal angular\\error ($^\circ$)} \\
\midrule

L1 & T1 & 0.450 & 0.246 & 0.911 & 5.71 & 6.49 \\
   & T2 & 1.347 & 0.375 & 1.226 & 5.45 & 4.09 \\
   & T3 & 1.245 & 0.674 & 2.420 & 10.30 & 12.89 \\

\addlinespace[2pt]

L1+Grad & T1 & 0.465 & 0.293 & 0.985 & 3.97 & 4.22 \\
        & T2 & 1.541 & 0.369 & 0.985 & 4.10 & 2.74 \\
        & T3 & 1.683 & 0.867 & 3.438 & 6.69 & 7.38 \\

\addlinespace[2pt]

L1+Normal & T1 & 0.389 & 0.213 & 0.749 & 4.37 & 4.74 \\
          & T2 & 1.170 & 0.287 & 0.776 & 4.10 & 2.95 \\
          & T3 & 1.266 & 0.688 & 2.518 & 7.77 & 9.05 \\

\addlinespace[2pt]

L1+Grad+Normal & T1 & 0.480 & 0.293 & 1.012 & 3.89 & 4.12 \\
               & T2 & 1.157 & 0.280 & 0.688 & 3.72 & 2.55 \\
               & T3 & 2.495 & 1.098 & 5.129 & 6.81 & 7.47 \\

\bottomrule
\end{tabular}%

\par\smallskip
\begin{minipage}{0.98\linewidth}
\footnotesize\emph{Note:} All results use seed 3407. The L1 run
with this seed was selected from the three main E6 runs to
match the three regularized objectives. These single-seed
comparisons are exploratory.
\end{minipage}
\end{table}

\FloatBarrier


\section{Evaluation Metrics and Implementation Details}
\label{app:evaluation-metrics}

This appendix gives the mathematical definitions
and calculation procedures for the metrics in
Section~\ref{evaluation-metrics-and-analysis-protocol}.


\subsection{Elevation Accuracy}
\label{c.1.-elevation-accuracy}

Elevation accuracy is evaluated over corresponding
raster pixels following the original OpenGF
pixel-wise evaluation protocol \citep{qin2023opengf}.

RMSE is defined as

\[
\mathrm{RMSE}
=
\sqrt{
\frac{1}{N}
\sum_{i=1}^{N}
(\hat z_i-z_i)^2
}.
\]

MAE is defined as

\[
\mathrm{MAE}
=
\frac{1}{N}
\sum_{i=1}^{N}
|\hat z_i-z_i|.
\]

P95 is the 95th percentile of absolute
pixel-wise elevation errors:

\[
\mathrm{P95}
=
P_{95}
\left(
|\hat z_i-z_i|
\right).
\]

Here, $\hat z_i$ and $z_i$ denote the predicted
and reference elevations, respectively, and $N$
is the number of evaluated pixels. When the number
of valid pixels exceeds one million, P95 is
estimated using deterministic random subsampling
of one million absolute elevation errors.


\subsection{Terrain Geometric and Structural Fidelity}
\label{c.2.-training-gradient-loss-versus-physical-terrain-gradient-evaluation}

Terrain geometric and structural fidelity is
evaluated from two complementary perspectives.
Local geometric errors quantify the pixel-wise
agreement between predicted and reference terrain
slopes and surface orientations. Aggregate
terrain-structure statistics characterize the
degree to which the reconstructed DTMs reproduce
the overall roughness, upper-tail gradient
magnitudes, and high-frequency spectral
characteristics of the reference terrain.


\subsubsection{Local Terrain Geometric Errors}
\label{app:local-terrain-geometric-errors}

For both the predicted and reference DTMs, physical
terrain gradients are calculated using the Sobel
kernels defined in
\ref{app:learning-objective-definitions}.
The corresponding gradient components are

\[
g_x(z)=\frac{S_x(z)}{8\Delta x},
\qquad
g_y(z)=\frac{S_y(z)}{8\Delta y},
\]

where $S_x(z)$ and $S_y(z)$ denote the Sobel
responses in the two horizontal directions, and
$\Delta x$ and $\Delta y$ denote the corresponding
ground pixel spacings obtained from the GeoTIFF
GeoTransform. For OpenGF-R,
$\Delta x=\Delta y=0.5~\mathrm{m}$.
Unlike the raster-space geometric regularizers used
during training, these gradients account for the
physical spatial resolution of the data.

\paragraph{Slope RMSE}
The terrain slope angle at pixel $i$ is calculated
from the physical terrain gradients as

\[
S_i=
\frac{180}{\pi}
\tan^{-1}
\left(
\sqrt{g_{x,i}^{2}+g_{y,i}^{2}}
\right).
\]

Slope RMSE is defined as

\[
\mathrm{RMSE}_{\mathrm{slope}}
=
\sqrt{
\frac{1}{N}
\sum_{i=1}^{N}
(\hat{S}_i-S_i)^2
},
\]

where $\hat{S}_i$ and $S_i$ denote the predicted
and reference slope angles in degrees, respectively,
and $N$ is the number of evaluated pixels.

\paragraph{Normal Angular Error}
The unit surface normal at pixel $i$ is constructed
from the physical terrain gradients as

\[
\mathbf{n}_i
=
\frac{(-g_{x,i},-g_{y,i},1)}
{\sqrt{g_{x,i}^{2}+g_{y,i}^{2}+1}}.
\]

The angular difference between the predicted and
reference unit surface normals is calculated using
the numerically stable $\operatorname{atan2}$
formulation:

\[
\theta_i=
\frac{180}{\pi}
\operatorname{atan2}
\left(
\left\|
\hat{\mathbf{n}}_i\times\mathbf{n}_i
\right\|,
\hat{\mathbf{n}}_i\cdot\mathbf{n}_i
\right),
\]

where $\hat{\mathbf{n}}_i$ and $\mathbf{n}_i$
denote the predicted and reference unit surface
normals, respectively.

Normal angular error is defined as the mean
pixel-wise angular difference in degrees:

\[
E_{\mathrm{normal}}
=
\frac{1}{N}
\sum_{i=1}^{N}\theta_i.
\]


\subsubsection{Aggregate Terrain-Structure Statistics}
\label{c.5.-terrain-structure-statistics}

Three ratios are used to compare aggregate terrain
characteristics between the predicted and reference
DTMs. A ratio close to 1 indicates agreement in the
corresponding aggregate statistic. Ratios with zero
reference statistics are not interpreted as measures
of structural preservation.

\paragraph{TRI Ratio}
For a pixel $i$ with eight-neighbour set
$\mathcal{N}_8(i)$, terrain ruggedness is quantified
using the root mean square elevation difference
between the central pixel and its eight neighbours:

\[
\mathrm{TRI}_i(z)
=
\sqrt{
\frac{1}{8}
\sum_{j\in\mathcal{N}_8(i)}
(z_j-z_i)^2
}.
\]

TRI is evaluated by directly accumulating squared
neighbour differences to avoid numerical cancellation
associated with large absolute elevations and to
preserve zero ruggedness on constant surfaces.

Let $\mathcal{I}$ denote the set of evaluated
interior pixels. The TRI ratio is defined as

\[
R_{\mathrm{TRI}}
=
\frac{
\operatorname{mean}_{i\in\mathcal{I}}
\mathrm{TRI}_i(\hat z)
}{
\operatorname{mean}_{i\in\mathcal{I}}
\mathrm{TRI}_i(z)+10^{-8}
}.
\]

\paragraph{Gradient P95 Ratio}
The Gradient P95 ratio compares the 95th percentiles
of gradient magnitudes between the predicted and
reference DTMs:

\[
R_{\nabla P95}
=
\frac{
P_{95}(|\nabla^S\hat z|)
}{
P_{95}(|\nabla^S z|)+10^{-8}
},
\]

where $|\nabla^S z|$ denotes the magnitude of the
unscaled Sobel responses,

\[
|\nabla^S z|
=
\sqrt{S_x(z)^2+S_y(z)^2}.
\]

The Gradient P95 ratio is a raster-space diagnostic
of the upper tail of local elevation variations.

\paragraph{HF Radial Spectral-Power Ratio}
The high-frequency (HF) radial spectral-power ratio is
calculated from the two-dimensional frequency
representation of the terrain surface.

After subtracting the spatial mean, an orthonormal
two-dimensional fast Fourier transform (FFT) is
computed. The squared magnitude of the Fourier
coefficients is averaged within 64 equal-width
radial bins spanning 0 to 0.5 cycles per pixel.
Frequencies outside this radius are excluded,
and empty bins contribute zero.

Let $P_b(z)$ denote the mean spectral power in
radial bin $b$, with centre frequency $f_b$.
The HF radial spectral-power ratio is defined as

\[
R_{\mathrm{HF}}
=
\frac{
\sum_{b:f_b>0.25}P_b(\hat z)
}{
\sum_{b:f_b>0.25}P_b(z)+10^{-8}
}.
\]

The frequency threshold corresponds to a four-pixel
wavelength (2~m at 0.5~m spatial resolution).
The statistic compares the sums of radial-bin
mean powers, with each frequency bin contributing
equally regardless of the number of Fourier
coefficients it contains.


\subsection{Whole-Scene, Tile, and Seed Aggregation}
\label{app:metric-aggregation}

\paragraph{Whole-scene evaluation}
The principal elevation, geometric, and structural
metrics are calculated over complete test scenes.
For slope RMSE and normal angular error, the
outermost one-pixel border is excluded to avoid
boundary effects introduced by Sobel convolution
with padding.

The TRI and Gradient P95 ratios are calculated
using all corresponding valid interior pixels,
excluding the outermost one-pixel border.
Deterministic subsampling is applied only to
the P95 elevation error when the number of
valid pixels exceeds one million, as described
in \ref{c.1.-elevation-accuracy}.

\paragraph{Tile-level evaluation}
Slope-difference and normal-angle maps are
computed over the complete scene before being
partitioned into tiles. This avoids introducing
artificial Sobel boundary effects at internal
tile edges.

TRI, gradient distributions, and radial spectra
are evaluated independently within each tile.
The outermost one-pixel border of each tile
is excluded from the calculation of TRI and
gradient statistics. Nonlinear tile-level
statistics are not used as substitutes for
the corresponding whole-scene metrics.

For non-overlapping tiles with $n_t$ evaluated
pixels in tile $t$, the pixel-count-weighted
pooled RMSE is calculated as

\[
\mathrm{RMSE}_{\mathrm{pool}}
=
\sqrt{
\frac{
\sum_t n_t\mathrm{RMSE}_t^2
}{
\sum_t n_t
}
}.
\]

This statistic is used to verify consistency
with the directly calculated whole-scene RMSE.

\paragraph{Aggregation across random seeds}

Unless otherwise specified, metrics are calculated
separately for each random seed and summarized
by configuration and test scene using the arithmetic
mean and sample standard deviation ($n-1$
denominator). Single-seed results are reported
individually. Relative changes in evaluation
metrics are calculated using unrounded mean values.

For cross-model spatial error analysis, tile-level
RMSE is summarized by the median across three random
seeds before within-scene percentile ranks are
calculated. For the baseline error concentration
analysis, SSE contributions and ECFs are calculated
using the fixed seed-stabilized baseline set
$\mathcal{D}_{\mathrm{base},s}$. For the LOMO
analysis, SSE contributions are calculated using
the corresponding consensus set determined by
the remaining five models. In both analyses,
SSE contributions are calculated separately for
each seed and summarized by the median across
the three seeds. ECFs are aggregated in the
same manner.

\FloatBarrier


\section{Spatial-Error Diagnostics and Robustness Analyses}
\label{app:spatial-robustness}

This appendix examines the consistency of common high-error
regions across models, identification thresholds, and random
seeds in the three test scenes (Section~\ref{spatial-error-analysis}).


\subsection{Spatial Evaluation Coverage}
\label{app:spatial-coverage}

The spatial evaluation comprises 54
model--scene--seed groups, covering six E6
architectures, three test scenes, and
three random seeds. The five regression
models use L1, whereas Pix2Pix uses GAN+L1.
Across the 179 tiles in T1--T3, this yields
3,222 per-seed tile records (18 model--seed
combinations) and 1,074 model--scene--tile
summaries (six architectures).

All 54 model--scene--seed combinations exhibit
100\% prediction coverage across the evaluated
tiles. The tile-pooled RMSE agrees with the
directly calculated whole-scene RMSE within
numerical precision.


\subsection{Cross-Model Rank Correlation of Tile Errors}
\label{app:rank-correlation}

Spearman's rank correlation coefficient
is used to evaluate the similarity of
tile-level error rankings across models.

\begin{table}[!htbp]
\centering
\small
\caption{Cross-model rank correlation of tile-level errors.}
\label{tab:app-rank-correlation}
\begin{tabular}{@{}cccccc@{}}
\toprule
\textbf{Scene} &
\textbf{Model pairs} &
\textbf{Mean $\rho$} &
\textbf{Median $\rho$} &
\textbf{Minimum $\rho$} &
\textbf{Maximum $\rho$} \\
\midrule

T1 & 15 & 0.896 & 0.893 & 0.827 & 0.971 \\
T2 & 15 & 0.914 & 0.905 & 0.854 & 0.971 \\
T3 & 15 & 0.878 & 0.898 & 0.696 & 0.973 \\

\bottomrule
\end{tabular}
\end{table}

There are 15 pairwise model comparisons
within each test scene. For each model, tile-level
RMSE is first summarized by the median across
three random seeds; model-specific tile rankings
are then compared using Spearman's coefficient.
Average ranks are assigned to tied values.


\subsection{Threshold Sensitivity}
\label{app:threshold-sensitivity}

Threshold sensitivity is assessed relative to
the final seed-stabilized P80-K4 baseline set
$\mathcal{D}_{\mathrm{base},s}$.
Eight alternative configurations are formed
by combining three percentile thresholds
(P75, P80, and P85) with three consensus
requirements (at least three, four, or five
models), excluding the baseline P80-K4
configuration.

For each model, tile-level RMSE is summarized
by the median across three random seeds before
within-scene percentile ranks and alternative
consensus sets are determined.
For each scene, the P80-K4 baseline row in
Table~\ref{tab:app-threshold-sensitivity}
represents the final baseline set after
seed-level recurrence filtering, whereas
the remaining eight rows represent alternative
median-based consensus sets without additional
seed-level recurrence filtering.

Jaccard denotes the intersection-over-union
between each alternative candidate set and
the final baseline set.
Baseline retention denotes the proportion
of baseline common high-error tiles retained
under each alternative criterion.

\begin{table}[!htbp]
\centering
\small
\caption{Threshold sensitivity of alternative candidate sets
of common high-error tiles relative to the final
seed-stabilized P80-K4 baseline.}
\label{tab:app-threshold-sensitivity}

\begin{tabular}{@{}ccccccc@{}}
\toprule
\multicolumn{1}{c}{Scene} &
\multicolumn{1}{c}{Criterion} &
\multicolumn{1}{c}{Common tiles} &
\multicolumn{1}{c}{Tile ratio (\%)} &
\multicolumn{1}{c}{Pixel ratio (\%)} &
\multicolumn{1}{c}{Jaccard} &
\multicolumn{1}{c}{Retention (\%)} \\
\midrule

T1 & P75-K3 & 29 & 26.36 & 27.88 & 0.724 & 100.00 \\
T1 & P75-K4 & 26 & 23.64 & 24.91 & 0.808 & 100.00 \\
T1 & P75-K5 & 23 & 20.91 & 21.93 & 0.913 & 100.00 \\
T1 & P80-K3 & 24 & 21.82 & 22.92 & 0.875 & 100.00 \\
T1 & P80-K4$^{*}$ & 21 & 19.09 & 19.94 & 1.000 & 100.00 \\
T1 & P80-K5 & 18 & 16.36 & 17.17 & 0.857 & 85.71 \\
T1 & P85-K3 & 18 & 16.36 & 17.17 & 0.696 & 76.19 \\
T1 & P85-K4 & 14 & 12.73 & 13.20 & 0.667 & 66.67 \\
T1 & P85-K5 & 11 & 10.00 & 10.93 & 0.524 & 52.38 \\

\midrule

T2 & P75-K3 & 6 & 30.00 & 30.38 & 0.667 & 100.00 \\
T2 & P75-K4 & 4 & 20.00 & 19.00 & 1.000 & 100.00 \\
T2 & P75-K5 & 4 & 20.00 & 19.00 & 1.000 & 100.00 \\
T2 & P80-K3 & 4 & 20.00 & 19.00 & 1.000 & 100.00 \\
T2 & P80-K4$^{*}$ & 4 & 20.00 & 19.00 & 1.000 & 100.00 \\
T2 & P80-K5 & 4 & 20.00 & 19.00 & 1.000 & 100.00 \\
T2 & P85-K3 & 4 & 20.00 & 19.00 & 1.000 & 100.00 \\
T2 & P85-K4 & 4 & 20.00 & 19.00 & 1.000 & 100.00 \\
T2 & P85-K5 & 4 & 20.00 & 19.00 & 1.000 & 100.00 \\

\midrule

T3 & P75-K3 & 13 & 26.53 & 29.96 & 0.692 & 100.00 \\
T3 & P75-K4 & 11 & 22.45 & 25.19 & 0.818 & 100.00 \\
T3 & P75-K5 & 11 & 22.45 & 25.19 & 0.818 & 100.00 \\
T3 & P80-K3 & 10 & 20.41 & 23.86 & 0.900 & 100.00 \\
T3 & P80-K4$^{*}$ & 9 & 18.37 & 21.47 & 1.000 & 100.00 \\
T3 & P80-K5 & 9 & 18.37 & 21.47 & 1.000 & 100.00 \\
T3 & P85-K3 & 8 & 16.33 & 19.09 & 0.889 & 88.89 \\
T3 & P85-K4 & 8 & 16.33 & 19.09 & 0.889 & 88.89 \\
T3 & P85-K5 & 8 & 16.33 & 19.09 & 0.889 & 88.89 \\

\bottomrule
\end{tabular}

\vspace{1.5mm}

\begin{minipage}{\linewidth}
\footnotesize
\emph{Note:} The superscript $^{*}$ denotes the final
seed-stabilized baseline set $\mathcal{D}_{\mathrm{base},s}$.
Jaccard and retention are calculated relative to this baseline
within each scene.
\end{minipage}

\end{table}


\subsection{Error Concentration in Common High-Error Regions}
\label{app:error-concentration}

Table~\ref{tab:app-error-concentration}
reports the pixel share, squared-error
contribution, and Error Concentration
Factor (ECF) of the baseline
common high-error regions.

\begin{table}[!htbp]
\centering
\small
\caption{Error concentration within baseline common high-error regions.}
\label{tab:app-error-concentration}
\begin{tabular}{@{}llllll@{}}
\toprule
\multicolumn{1}{c}{Scene} &
\multicolumn{1}{c}{Model} &
\multicolumn{1}{c}{Seeds} &
\multicolumn{1}{c}{\shortstack{High-error region\\pixel share}} &
\multicolumn{1}{c}{SSE contribution} &
\multicolumn{1}{c}{ECF} \\
\midrule

T1 & NAFNet & 3 & 19.94\% & 65.34\% & 3.277 \\
T1 & Pix2Pix & 3 & 19.94\% & 60.71\% & 3.045 \\
T1 & ResUNet & 3 & 19.94\% & 56.61\% & 2.839 \\
T1 & Restormer & 3 & 19.94\% & 63.28\% & 3.174 \\
T1 & Swin-UNet & 3 & 19.94\% & 57.47\% & 2.882 \\
T1 & U-Net & 3 & 19.94\% & 63.84\% & 3.202 \\

\midrule

T2 & NAFNet & 3 & 19.00\% & 97.46\% & 5.129 \\
T2 & Pix2Pix & 3 & 19.00\% & 84.65\% & 4.454 \\
T2 & ResUNet & 3 & 19.00\% & 83.66\% & 4.403 \\
T2 & Restormer & 3 & 19.00\% & 97.36\% & 5.123 \\
T2 & Swin-UNet & 3 & 19.00\% & 82.26\% & 4.329 \\
T2 & U-Net & 3 & 19.00\% & 92.37\% & 4.861 \\

\midrule

T3 & NAFNet & 3 & 21.47\% & 85.98\% & 4.004 \\
T3 & Pix2Pix & 3 & 21.47\% & 87.46\% & 4.073 \\
T3 & ResUNet & 3 & 21.47\% & 70.54\% & 3.285 \\
T3 & Restormer & 3 & 21.47\% & 69.21\% & 3.223 \\
T3 & Swin-UNet & 3 & 21.47\% & 83.27\% & 3.878 \\
T3 & U-Net & 3 & 21.47\% & 79.54\% & 3.704 \\

\bottomrule
\end{tabular}%

\end{table}

SSE contribution denotes the proportion
of a model's whole-scene squared error
located within the baseline
common high-error set
$\mathcal{D}_{\mathrm{base},s}$
defined in
Eq.~\ref{eq:baseline-common-difficult-set}.

ECF is calculated by dividing the SSE
contribution by the corresponding
evaluated-pixel share, following
Eq.~\ref{eq:error-concentration-factor}.
SSE contributions and ECFs are calculated
separately for each seed using the fixed final
seed-stabilized baseline set
$\mathcal{D}_{\mathrm{base},s}$ and are reported
as the median across three seeds. The
high-error region pixel share is fixed by this
baseline set.


\subsection{Seed-Level Stability of Common High-Error Tiles}
\label{app:seed-stability}

The recurrence of common high-error tiles
across random seeds is summarized in
Table~\ref{tab:app-seed-stability}.

\begin{table}[!htbp]
\centering
\small
\caption{Seed-level recurrence of P80-K4 tiles and baseline-set size.}
\label{tab:app-seed-stability}
\begin{tabular}{@{}ccccc@{}}
\toprule
\textbf{Scene} &
\textbf{Final baseline-set size} &
\textbf{Frequency ($k=1$)} &
\textbf{Frequency ($k=2$)} &
\textbf{Frequency ($k=3$)} \\
\midrule

T1 & 21 & 3 & 2 & 19 \\
T2 & 4  & 0 & 0 & 4  \\
T3 & 9  & 1 & 0 & 9  \\

\bottomrule
\end{tabular}

\vspace{1.5mm}

\begin{minipage}{\linewidth}
\footnotesize

\emph{Note:} Frequency ($k$) denotes the number of unique tiles
identified as common high-error tiles in exactly $k$ of the
three seed-specific evaluations. The final baseline set is
determined using Eq.~\ref{eq:baseline-common-difficult-set}.
\end{minipage}
\end{table}

Across the three test scenes, the union of
seed-specific P80-K4 sets contains 38 unique
tiles. Of the 34 tiles in the final seed-stabilized
baseline set, 32 are identified across all three
seeds and two are identified in exactly two seeds.

The remaining four tiles (three in T1 and one
in T3) occur in only one seed-specific P80-K4 set
and are excluded from the final baseline set.
Under the median-based cross-model classification,
these four tiles fall into the intermediate-consensus
category.


\subsection{Leave-One-Model-Out Analysis}
\label{app:leave-one-model-out}

For each model and test scene, tile-level RMSE
is summarized by the median across three random
seeds before within-scene percentile ranks are
calculated.

Each of the six models is held out in turn.
The LOMO consensus set comprises tiles ranked
at or above the 80th percentile by at least four
of the remaining five models. This four-of-five
P80 rule differs from the baseline P80-K4
criterion, which requires agreement among at
least four of all six models.

For each held-out model, we report the median
RMSE percentile rank of the selected tiles and
the proportions of these tiles ranked at or
above P80 and P90 by that model.

The SSE contribution of the selected tiles is
calculated separately for each random seed by
dividing their SSE by the whole-scene SSE of
the held-out model. The selected tiles remain
fixed across seeds, and the median of the three
SSE contributions is reported.

\begin{table}[!htbp]
\centering
\small
\setlength{\tabcolsep}{4pt}
\renewcommand{\arraystretch}{1.10}
\caption{Leave-one-model-out analysis of common
high-error regions and their contributions to
held-out model SSE.}
\label{tab:app-lomo}

\begin{tabular}{@{}l l c c c c c@{}}
\toprule
Scene &
Held-out model &
\shortstack{Consensus\\tiles} &
\shortstack{Median\\percentile rank} &
\shortstack{Tiles ranked\\$\geq$P80} &
\shortstack{Tiles ranked\\$\geq$P90} &
\shortstack{SSE\\share} \\
\midrule

T1 & NAFNet & 19 & 90.00 & 94.74\% & 52.63\% & 61.20\% \\
T1 & Pix2Pix & 19 & 91.82 & 94.74\% & 63.16\% & 58.06\% \\
T1 & ResUNet & 20 & 88.18 & 85.00\% & 45.00\% & 53.86\% \\
T1 & Restormer & 19 & 90.00 & 84.21\% & 52.63\% & 59.91\% \\
T1 & Swin-UNet & 18 & 92.27 & 94.44\% & 66.67\% & 52.96\% \\
T1 & U-Net & 19 & 89.09 & 78.95\% & 47.37\% & 58.80\% \\

\midrule

T2 & NAFNet & 4 & 92.50 & 100.00\% & 75.00\% & 97.46\% \\
T2 & Pix2Pix & 4 & 92.50 & 100.00\% & 75.00\% & 84.65\% \\
T2 & ResUNet & 4 & 92.50 & 100.00\% & 75.00\% & 83.66\% \\
T2 & Restormer & 4 & 92.50 & 100.00\% & 75.00\% & 97.36\% \\
T2 & Swin-UNet & 4 & 92.50 & 100.00\% & 75.00\% & 82.26\% \\
T2 & U-Net & 4 & 92.50 & 100.00\% & 75.00\% & 92.37\% \\

\midrule

T3 & NAFNet & 9 & 91.84 & 100.00\% & 55.56\% & 85.98\% \\
T3 & Pix2Pix & 9 & 91.84 & 100.00\% & 55.56\% & 87.46\% \\
T3 & ResUNet & 9 & 91.84 & 88.89\% & 55.56\% & 70.54\% \\
T3 & Restormer & 9 & 91.84 & 100.00\% & 55.56\% & 69.21\% \\
T3 & Swin-UNet & 9 & 91.84 & 100.00\% & 55.56\% & 83.27\% \\
T3 & U-Net & 9 & 91.84 & 100.00\% & 55.56\% & 79.54\% \\

\bottomrule
\end{tabular}
\end{table}

\FloatBarrier

\section*{Data availability}
The OpenGF-R dataset will be publicly available at \url{https://github.com/Nathan-UW/OpenGF-R} upon publication.

\bibliographystyle{elsarticle-harv} 
\bibliography{cas-refs}





\end{document}